%% file: main.tex
\pdfoutput=1
\PassOptionsToPackage{table,svgnames}{xcolor}
\documentclass{article}

\usepackage{microtype}
\usepackage{graphicx}
\usepackage{subcaption}
\usepackage{booktabs}
\usepackage{hyperref}

\usepackage[preprint]{anchor-tdf}
\usepackage{iftex}
\ifXeTeX\usepackage{fontspec}\fi

\usepackage{amsmath}
\usepackage{amssymb}
\usepackage{mathtools}
\usepackage{amsthm}
\usepackage{bbm}
\usepackage{dsfont}
\usepackage{enumitem}
\usepackage{multirow}
\usepackage{makecell}
\usepackage{xcolor}
\usepackage{arydshln}
\usepackage{url}

\input{command}

\definecolor{diffcolor}{HTML}{D55E00}
\newcommand{\diffc}[1]{{\color{diffcolor}#1}}
\providecommand{\TV}{\operatorname{TV}}
\providecommand{\Var}{\operatorname{Var}}
\providecommand{\sg}{\operatorname{sg}}
\providecommand{\Nc}{\mathcal N}
\providecommand{\Tc}{\mathcal T}
\providecommand{\Icf}{\mathcal I}
\providecommand{\Ex}{\mathbb E}

\icmltitlerunning{Anchor-TDF: Coupling TD-Flows through Discrete Occupancy}

\begin{document}

\twocolumn[
  \icmltitle{Anchor-TDF:\\Coupling Temporal-Difference Flows through Discrete Occupancy}

  \icmlsetsymbol{equal}{*}

  \begin{icmlauthorlist}
    \icmlauthor{Joonho Kim}{snu}
    \icmlauthor{Byoung-Tak Zhang}{snu}
  \end{icmlauthorlist}

  \icmlaffiliation{snu}{Seoul National University, Seoul, Republic of Korea}
  \icmlcorrespondingauthor{Joonho Kim}{befreor@gmail.com}
  \icmlcorrespondingauthor{Byoung-Tak Zhang}{btzhang@bi.snu.ac.kr}

  \icmlkeywords{geometric horizon models, temporal-difference flows, flow matching, categorical TD, couplings, offline RL}

  \vskip 0.15in
  {\centering
  \includegraphics[width=\textwidth]{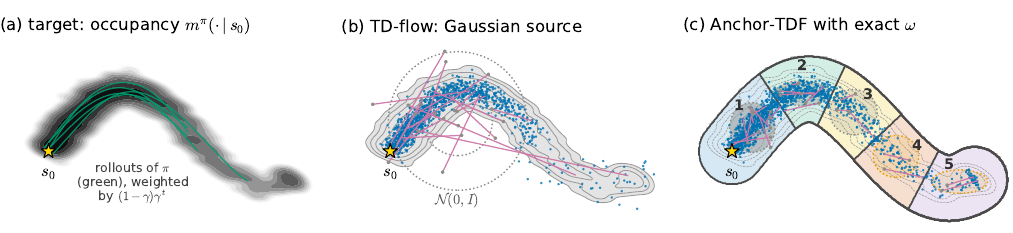}
  \captionof{figure}{\emph{Schematic (synthetic 2D).} (a) The target is the discounted occupancy of policy $\pi$ from $s_0$: dense near $s_0$, rare but nonzero far away. (b) A TD-flow with a Gaussian source moves $\mathcal{N}(0,I)$ along long, crossing paths and leaves distant regions under-covered. (c) Anchor-TDF with the exact cell occupancy $\omega$: the space is split into cells, each cell gets an anchor weighted by its mass $\omega_k$ (in practice $\omega$ is learned by categorical TD), and with the exact $\omega$ the flow only corrects the shape inside each cell.}
  \label{fig:teaser}\par}
  \vskip 0.2in
]

\printAffiliationsAndNotice{}

\input{sections/abstract}

\input{sections/intro}
\input{sections/background}
\input{sections/method}
\input{sections/theory}
\input{sections/experiments}
\input{sections/gpi}
\input{sections/analysis}
\input{sections/ablation}
\input{sections/related}
\input{sections/conclusion}

\section*{Impact Statement}
This paper presents work whose goal is to advance the field of machine learning, specifically generative models of long-horizon policy behaviour for offline reinforcement learning. There are many potential societal consequences of our work, none of which we feel must be specifically highlighted here.

\bibliography{refs}
\bibliographystyle{anchor-tdf}

\newpage
\appendix
\onecolumn
\input{sections/appendix}

\end{document}

%% file: command.tex
\makeatletter
\def\munderbar#1{\underline{\sbox\tw@{$#1$}\dp\tw@\z@\box\tw@}}
\makeatother

\newtheorem{definition}{Definition}[section]

\newtheorem{lemma}[definition]{Lemma}

\newtheorem{corollary}[definition]{Corollary}
\newtheorem{proposition}[definition]{Proposition}

\AddToHook{cmd/appendix/before}{%
  \setcounter{axiom}{0}%
}

\newcommand{\be}{\begin{equation}}
\newcommand{\ee}{\end{equation}}
\newcommand{\bea}{\begin{equation*}\begin{aligned}}
\newcommand{\eea}{\end{aligned}\end{equation*}}

\newcommand{\Var}{\mathbb{V}\text{ar}} %

\DeclareMathOperator*{\TV}{TV}

%% file: sections/abstract.tex
\begin{abstract}
Geometric horizon models (GHMs) predict a policy's discounted state occupancy directly, avoiding the compounding errors of model-based rollouts. Recently, temporal-difference flows (TD-flows) have learned GHMs with flow matching, leveraging its expressiveness to model multimodal occupancies. With noise drawn independently of the target, however, noise-to-target paths towards distant modes cross and the learned velocity averages their directions, placing samples between modes that are fed back as bootstrap targets. Noise--target couplings such as minibatch optimal transport remove this crossing on fixed data, but a TD-flow's bootstrap target is generated by the model and drifts during training. We propose \emph{anchor-TDF}, which uses a low-resolution occupancy over a few cells of the state space, learned with categorical TD as a classification problem that is easier than learning the full occupancy, both as a prior and as a coupling. As a prior, it samples the noise from this occupancy, so the flow starts from roughly the right distribution over cells and only corrects the residual. As a coupling, it pairs each target sample, the next state or a bootstrap sample, with noise from that sample's cell, so paths are short and paths heading to different cells cross less often. On 24 DeepMind Control, point-mass and OGBench maze tasks, anchor-TDF keeps likelihood comparable to the TD-flow baseline overall while reducing the error of GHM value estimates by a median of 17--28\% and improving sample quality on most tasks. Used for generalized policy improvement, it gives the highest return on most DMC tasks and the lowest selection regret on three of four mazes.
\end{abstract}

%% file: sections/intro.tex
\section{Introduction}
\label{sec:intro}
\begin{figure*}[t]
  \centering
  \includegraphics[width=\linewidth]{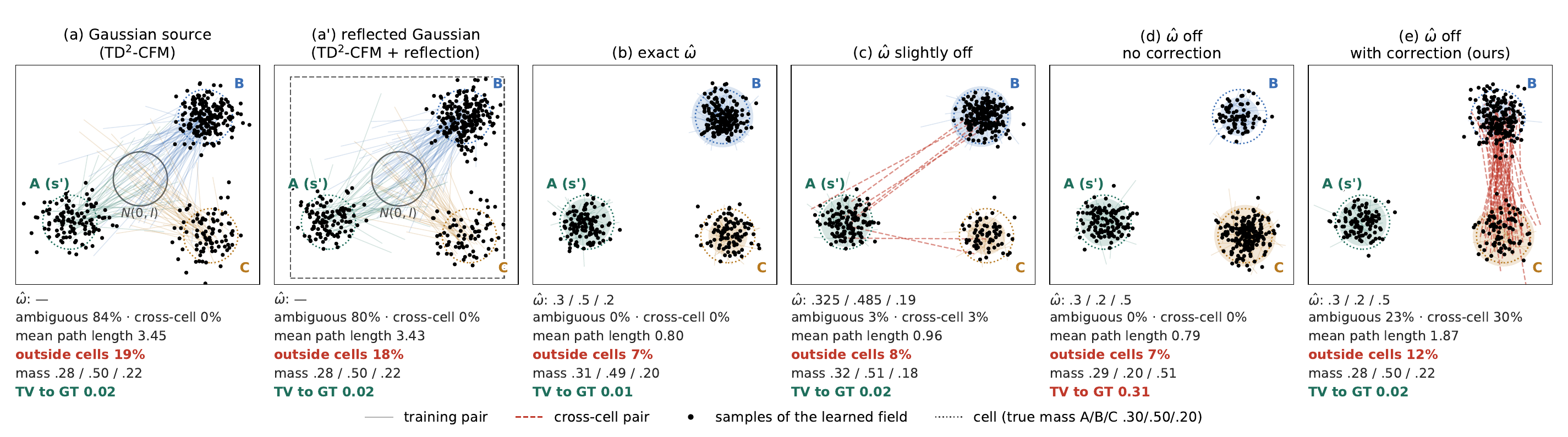}
  \caption{Source--target couplings on a 2D toy with three cells (true cell occupancy $.30/.50/.20$): training pairs (lines), samples of the learned field (dots) and statistics below each panel. (a, a$'$) Gaussian source without and with reflection: paths cross (84\%/80\% ambiguous) and 18--19\% of the samples fall between cells. (b--e) Anchor source with anchor coupling: with exact weights (b) paths are short and never cross; with wrong weights, the exact anchor coupling makes the samples copy $\hat\omega$ (d), while ours pairs the excess across cells (c, e) and recovers the cell masses. Setup, metrics and panel details in Appendix~\ref{app:toy}.}
  \label{fig:toy}
\end{figure*}

A geometric horizon model (GHM) of a policy $\pi$ is a generative model of the discounted state occupancy $m^\pi(\cdot\mid s,a)$, the distribution of the state visited at a geometrically distributed future time \citep{janner2020gamma,thakoor2022ghm}. Because a GHM samples such a future state in a single step, it avoids the compounding errors of unrolling a one-step model, and since the value of any reward is an expectation under $m^\pi$, a single GHM can be reused across rewards, both to evaluate policies and to improve them by generalized policy improvement \citep{barreto2017successor,farebrother2025tdflow}. The occupancy satisfies a Bellman equation, so GHMs can be trained by temporal-difference (TD) updates; temporal-difference flows (TD-flows) \citep{farebrother2025tdflow} in particular combine these TD updates with flow matching \citep{lipman2023flow}.

Like most flow models, TD-flows learn a velocity field that moves noise from a standard Gaussian along a path to each target sample. When the target is spread over distant modes, paths whose noise is drawn independently of the target cross, and the regression averages their directions \citep{liu2023flow,pooladian2023multisample,tong2024improving}. This \emph{interference} does not change the solution, but a network of limited capacity smooths the resulting field and places samples in regions with no data (Fig.~\ref{fig:toy}a); in a TD-flow these samples are fed back as bootstrap targets. Existing remedies, such as minibatch optimal-transport couplings, which pair each target with nearby noise \citep{pooladian2023multisample,tong2024improving}, and data-fitted sources \citep{luo2026mmfm}, assume fixed data, but the target of a TD-flow is partly generated by the model and keeps moving during training.

Such a coupling needs to know where the future states of $(s,a)$ lie, which is what the GHM is meant to learn. Our key observation is that a coarse answer suffices: if the state space is partitioned into a few regions, or \emph{cells}, the distribution of the future states over these cells, the \emph{cell occupancy}, already tells roughly where to sample the noise, and it is much easier to learn than the full occupancy. We propose \emph{anchor-TDF}, which learns the cell occupancy $\hat\omega(\cdot\mid s,a)\in\Delta^{K-1}$ over the $K$ cells by categorical TD, a classification problem with bootstrapped targets, and uses it in two roles. As a prior, the noise is sampled from an $\hat\omega$-weighted mixture of Gaussians (\emph{anchors}), each fitted to the data of one cell, so samples from this prior already roughly match the target's distribution over cells, including distant ones. As a coupling, each target sample is assigned to its cell and paired with noise from that cell's anchor, and only the mismatch between the cell occupancies at $(s,a)$ and at the next state is paired across cells, which keeps the TD fixed point exact (\emph{anchor coupling}). The noise-to-target paths are then short and cross less often (Fig.~\ref{fig:toy}b--e). Our contributions are:
\begin{itemize}[leftmargin=*,topsep=3pt,itemsep=4pt,parsep=0pt,partopsep=0pt]
  \item We propose \emph{anchor-TDF}, which uses a cell occupancy learned by categorical TD as both a prior and a noise--target coupling for TD-flows, whose target distribution is not known in advance. It lowers the regression error and places mass more accurately across temporal distances than a Gaussian source, most clearly in the near future (Sec.~\ref{sec:analysis}).
  \item We show that the TD fixed point stays $m^\pi$ for any $\hat\omega$ (Props.~\ref{prop:fixed} and~\ref{prop:minmove}), that the coupling removes interference between separated cells and bounds it otherwise, and that the samples' distribution over cells is off by at most the error of $\hat\omega$ plus the samples that leave their starting cell (Sec.~\ref{sec:theory}).
  \item We evaluate anchor-TDF on 24 DeepMind Control, point-mass and OGBench maze tasks, where it keeps likelihood comparable to the TD-flow baseline overall while lowering value-estimation error on 21 of 24 tasks (median 17--28\%) and EMD on 19 of 24, and in GPI it has the highest return on 12 of 16 DMC and point-mass tasks (one tied) and selects better policies on three of four mazes.
\end{itemize}

%% file: sections/background.tex
\section{Background}
\label{sec:background}

\paragraph{Occupancy and geometric horizon models.}
The discounted state occupancy of a policy $\pi$ is the distribution of the state visited at a geometrically distributed future time when starting from $(s,a)$ and following $\pi$,
\begin{equation}
  \begin{aligned}
  m^\pi(x\mid s,a)={}&(1-\gamma)\textstyle\sum_{t\ge0}\gamma^t\\
  &\cdot\Pr(s_{t+1}=x\mid s_0=s,a_0=a,\pi),
  \end{aligned}
\end{equation}
so the value of any reward $r$ is an expectation under it, $Q^\pi(s,a)=(1-\gamma)^{-1}\Ex_{X\sim m^\pi(\cdot\mid s,a)}[r(X)]$. The occupancy is the unique fixed point of the Bellman equation
\begin{equation}
  \label{eq:bellman}
  \begin{aligned}
  m^\pi(\cdot\mid s,a)={}&(1-\gamma)\,P(\cdot\mid s,a)\\
  &+\gamma\,\Ex_{s'\sim P(\cdot\mid s,a),\,a'\sim\pi(s')}\big[m^\pi(\cdot\mid s',a')\big].
  \end{aligned}
\end{equation}
With probability $1-\gamma$ the future state is the next state $s'$; otherwise it is drawn from the occupancy at $(s',\pi(s'))$. A GHM is a generative model of $m^\pi$, typically trained by TD on this equation. Once trained, it can evaluate $\pi$ under any reward by averaging $r$ over its samples, which also enables generalized policy improvement across policies.

\paragraph{Flow matching and couplings.}
Flow matching \citep{lipman2023flow,liu2023flow} learns a vector field $v_\theta(x,t)$ that transports a source $p_0$ to a target $p_1$: following $\dot x_t=v_\theta(x_t,t)$ from $x_0\sim p_0$ up to $t=1$ yields a sample of $p_1$. Given a coupling $\pi(X_0,X_1)$ with marginals $p_0$ and $p_1$, it regresses $v_\theta$ onto the velocity of the straight path $X_t=(1-t)X_0+tX_1$,
\begin{equation}
  \label{eq:fm}
  \begin{gathered}
  \mathcal L_{\mathrm{FM}}(\theta)=\Ex_{t,\,(X_0,X_1)\sim\pi}\big\|v_\theta(X_t,t)-(X_1-X_0)\big\|^2,\\
  v^\star(x,t)=\Ex\big[X_1-X_0\mid X_t=x\big].
  \end{gathered}
\end{equation}
The minimizer $v^\star$ generates $p_1$ for any coupling, but at each $x$ it is the average direction of all pairs whose paths pass through $x$. Under the independent coupling $\pi=p_0\otimes p_1$, when the target has distant modes, paths heading to different modes cross and $v^\star$ averages their directions \citep{liu2023flow,pooladian2023multisample,tong2024improving}; the generated trajectories then curve, and with limited capacity samples can land between the modes (Fig.~\ref{fig:toy}a). Minibatch optimal-transport couplings \citep{pooladian2023multisample,tong2024improving} and mixture sources fitted to the data \citep{luo2026mmfm} reduce this averaging, but neither carries over directly to TD-flows (Sec.~\ref{sec:related}).

\paragraph{Temporal-difference flows.}
TD-flows \citep{farebrother2025tdflow} learn a GHM with flow matching. The vector field $v_\theta(c,x,t)$ is conditioned on $c=(s,a)$, and the flow $\psi_t(\cdot\mid c)$ it generates carries $p_0$ to the model's estimate of $m^\pi(\cdot\mid c)$. It is trained by TD on Eq.~\eqref{eq:bellman}, with $m^\pi$ replaced by the occupancy $\bar m$ of a target network $\bar v$ (flow $\bar\psi$): the regression targets are samples of $(\Tc\bar m)(\cdot\mid c)=\Ex_{s'}\big[(1-\gamma)\delta_{s'}+\gamma\,\bar m(\cdot\mid c')\big]$ with $c'=(s',\pi(s'))$. Such a sample is the observed next state with probability $1-\gamma$, and otherwise a \emph{bootstrap sample} drawn from $\bar m(\cdot\mid c')$. We build on TD$^2$-CFM \citep{farebrother2025tdflow}, which learns the bootstrap part directly by matching the target field along its own flow, without drawing a target sample $X_1$, lowering the variance of the regression target; with $p_0=\Nc(0,I)$ and $t\sim\mathcal U[0,1]$ its objective is
\begin{equation}
  \label{eq:td2cfm}
  \begin{aligned}
  \mathcal L_{\mathrm{TD}^2}(\theta)=\;&(1-\gamma)\,\Ex_{X_0\sim p_0}\big\|v_\theta\big(c,(1-t)X_0+t\,s',t\big)\\
  &\qquad-(s'-X_0)\big\|^2\\
  &+\gamma\,\Ex_{Z\sim p_0}\big\|v_\theta\big(c,\bar\psi_t(Z\mid c'),t\big)\\
  &\qquad-\bar v\big(c',\bar\psi_t(Z\mid c'),t\big)\big\|^2 ,
  \end{aligned}
\end{equation}
where $(s,a,s')$ is drawn from the data. In both terms the noise is drawn from $\Nc(0,I)$ regardless of where the target lies, so, as with a fixed target, paths toward distant targets cross, and moreover the bootstrap target they head to changes with every update of $\bar v$. An optimal coupling of $p_0$ and $m^\pi$ would avoid the crossing, but it needs samples of $m^\pi$, whereas TD learning has samples of a bootstrap target that keeps changing. We settle for a coarser coupling that pairs noise and targets only at the level of cells, using an occupancy over cells that is much easier to learn (Section~\ref{sec:method}).

%% file: sections/method.tex
\section{Method}
\label{sec:method}

\subsection{Anchor-TDF}
\label{sec:core}

\paragraph{Cells, cell occupancy and the anchor prior.}
We partition the state space into $K$ cells. Each cell $k$ has a representative dataset state $a_k$, and a state $x$ belongs to the cell of its nearest representative under a distance $d$, $\kappa(x)=\arg\min_k d(x,a_k)$, a Voronoi partition. Anchor $k$ is the diagonal Gaussian $\Nc_k=\Nc(\mu_k,\operatorname{diag}\sigma_k^2)$ fitted to the dataset states in cell $k$. Integrating Eq.~\eqref{eq:bellman} over each cell, the true cell occupancy $\omega^\pi(k\mid c)=m^\pi(\{x:\kappa(x)=k\}\mid c)$ satisfies the same Bellman equation on $\Delta^{K-1}$, which we fit with a cross-entropy TD loss,
\begin{equation}
  \label{eq:omegaloss}
  \begin{gathered}
  \mathcal L_\omega=-\Ex\Big[\textstyle\sum_k y_k\log\hat\omega(k\mid c)\Big],\\
  y=\sg\big[(1-\gamma)\,e_{\kappa(s')}+\gamma\,\hat\omega_{\text{target}}(\cdot\mid c')\big].
  \end{gathered}
\end{equation}
where $e_k$ is the one-hot vector of cell $k$. Once trained, $\hat\omega$ is frozen, and the mixture of anchors weighted by it serves as the prior of the flow, which we call the \emph{anchor prior}: $p_{\mathrm{A}}(x\mid c)=\sum_k \hat\omega(k\mid c)\,\Nc_k(x)$. Appendix~\ref{app:anchors} describes how we choose $d$ and the cells.

\begin{figure*}[t]
  \centering
  \includegraphics[width=0.31\textwidth]{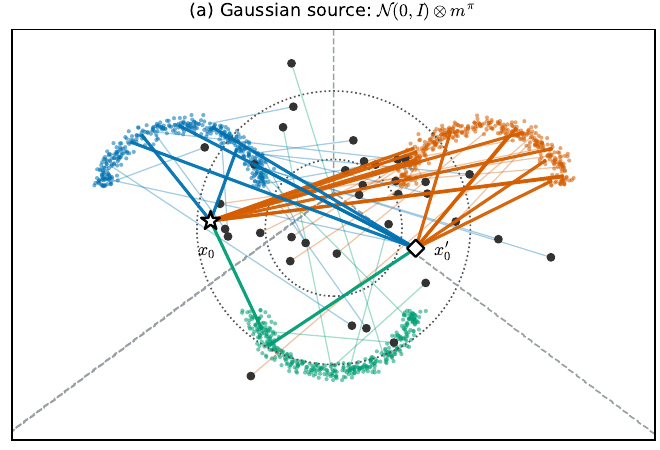}\hfill
  \includegraphics[width=0.31\textwidth]{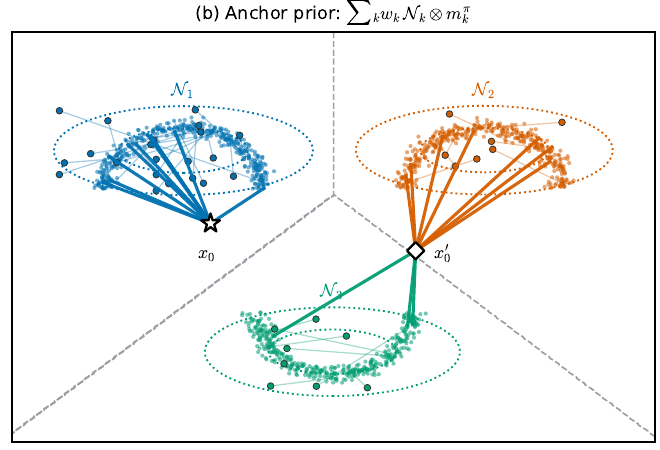}\hfill
  \includegraphics[width=0.235\textwidth]{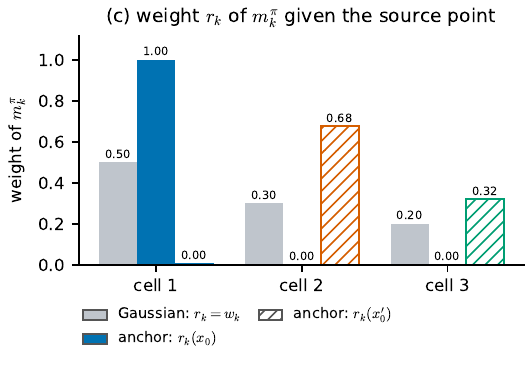}
  \caption{Anchor coupling for a target of three half-moon cells with cell occupancy $(0.5,0.3,0.2)$. (a) Gaussian source; (b) anchor prior (dotted ellipses: anchors $\Nc_k$); thick lines start at $x_0$ (star) and $x_0'$ (diamond). (c) Weights $r_k$ of Eq.~\eqref{eq:cellcond}: $r_k$ equals the cell occupancy for every $x_0$ under a Gaussian source; under the anchor prior $x_0$ is paired only with cell 1, $x_0'$ with the two cells whose anchors are near it.}
  \label{fig:split}
\end{figure*}

\paragraph{Exact cell occupancy: the anchor coupling.}
Assume for now that the true cell occupancy is known, $\hat\omega=\omega^\pi$. We replace the Gaussian source $\Nc(0,I)$ of TD$^2$-CFM with the anchor prior $p_{\mathrm{A}}(\cdot\mid c)$ and couple each component $\Nc_k$ with the part of the target that falls in cell $k$. Let $m^\pi_k(\cdot\mid c)$ be the occupancy restricted to cell $k$ and renormalized, so that $m^\pi(\cdot\mid c)=\sum_k\omega^\pi(k\mid c)\,m^\pi_k(\cdot\mid c)$. The \emph{anchor coupling} draws a cell $k\sim\omega^\pi(\cdot\mid c)$, then samples a noise from anchor $k$ and a target from cell $k$:
\begin{equation}
  \label{eq:cellcoupling}
  \Gamma_c(x_0,x_1)=\textstyle\sum_k \omega^\pi(k\mid c)\,\Nc_k(x_0)\,m^\pi_k(x_1\mid c),
\end{equation}
whose marginals are the anchor prior $p_{\mathrm{A}}(\cdot\mid c)$ and the occupancy $m^\pi(\cdot\mid c)$. The anchors are Gaussians with full support, so a source point $x_0$ can still be paired with every cell of the occupancy, as under the independent coupling $\Nc(0,I)\otimes m^\pi(\cdot\mid c)$ of a Gaussian source. What changes is the weight given to each cell. Given $x_0$, the target under both couplings is a weighted sum of the per-cell occupancies $m^\pi_k$; only the weights differ,
\begin{equation}
  \label{eq:cellcond}
  \begin{gathered}
  \Gamma_c(x_1\mid x_0)=\textstyle\sum_k r_k(x_0)\,m^\pi_k(x_1\mid c),\\
  r_k(x_0)=\begin{cases}\omega^\pi(k\mid c)\,\Nc_k(x_0)/p_{\mathrm{A}}(x_0\mid c) & \text{(anchor)},\\ \omega^\pi(k\mid c) & \text{(Gaussian)}.\end{cases}
  \end{gathered}
\end{equation}
A Gaussian source samples $x_0$ without regard to the cell occupancy, so it sends every $x_0$ to all cells in the same proportions $\omega^\pi(\cdot\mid c)$, however far they are; for example, in Figure~\ref{fig:split}a both marked source points $x_0$ and $x_0'$ are paired with all three cells, and their paths cross. The anchor prior instead uses the cell occupancy, which tells in advance how much of the target lies in each cell, to sample $x_0$: it reweights these proportions by $\Nc_k(x_0)/p_{\mathrm{A}}(x_0\mid c)$, the density of anchor $k$ relative to the whole prior at $x_0$, which is large near anchor $k$ and close to zero far from it. In Figure~\ref{fig:split}b, $x_0$ is paired only with cell 1 and $x_0'$ only with the two cells whose anchors are near it. A source point is therefore paired mostly with targets in nearby cells, and thus fewer paths to distant parts of the occupancy cross.

\paragraph{Exact cell occupancy: TD learning.}
In TD learning, $m^\pi$ is unknown and the targets are the next state $s'$ and bootstrap samples of the target model at $c'$. Each training pair has a \emph{source anchor} $k$, from which its noise $X_0\sim\Nc_k$ is sampled, and a \emph{target index} $k'$: the cell $\kappa(s')$ of a one-step target, and the anchor of the noise $Z$ that generates a bootstrap target $\bar\psi_1(Z\mid c')$. If transitions and policy are deterministic, the prior splits like the TD target, $w=(1-\gamma)\,e_{\kappa(s')}+\gamma\,w'$ with $w=\hat\omega(\cdot\mid c)$, $w'=\hat\omega(\cdot\mid c')$ (\emph{Bellman consistency}): the prior mass of each anchor $k$ equals the mass of targets with index $k$. Every anchor can therefore be paired only with targets of its own index, $k'=k$. The one-step branch pairs $X_0\sim\Nc_{\kappa(s')}$ with $s'$, and the bootstrap branch samples $k\sim w'$, $Z\sim\Nc_k$ and pairs $X_0=Z$ with $\bar\psi_1(Z\mid c')$, as TD-CFM(C) and TD$^2$-CFM do with Gaussian noise \citep{farebrother2025tdflow}. The noise of these pairs follows the prior $p_{\mathrm{A}}(\cdot\mid c)$ and their targets follow the TD target $(1-\gamma)\delta_{s'}+\gamma\,\bar m(\cdot\mid c')$, so the coupling changes only which noise meets which target. We call this \emph{exact anchor coupling}. The loss keeps the form and weights of TD$^2$-CFM,
\begin{equation}
  \label{eq:flowloss}
  \begin{aligned}
  \mathcal L_{\text{flow}}(\theta)=\;&(1-\gamma)\,\Ex_{X_0\sim\diffc{\Nc_{\kappa(s')}}}\big\|v_\theta\big(c,(1-t)X_0+t\,s',t\big)\\
  &\qquad-(s'-X_0)\big\|^2\\
  &+\gamma\,\Ex_{\diffc{k\sim w'},\,Z\sim\diffc{\Nc_k}}\big\|v_\theta\big(c,\bar\psi_t(Z\mid c'),t\big)\\
  &\qquad-\bar v\big(c',\bar\psi_t(Z\mid c'),t\big)\big\|^2 ,
  \end{aligned}
\end{equation}
with the differences from Eq.~\eqref{eq:td2cfm} in \diffc{color}.

\subsection{Practical anchor-TDF}
\label{sec:practical}
In practice Bellman consistency fails: $\hat\omega$ is a learned network, and with stochastic dynamics or policy it holds only in expectation over $(s',a')$. The targets of a transition then fall into the cells with weights $\nu=(1-\gamma)e_{\kappa(s')}+\gamma w'$ that differ from the prior weights $w$. The prior mass of an anchor $k$ then no longer equals the mass of targets with index $k$, so the exact anchor coupling no longer fits: part of the noise from anchor $k$ has no target of index $k$ to be paired with, and some indices have targets but too little noise. Changing the source to weights $\nu$ would restore the match but move the fixed point away from $m^\pi$. We therefore keep the source marginal at weights $w$, so the fixed point stays exact for any $\hat\omega$ (Prop.~\ref{prop:fixed}), and change only the coupling: a transport plan from the anchors to the target cells that pairs as much mass as possible with the same cell (a maximal coupling).

\paragraph{Inexact cell occupancy: pairing across cells.}
A pair with source anchor $k$ and target index $k'$ is a \emph{same-cell pair} if $k'=k$ and a \emph{cross-cell pair} otherwise; under the exact anchor coupling every pair is a same-cell pair. Under the maximal coupling only the part of the mass where $w$ and $\nu$ disagree is paired across cells: a fraction $\TV(w,\nu)$ of the pairs, and none when $w=\nu$. The construction has three steps. Step (1) splits the prior mass $w$ into a one-step share $q$ (total $1-\gamma$), paired with $s'$, and a bootstrap share $r=w-q$ (total $\gamma$), paired with bootstrap samples. Step (2) matches the bootstrap share $r$ to the target cells by a maximal coupling, and step (3) moves the noise of each cross-cell pair to the anchor of its target cell.
\begin{enumerate}[noitemsep,topsep=3pt,itemsep=2.5pt,parsep=0pt,partopsep=0pt,leftmargin=*,label=(\arabic*)]
  \item \emph{One-step plan} (blue in Figure~\ref{fig:splitapp}a,b). The source paired with $s'$ is taken from the part of each cell that the bootstrap targets do not need, its surplus $\mathrm{cap}_k=(w_k-\gamma w'_k)_+$. We take these surpluses from the anchors nearest to $s'$ first, in order of increasing $d(s',a_k)$, until mass $1-\gamma$ is collected; this is always possible since $\sum_k\mathrm{cap}_k\ge\sum_k(w_k-\gamma w'_k)=1-\gamma$. This gives the one-step share $q$ and the bootstrap share $r=w-q$; a one-step pair samples $k_1\sim q/(1-\gamma)$ and $X_0\sim\Nc_{k_1}$ and follows the straight path to $s'$.
  \item \emph{Bootstrap plan} (orange and hatched in Figure~\ref{fig:splitapp}a). The bootstrap share $r$ (total $\gamma$) is paired with bootstrap targets, which fall into the cells with weights $\gamma w'$, keeping as much source mass as possible with its own cell: draw an anchor $k\sim r/\gamma$ and sample $X_0^b\sim\Nc_k$. If anchor $k$ holds no more bootstrap mass than the targets in cell $k$ need ($r_k\le\gamma w'_k$), the source stays with cell $k$ ($k'=k$); otherwise only the mass its targets need, $\gamma w'_k$, stays (each source stays with probability $\gamma w'_k/r_k$), and the excess $r_k-\gamma w'_k$ goes to the cells short of source mass, in proportion to their shortfall $(\gamma w'-r)_+$. The resulting joint law $\Pi$ of $(k,k')$ is a maximal coupling of $r/\gamma$ and $w'$ (Appendix~\ref{app:proofs}).
  \item \emph{Bootstrap flow paths} (Figure~\ref{fig:splitapp}b). For a same-cell pair $Z=X_0^b$; for a cross-cell pair $Z$ is $X_0^b$ moved to anchor $k'$ by the $W_2$-optimal map. The target is $\bar\psi_1(Z\mid c')$, and the flow path is the target flow's trajectory from $Z$, shifted to start at $X_0^b$; the shift $X_0^b-Z$ is the \emph{offset} of the pair (Appendix~\ref{app:splitfig}).
\end{enumerate}
The loss is Eq.~\eqref{eq:flowloss} with these paths. With $\hat\omega=\omega^\pi$ and deterministic transitions every pair is a same-cell pair, and the construction reduces to the exact anchor coupling above (split and paths in Figure~\ref{fig:splitapp}).

\paragraph{Stabilizers.}
TD-flow training is fragile even with a Gaussian source \citep{venugopal2026gtse}, and pairing across cells is a further source of instability: the speed of the regression targets can blow up (Figure~\ref{fig:stab}a), and the few cross-cell pairs (0.4--1.8\% of the bootstrap pairs) drive it. A cross-cell pair carries a long offset between anchors, and a sample generated outside the data range comes back, through bootstrapping, as a target far from the data. We therefore add a variance-preserving prior shrink, which shortens the offsets, and a reflected flow, which keeps samples inside the data range; both lower the target speed (Figure~\ref{fig:stab}, Appendix~\ref{app:stabfig}).

\paragraph{Variance-preserving prior shrink.}
We pull each component towards the standard Gaussian with a factor $\lambda\in[0,1]$ ($\lambda=0$: Gaussian source; $\lambda=1$: no shrink; the value used per domain and its ablation are in Appendix~\ref{app:vp}),
\begin{equation}
  \mu_k\leftarrow\lambda\mu_k,\qquad \sigma_k^2\leftarrow\lambda^2\sigma_k^2+(1-\lambda^2).
\end{equation}
The shrink shortens the offsets of cross-cell pairs (Lemma~\ref{lem:w2}). A larger $\lambda$ separates the cells better, so interference falls, but lengthens the offsets; a smaller $\lambda$ is more stable but weakens the effect of the anchor coupling (Appendix~\ref{sec:whyshrink}).

\paragraph{Reflected flow.}
An unconstrained flow can generate samples outside the data range; reflected flow matching \citep{xie2024reflected} prevents this by reflecting the flow at the boundary of that range. In TD-flow such a sample also returns as a bootstrap target and worsens the error further. We therefore keep the flow inside the data box $B$ by reflection, with a prior truncated to $B$ (details in Appendix~\ref{app:reflect}). Proposition~\ref{prop:fixed} then holds for the reflected occupancy. The Gaussian baseline with the same reflection (\emph{gauss\_R}) isolates the anchor prior.

%% file: sections/theory.tex
\section{Analysis of the objective}
\label{sec:theory}

This section establishes three properties of the anchor coupling: it keeps the TD fixed point for any $\hat\omega$; it reduces the interference of a Gaussian source when the target cells are well separated, and degrades gracefully when $\hat\omega$ is inexact; and the cell masses of its samples follow $\hat\omega$ up to the flow's leakage.

\begin{proposition}[Unbiased fixed point]\label{prop:fixed}
For any $\hat\omega$, the pairs have source law $p_{\mathrm{A}}(\cdot\mid c)$, which does not depend on $(s',a')$, and target law $(1-\gamma)\delta_{s'}+\gamma\,\bar m(\cdot\mid c')$ with $\bar m(\cdot\mid c')=\bar\psi_1(\cdot\mid c')_\#p_{\mathrm{A}}(\cdot\mid c')$. Hence the regression minimizer transports $p_{\mathrm{A}}(\cdot\mid c)$ to $(\Tc\bar m)(\cdot\mid c)$, and the TD fixed point is $m^\pi$.
\end{proposition}
\noindent Proposition~\ref{prop:fixed} means that the coupling changes how hard the regression is, not its solution: an inexact $\hat\omega$ costs efficiency, not bias (proof in Appendix~\ref{app:proofs}).

\paragraph{Interference.}
When paths toward different targets cross at a point $x_t$, the regression target $x_1-x_0$ at that point is not unique, so part of the loss cannot be removed by any $v_\theta$. With $u_t(x)=\Ex[x_1-x_0\mid x_t=x]$, the law of total variance gives $\Ex\|v_\theta-(x_1-x_0)\|^2=\Ex\|v_\theta-u_t\|^2+\Icf(\pi)$ with $\Icf(\pi)=\Ex_t\Ex_{x_t}\Var(x_1-x_0\mid x_t)$, which we call the \emph{interference} of the coupling $\pi$ (Appendix~\ref{app:interfdecomp}). It leaves the minimizer unchanged but adds noise to every gradient \citep{tong2024improving,farebrother2025tdflow}. We bound its part due to not knowing the cell of the target, $\Icf_{\mathrm{bc}}$, and $\varepsilon_{\mathrm{mix}}$, how ambiguous that cell remains given $x_t$ (definitions in Appendix~\ref{app:theoryextra}).

\begin{proposition}[Interference with Gaussian cells; full statement in Appendix~\ref{app:theoryextra}]\label{prop:interfmain}
Let the target occupancy be $\sum_kw_k\Nc(\mu_k,s^2I)$ with between-cell variance $V_w=\sum_kw_k\|\mu_k-\bar\mu\|^2$ and $\Delta_{kl}=\|\mu_k-\mu_l\|$.
\begin{enumerate}[nosep,label=(\roman*)]
  \item With a Gaussian source and the independent coupling, $\Icf_{\mathrm{bc}}(0)=V_w$ and $\varepsilon_{\mathrm{mix}}(0)=1-\max_kw_k$, however far apart the target cells are.
  \item With the anchor coupling $\Gamma_c$ and source anchors $\Nc(\mu_k,\sigma^2I)$, for all $t\in[0,1]$, with $\xi_t=(1-t)^2\sigma^2+t^2s^2$,
  \begin{equation}
    \varepsilon_{\mathrm{mix}}(t)\le\sum_{k<l}\sqrt{w_kw_l}\,e^{-\Delta_{kl}^2/(8\xi_t)},
  \end{equation}
  and $\Icf_{\mathrm{bc}}(t)$ obeys a bound with the same exponential factors.
\end{enumerate}
\end{proposition}
\noindent A Gaussian source carries no information about the target's cell, so the whole between-cell variance stays in the loss, however well the cells are separated. Under the anchor coupling with the anchor prior, $x_0$ already identifies the cell, and both quantities decay exponentially in the squared separation of the cells, measured in units of their width; the bound is small once the cells are several widths apart ($\varepsilon_{\mathrm{mix}}\le0.14$ at $\Delta=4\sigma$ and $0.011$ at $6\sigma$; proofs in Appendix~\ref{app:proofs}). On the toy of Fig.~\ref{fig:toy}, ambiguous paths fall from 84\% with the Gaussian source to 0\% with exact weights and 3--23\% with inexact ones.

\noindent On our tasks, however, the occupancy spreads continuously across cell borders instead of forming isolated clusters, so neighbouring anchors overlap ($\Delta/\sigma$ of 0.6--1.7, Table~\ref{tab:emix}) and the target cells themselves are adjacent pieces of one connected occupancy ($\Delta/s$ of 2.1--3.7 on four of six tasks, near the value $\sqrt{12}\approx3.5$ of two halves of a uniform segment; 5.2--5.9 on point-mass and quadruped), and this bound says little. Whatever the separation of the cells, the interference is still at most the transport cost $\mathbb E\|x_1-x_0\|^2$, a loose bound (Prop.~\ref{prop:cellmassiii}(iii)); under the anchor coupling this cost includes only displacements within cells and does not grow with how far apart the cells lie, whereas with a Gaussian source it does (Prop.~\ref{prop:cellmassiii}(ii)). A lower transport cost means shorter source--target paths, which also make the sampling ODE easier to integrate \citep{liu2023flow,tong2024improving}. Because the bound is loose, Section~\ref{sec:interf} measures both the path length and the ambiguity directly on trained GHMs: the paths are shorter on all six tested tasks, and the target cell is less ambiguous along them on five, especially where the occupancy is clustered by cell.

\paragraph{Exact versus inexact $\hat\omega$.}
Proposition~\ref{prop:interfmain}(ii) assumes that every pair starts in its target's cell. With an inexact $\hat\omega$, some cells have less source mass than their bootstrap targets need, so part of the pairs must cross cells. The maximal coupling keeps this cross-cell mass as small as possible; for deterministic dynamics it is at most the Bellman residual of $\hat\omega$, $\TV\big(\hat\omega(\cdot\mid c),(1-\gamma)e_{\kappa(s')}+\gamma\hat\omega(\cdot\mid c')\big)$, and the bounds degrade by at most this mass (Prop.~\ref{prop:minmove}, Cor.~\ref{cor:inexact}).

\paragraph{Cell masses.}
Interference concerns how hard the regression is; the samples also need the right mass in each cell. With a Gaussian source, the small mass of a distant cell must be produced by the learned velocity field; with the anchor prior it is set by $\hat\omega$ before the flow starts.

\begin{proposition}[Cell masses: error of $\hat\omega$ plus leakage]\label{prop:cellmass}
Let the model sample a cell $k_0\sim\hat\omega(\cdot\mid c)$, $X_0\sim\Nc_{k_0}$ and output $X_1=\psi_1(X_0\mid c)$, let $\varepsilon_{\mathrm{leak}}(c)=\Pr[\kappa(X_1)\neq k_0]$ be the mass the flow moves out of the cell it started in, and let $\hat m_\kappa(\cdot\mid c)$ be the law of $\kappa(X_1)$.
Then $\TV\big(\hat m_\kappa(\cdot\mid c),\,\omega^\pi(\cdot\mid c)\big)\le\TV\big(\hat\omega(\cdot\mid c),\,\omega^\pi(\cdot\mid c)\big)+\varepsilon_{\mathrm{leak}}(c)$: every cell, distant or not, receives the mass $\hat\omega(k\mid c)$, with a total error of at most $\varepsilon_{\mathrm{leak}}(c)$.
\end{proposition}
\noindent A cell's mass is wrong only through a wrong start or a leak. The leak is not bounded, but the start has a TD guarantee: a small Bellman residual of $\hat\omega$ bounds $\TV(\hat\omega,\omega^\pi)$ (Prop.~\ref{prop:cellmassiii}).

%% file: sections/experiments.tex
\section{Experiments}
\label{sec:exp}
We evaluate anchor-TDF in two roles of a GHM: predicting the future state distribution of a fixed policy (Section~\ref{sec:single}) and, conditioned on a policy family, evaluating and selecting policies for generalized policy improvement (GPI; Section~\ref{sec:gpi}). Appendix~\ref{app:moreexp} details the purpose of each experiment and Appendix~\ref{app:gpisetup} describes GPI.

\subsection{Single-policy GHMs}
\label{sec:single}

\begin{table*}[!t]
  \caption{Per-task results: mean of 3 seeds at the final checkpoint after a fixed number of flow steps (3M on DMC, 8M/10M on mazes); bold = best; g\_R = gauss\_R. eff.$K$: effective number of occupied cells (exponential of the entropy of the true cell masses). Cell TV: the $\hat\omega$ column uses the cell masses predicted by $\hat\omega$ itself. \#1st column: number of metrics on which each method (ours/gauss/g\_R) is best for that task; \#1st row: number of tasks on which each method is best for each metric (in the GPI columns, each maze counts once and is judged by regret). The right block reports GPI (Section~\ref{sec:gpi} and Appendix~\ref{app:gpisetup}). On DMC it is the GPI return with 256 candidates drawn from the FB training distribution. On mazes it is the regret ($\downarrow$) of the GHM's pick among the candidate policies, with top-1 accuracy and Spearman $\rho$ ($\uparrow$) in small type, averaged over the five GPI tasks of each maze (not only the two tasks listed in the rows) and over two seeds on the large mazes and one on the giant mazes. DMC GPI uses 3 seeds.}
  \label{tab:pertask}
  \centering\scriptsize
  \setlength{\tabcolsep}{2.0pt}
  \begin{tabular}{lc ccc ccc ccc ccc c@{\hspace{8pt}}ccc}
    \toprule
    & & \multicolumn{3}{c}{NormNLL $\downarrow$} & \multicolumn{3}{c}{EMD $\downarrow$} & \multicolumn{3}{c}{MSE$(V)$ $\downarrow$} & \multicolumn{3}{c}{cell TV $\downarrow$} & \#1st & \multicolumn{3}{c}{\makecell{GPI return $\uparrow$ /\\ regret $\downarrow$ (top-1 $\uparrow$, $\rho$ $\uparrow$)}} \\
    \cmidrule(lr){3-5}\cmidrule(lr){6-8}\cmidrule(lr){9-11}\cmidrule(lr){12-14}\cmidrule(lr){16-18}
    Task & eff.$K$ & ours & gauss & g\_R & ours & gauss & g\_R & ours & gauss & g\_R & $\hat\omega$ & ours & gauss & o/g/g\_R & ours & gauss & g\_R \\
    \midrule
    cheetah/run & 1.0 & 1.673 & 1.686 & \textbf{1.661} & 174.5 & \textbf{166.5} & 172.3 & 280.5 & \textbf{221.8} & 268.6 & 0.018 & 0.089 & \textbf{0.079} & 0/2/1 & 293 & \textbf{299} & 256 \\
    cheetah/run-bwd & 1.0 & 1.731 & 1.722 & \textbf{1.651} & 228.2 & 246.7 & \textbf{225.5} & 273.4 & \textbf{259.6} & 259.9 & 0.001 & \textbf{0.111} & 0.191 & 0/1/2 & 238 & 234 & \textbf{282} \\
    cheetah/walk & 2.0 & 1.592 & 1.638 & \textbf{1.589} & 190.1 & 193.9 & \textbf{189.8} & \textbf{405.9} & 873.2 & 907.3 & 0.038 & \textbf{0.340} & 0.411 & 1/0/2 & \textbf{942} & 932 & 922 \\
    cheetah/walk-bwd & 1.0 & \textbf{1.546} & 1.568 & 1.573 & 193.0 & \textbf{192.1} & 199.1 & 2379 & 2472 & \textbf{2237} & 0.000 & \textbf{0.082} & 0.223 & 1/1/1 & \textbf{983} & 981 & 982 \\
    pm/reach-BL & 3.7 & \textbf{-2.762} & -2.604 & -2.669 & \textbf{0.0018} & 0.0026 & 0.0025 & \textbf{147.0} & 180.4 & 176.8 & 0.109 & \textbf{0.092} & 0.129 & 3/0/0 & 719 & 716 & \textbf{742} \\
    pm/reach-BR & 5.1 & \textbf{-2.938} & -2.821 & -2.892 & \textbf{0.0023} & \textbf{0.0023} & 0.0026 & \textbf{14.2} & 16.0 & 17.9 & 0.059 & \textbf{0.051} & 0.058 & 3/1/0 & \textbf{601} & 589 & 578 \\
    pm/reach-TL & 2.6 & -2.282 & \textbf{-2.396} & -2.379 & \textbf{0.0020} & 0.0022 & 0.0024 & \textbf{1042} & 1779 & 1628 & 0.269 & \textbf{0.078} & 0.101 & 2/1/0 & \textbf{735} & 662 & 643 \\
    pm/reach-TR & 3.8 & \textbf{-2.430} & -2.366 & -2.392 & \textbf{0.0028} & 0.0031 & 0.0031 & 189.1 & 179.2 & \textbf{171.6} & 0.105 & \textbf{0.153} & 0.158 & 2/0/1 & \textbf{736} & 562 & 723 \\
    pm/loop ($\gamma{=}0.995$) & 7.2 & \textbf{-2.091} & -1.922 & -1.995 & \textbf{0.0042} & 0.0052 & 0.0053 & \textbf{112.7} & 115.7 & 137.5 & 0.115 & \textbf{0.109} & 0.122 & 3/0/0 & \textbf{938} & \textbf{938} & 934 \\
    quadruped/run & 6.4 & 0.962 & 0.972 & \textbf{0.944} & \textbf{1050} & 1062 & 1055 & \textbf{71.5} & 89.7 & 95.9 & 0.290 & \textbf{0.376} & 0.421 & 2/0/1 & \textbf{511} & 484 & 503 \\
    quadruped/stand & 6.2 & 0.934 & 0.934 & \textbf{0.906} & \textbf{895.1} & 941.1 & 927.5 & \textbf{190.4} & 307.1 & 273.1 & 0.285 & \textbf{0.431} & 0.496 & 2/0/1 & \textbf{981} & 970 & 979 \\
    quadruped/walk & 6.1 & \textbf{0.955} & 1.003 & 0.958 & \textbf{969.4} & 990.0 & 974.6 & \textbf{119.4} & 226.8 & 169.3 & 0.285 & \textbf{0.277} & 0.356 & 3/0/0 & \textbf{630} & 491 & 475 \\
    walker/run & 3.0 & 0.782 & \textbf{0.710} & 0.733 & \textbf{322.6} & 331.7 & 327.4 & \textbf{171.7} & 339.4 & 359.8 & 0.205 & \textbf{0.457} & 0.546 & 2/1/0 & \textbf{309} & 288 & 283 \\
    walker/flip & 7.2 & 0.744 & \textbf{0.619} & 0.698 & \textbf{412.9} & 415.0 & 414.2 & \textbf{275.4} & 403.4 & 455.6 & 0.213 & \textbf{0.354} & 0.384 & 2/1/0 & \textbf{656} & 595 & 617 \\
    walker/stand & 5.2 & 0.745 & \textbf{0.628} & 0.713 & 401.5 & \textbf{399.0} & 406.3 & \textbf{157.2} & 266.3 & 356.5 & 0.312 & 0.382 & \textbf{0.380} & 1/2/0 & 793 & 786 & \textbf{803} \\
    walker/walk & 4.5 & 0.690 & \textbf{0.630} & 0.646 & 290.4 & 302.0 & \textbf{288.6} & \textbf{475.9} & 682.3 & 927.4 & 0.166 & \textbf{0.437} & 0.489 & 1/1/1 & \textbf{669} & 656 & 640 \\
\midrule
\multicolumn{18}{l}{\textit{OGBench mazes (seed mean at the flow budget; flow MLP $1024\times4$)}} \\
    antmaze-large / 1 & 7.1 & -0.140 & \textbf{-0.147} & -0.143 & \textbf{44} & 48 & 46 & \textbf{95} & 123 & 119 & 0.096 & \textbf{0.157} & 0.177 & 2/1/0 & \multirow{2}{*}{\makecell{.046\\[-1pt]{\tiny \textbf{.55}/\textbf{.80}}}} & \multirow{2}{*}{\makecell{\textbf{.042}\\[-1pt]{\tiny .48/.76}}} & \multirow{2}{*}{\makecell{.057\\[-1pt]{\tiny .50/.76}}}  \\
    antmaze-large / 2 & 6.9 & \textbf{-0.098} & -0.093 & -0.096 & \textbf{36} & 48 & 39 & \textbf{73} & 116 & 113 & 0.097 & \textbf{0.131} & 0.171 & 3/0/0 &  &  &   \\
    antmaze-giant / 1 & 6.2 & -0.138 & -0.133 & \textbf{-0.141} & \textbf{68} & 71 & 70 & \textbf{79} & 90 & 96 & 0.130 & \textbf{0.226} & 0.238 & 2/0/1 & \multirow{2}{*}{\makecell{\textbf{.034}\\[-1pt]{\tiny \textbf{.64}/\textbf{.80}}}} & \multirow{2}{*}{\makecell{.049\\[-1pt]{\tiny .43/.64}}} & \multirow{2}{*}{\makecell{.049\\[-1pt]{\tiny .54/.72}}}  \\
    antmaze-giant / 2 & 7.4 & -0.079 & -0.089 & \textbf{-0.091} & 87 & \textbf{85} & \textbf{85} & \textbf{129} & 159 & 163 & 0.139 & \textbf{0.219} & 0.222 & 1/1/2 &  &  &   \\
    humanoid-large / 1 & 7.3 & 0.040 & 0.049 & \textbf{0.034} & \textbf{651} & 662 & 657 & \textbf{103} & 136 & 134 & 0.168 & \textbf{0.208} & 0.214 & 2/0/1 & \multirow{2}{*}{\makecell{\textbf{.182}\\[-1pt]{\tiny \textbf{.35}/.45}}} & \multirow{2}{*}{\makecell{.216\\[-1pt]{\tiny .24/.45}}} & \multirow{2}{*}{\makecell{.212\\[-1pt]{\tiny .28/\textbf{.49}}}}  \\
    humanoid-large / 2 & 7.6 & 0.030 & 0.042 & \textbf{0.026} & \textbf{645} & 655 & 651 & \textbf{174} & 181 & 192 & 0.147 & \textbf{0.201} & 0.224 & 2/0/1 &  &  &   \\
    humanoid-giant / 1 & 6.4 & \textbf{0.091} & 0.097 & 0.094 & \textbf{680} & 701 & 685 & \textbf{122} & 142 & 138 & 0.123 & \textbf{0.221} & 0.246 & 3/0/0 & \multirow{2}{*}{\makecell{\textbf{.199}\\[-1pt]{\tiny \textbf{.18}/.41}}} & \multirow{2}{*}{\makecell{.212\\[-1pt]{\tiny .17/.42}}} & \multirow{2}{*}{\makecell{.205\\[-1pt]{\tiny .17/\textbf{.45}}}}  \\
    humanoid-giant / 2 & 5.8 & \textbf{0.076} & 0.094 & 0.080 & \textbf{674} & 688 & 681 & \textbf{121} & 140 & 135 & 0.111 & \textbf{0.216} & 0.239 & 3/0/0 &  &  &   \\
\midrule
    \#1st &  & 9 & 6 & 9 & 17 & 5 & 4 & 20 & 2 & 2 &  & 22 & 2 & 46/13/15 & 15 & 3 & 3 \\
    \bottomrule
  \end{tabular}
\end{table*}

\paragraph{Setup.}
We learn GHMs of fixed expert policies from offline exploratory data: ExORL RND datasets \citep{yarats2022exorl} on four DMC environments \citep{tassa2018dmc} with ReBRAC experts \citep{tarasov2023rebrac} ($\gamma=0.99$), and OGBench navigate datasets \citep{park2025ogbench} on four mazes with goal-conditioned LAVL experts \citep{kang2026lavl} ($\gamma=0.995$). All methods share one configuration (Appendix~\ref{app:moreexp}). Each run uses one GPU (NVIDIA RTX~3090 or B200); at 90--150 training steps per second on an RTX~3090, a maze GHM of 10M steps trains in 1--1.5 days. The number of cells and $\hat\omega$ steps per task are listed in Appendix~\ref{app:anchors}.

\paragraph{Baselines and metrics.}
We compare with TD$^2$-CFM \citep{farebrother2025tdflow}, the strongest or near-strongest TD-flow objective in most of their single-policy settings: \emph{gauss} uses its Gaussian source and \emph{gauss\_R} adds the reflected flow, so ours vs gauss\_R isolates the anchor prior and its coupling. Following TD-flow \citep{farebrother2025tdflow}, we report \emph{NormNLL} (per-dimension negative log-likelihood), \emph{EMD} between model and ground-truth samples, and \emph{MSE$(V)$} of the GHM value estimate against the Monte-Carlo value (details in Appendix~\ref{app:moreexp}). We also report \emph{cell TV}, the total variation distance between the true cell occupancy and the cell masses of the GHM samples (Appendix~\ref{app:celltv}).

\paragraph{Results.}
\label{sec:mazes}
Anchor-TDF gives the most accurate value estimates and samples while keeping likelihood on par (Table~\ref{tab:pertask}). Against gauss it lowers MSE$(V)$ on 21 of 24 tasks, including all eight mazes, by a median of 25\% on DMC and 17\% on the mazes, and EMD on 19 of 24; its samples also distribute mass over the cells more accurately on 22 of 24 tasks. Against gauss\_R, which also uses the reflected flow, the MSE$(V)$ reduction is even larger (28\% on DMC, 19\% on the mazes), so it is due to the anchor prior and its coupling rather than to reflection. The median NormNLL difference to either baseline is at most $0.013$; ours has the lowest NormNLL on 9 of the 24 tasks, and on most of the others it is within a few hundredths of a nat per dimension of the best baseline (median gap 0.018).

%% file: sections/gpi.tex
\subsection{Generalized policy improvement}
\label{sec:gpi}

Following TD-flow \citep{farebrother2025tdflow}, we condition GHMs on a policy family and, at every step, act with the candidate policy of largest GHM value \citep{barreto2017successor,borsa2019usfa} (setup in Appendix~\ref{app:gpisetup}). On DMC the family is the policy set $\pi_w$ of a forward-backward (FB) representation \citep{touati2021learning,touati2023zeroshot}, and anchor-TDF has the highest GPI return on 12 of the 16 DMC and point-mass tasks (one of them tied) (right block of Table~\ref{tab:pertask}). On the mazes, FB policies rarely get far from the start state, so goal-conditioned LAVL policies $\pi_g$ \citep{kang2026lavl}, which reach their goals, take the role of the FB family (Appendix~\ref{app:gpisetup}). This changes what the maze experiment measures. Each maze task rewards progress toward a single goal $g^\star$, whose optimal behavior is what the LAVL policy $\pi_{g^\star}$ is trained to do, and $\pi_{g^\star}$ is among the candidates. On DMC, GPI is a zero-shot improvement: the GHM is trained without rewards, and the FB task policy $\pi_{w_r}$, inferred from the reward, is suboptimal, so GPI can find better policies in the family. On the mazes there is little to improve on: GPI return is capped near the return of $\pi_{g^\star}$ itself and saturates for every GHM, so the experiment instead measures how well the GHM evaluates and selects policies (formal argument in Appendix~\ref{app:gpisetup}). We score how the GHM ranks the candidate policies against their Monte-Carlo values, which shows the effect of the anchor prior more clearly than return: the regret of the policy it picks, top-1 accuracy, and Spearman $\rho$ (Appendix~\ref{app:gpisetup}). Anchor-TDF has the lowest regret on three of the four mazes and is within 0.004 of gauss on antmaze-large (Table~\ref{tab:pertask}).

%% file: sections/analysis.tex
\section{What does the anchor prior change?}
\label{sec:analysis}
We show that the samples of the anchor prior do more than copy $\hat\omega$ (\S\ref{sec:anchorbias}), that they place mass at the right temporal distances from the start (\S\ref{sec:far}), that the coupling eases the regression (\S\ref{sec:interf}), and that the samples stay on the data (\S\ref{sec:offsupp}). More analyses are in Appendix~\ref{app:moreanalysis}.

\subsection{Do the samples only inherit $\hat\omega$?}
\label{sec:anchorbias}
If the anchors merely pulled samples into their starting cell, the cell masses of the samples would equal $\hat\omega$. They do not (cell-TV columns of Table~\ref{tab:pertask}): the flow both moves mass between cells and leaks some of it (Appendix~\ref{app:sec6}), and \textbf{the samples of anchor-TDF are closer to the truth than those of TD$^2$-CFM on 22 of 24 tasks.}

\subsection{Where the samples lie in temporal distance from the start state}
\label{sec:far}
We measure how accurately each GHM distributes its samples over temporal distance from the start state. For each start state we split the true occupancy samples into near, middle and far thirds by the temporal distance $\hat d$, and measure how far the model's share of samples in each third is from the true share, summed over the thirds ($\Sigma|\mathrm{err}|$; up to three seeds, 24 tasks; protocol in Appendix~\ref{app:sec6}). \textbf{Ours places its samples more accurately than gauss on 18 of 24 tasks ($p=0.023$) and than gauss\_R on 22 ($p<10^{-4}$)}, with the largest margins on point-mass, walker run and the antmazes; it is behind on cheetah, whose occupancy lies in one or two cells.

\subsection{Does the coupling make the regression easier?}
\label{sec:interf}
Under the anchor coupling each source starts at the anchor of its target's cell, so the source--target paths are short and stay near their own cell, where they cross paths toward other cells less often (Proposition~\ref{prop:interfmain}). We measure the regression error of the trained GHMs with true occupancy samples as targets, so that no bootstrap noise enters (Appendix~\ref{app:fmloss}). \textbf{Anchor-TDF has a lower error than TD$^2$-CFM at 59 of the 60 points}, by 5--45\% on average over $t$. The paths are indeed shorter ($\mathbb E\|x_1-x_0\|^2/d$ is 1.1--1.9 against 1.7--2.0 for gauss); this mean squared path length is itself an upper bound on the interference (Prop.~\ref{prop:cellmassiii}(iii)), though a loose one; measured directly, the target cell is also less ambiguous along the paths on five of six tasks: most on point-mass, whose occupancy is the most clustered by cell, and on par on humanoid-giant, whose occupancy is the least clustered (Table~\ref{tab:emix}).

\subsection{Do the samples stay on the data?}
\label{sec:offsupp}
Crossing paths can also leave samples between cells, where there are no data (Figure~\ref{fig:toy}). \textbf{Ours puts fewer samples off the data support than gauss on 17 of 23 tasks ($p=0.035$)}. Against gauss\_R, whose reflection already keeps samples on the support, the two are on par, yet ours still has a lower EMD on 19 of 24 tasks (definition and per-task shares in Appendix~\ref{app:offsupp}). The two parts of the method thus play different roles: reflection keeps samples on the support, and the anchors decide how the mass is spread over it.

%% file: sections/ablation.tex
\section{Ablations}
\label{sec:ablation}
Each ablation changes one component of anchor-TDF as used in Table~\ref{tab:pertask} and keeps the cells, flow budget and evaluation fixed (setup in Appendix~\ref{app:ablsetup}).

\noindent\textbf{Where do the mixture weights come from?}
Replacing $\hat\omega$ by uniform weights $1/K$ over the same anchors keeps the multi-modal source and the fixed point but removes the learned cell masses. \textbf{Uniform weights lose most of the sample-level gain but not the likelihood}: EMD is lower with learned weights on all seven tasks and MSE$(V)$ on six, while NormNLL differs little (Table~\ref{tab:ablcfull}). Likelihood is thus set mainly by the mixture source, the sample-level gain by the learned cell masses.
\noindent\textbf{Other components} (Appendix~\ref{app:moreablation}): without the prior shrink ($\lambda=1$) the flow-target speed spikes and NormNLL is worse on every task tested; $K=4$ is worse than the cap-rule $K$ in MSE$(V)$ on all three tasks tested, while more cells can lower it further (Appendix~\ref{app:ablK}); cells built from a Euclidean instead of the temporal distance are worse on all four tasks tested, with MSE$(V)$ up to 42\% higher (Table~\ref{tab:abldist}).

%% file: sections/related.tex
\section{Related work}
\label{sec:related}
\paragraph{Occupancy models.} $\gamma$-models \citep{janner2020gamma} and TD-flows \citep{farebrother2025tdflow} learn generative occupancy models with TD, and follow-ups extend TD-flows \citep{farebrother2026jumpy,zheng2025infom,lawson2026tdaug,uhrich2026drift,venugopal2026gtse}; all keep the standard Gaussian source, which we replace. Successor features \citep{dayan1993improving,barreto2017successor}, forward-backward representations \citep{touati2021learning,touati2023zeroshot} and proto-value networks \citep{farebrother2023pvn} model expected features or the occupancy of state regions; for a partition into cells the latter is our cell occupancy, used here to place the source rather than as a representation.

\paragraph{Couplings and sources.} Minibatch optimal transport \citep{pooladian2023multisample,tong2024improving}, reflow \citep{liu2023flow} and data-dependent couplings \citep{albergo2024couplings} change the pairing, and fitted or mixture sources \citep{lee2022priorgrad,luo2026mmfm,nayal2026mixflow} change the source. All are built for fixed data, whereas a TD-flow has a separate target for each $(s,a)$, built in part from the model's own samples and changing during training. We instead learn the occupancy of $(s,a)$ over cells with categorical TD and use it to build both the source and the coupling (Appendix~\ref{app:related}).

%% file: sections/conclusion.tex
\section{Limitations and conclusion}
\label{sec:conclusion}

\paragraph{Limitations.}
Anchor-TDF relies on a cell structure, which needs additional training and a choice of the cell count. Its benefit depends on that structure: where the occupancy sits in one cell, the prior adds little. The coupling reduces only the interference between cells, not within them (Appendix~\ref{app:interfdecomp}).

\paragraph{Conclusion.}
Anchor-TDF replaces the Gaussian source of TD-flow with a mixture over state-space cells, weighted by a cell occupancy $\hat\omega$ learned by categorical TD, and samples each target's source point from its own cell's component, which lowers the flow-matching error, while the true occupancy remains the fixed point. On 16 DMC and point-mass tasks and eight OGBench mazes it keeps likelihood on par with TD$^2$-CFM and lowers both value error (21 of 24 tasks) and sample EMD (19 of 24), and the more accurate values lead to better GPI. %

%% file: sections/appendix.tex
\section{Extended related work}
\label{app:related}
\paragraph{Occupancy models.}
Successor representations \citep{dayan1993improving} and successor features \citep{barreto2017successor,borsa2019usfa} model expected discounted features; $\gamma$-models \citep{janner2020gamma} learn generative occupancy models with TD, and TD-flows \citep{farebrother2025tdflow} use flow matching and introduce the coupled and TD$^2$ variants we build on. Follow-ups add horizon consistency across timescales \citep{farebrother2026jumpy}, latent intentions with GPI \citep{zheng2025infom}, goal imagination for policy learning \citep{lawson2026tdaug}, one-step drifting generators \citep{uhrich2026drift}, and TD-learned time scores for occupancy densities \citep{venugopal2026gtse}, who also report TD-flows diverging on point mazes. All of them keep the standard Gaussian source; our change is to that source. Forward-backward representations \citep{touati2021learning,touati2023zeroshot} learn a low-rank occupancy model for a family of policies. Proto-value networks \citep{farebrother2023pvn} train, as auxiliary tasks, value functions whose cumulants are indicators of (random) regions of the state space, i.e.\ the discounted occupancy of those regions learned with TD; with a partition into cells this is exactly our cell occupancy $\omega^\pi(\cdot\mid s,a)$, which we use not as a representation but to place the source mass and the coupling of a TD-flow. Video occupancy models \citep{tomar2024voc} quantize observations into tokens and model the occupancy of tokens autoregressively; there the discrete code is the model, whereas our coarse cells only weight the source of a continuous flow.

\paragraph{Flow matching and couplings.}
With an independent source, flow-matching paths \citep{lipman2023flow,liu2023flow} from different modes cross. Minibatch optimal transport \citep{pooladian2023multisample,tong2024improving}, reflow \citep{liu2023flow} and data-dependent couplings \citep{albergo2024couplings} change the pairing; PriorGrad \citep{lee2022priorgrad} and MM-FM \citep{luo2026mmfm} change the source, the latter by a Gaussian mixture fitted to the data with nearest-mode pairing. MixFlow \citep{nayal2026mixflow} mixes a fixed and a learned source, and coupled Gaussian mixtures \citep{ducotterd2026guidance} pair data points with mixture components by entropic optimal transport. \citet{lee2025source} show that a fitted source can hurt when it omits modes or is over-concentrated, which correspond to an underestimated cell in $\hat\omega$ and to unshrunk components. All of these are built for fixed data targets, where the target and its mode are observed when the pair is built. In a TD-flow the targets are partly generated by the model and the weights must be the never-observed occupancy of $(s,a)$ over cells, which we learn with a categorical TD model.

\paragraph{Couplings for TD-flows.}
Among the TD-flow variants \citep{farebrother2025tdflow}, TD-CFM regresses onto the straight path from independent Gaussian noise to a bootstrap sample, and TD-CFM(C) and TD$^2$-CFM pair each bootstrap sample with the Gaussian noise that generated it, which is still drawn independently of where the target lies. Neither kind of method above carries over directly. Minibatch optimal transport needs a batch that covers the target, but a TD-flow has one target per $(s,a)$, whose spread also grows with the horizon, while a batch holds one or a few target samples per conditioning; pairing the bootstrap noise differently would also change the sample it generates. Reflow, data-dependent couplings and fitted or mixture sources are built from the target in advance, whereas the TD target is built in part from the model's own samples and keeps changing.

\section{2D toy of Figure~\ref{fig:toy}}
\label{app:toy}
\paragraph{Setup.} The toy has three cells A, B, C with centres $(-2.6,-1.6)$, $(2.4,2.3)$ and $(2.6,-2.1)$, isotropic data of standard deviation 0.33 around each centre, and true cell occupancy $(.30,.50,.20)$. Each panel builds 900 training pairs (source point, data point) with its source and coupling, fits a velocity field to them by kernel regression, which mimics a network of limited resolution (Nadaraya--Watson, bandwidth 0.45, 20 time bins), and integrates this field from 2000 fresh source points. The targets are fixed data points, not bootstrapped samples as in a TD-flow.

\paragraph{Panels.} (a) The Gaussian source $\Nc(0,I)$ with independent coupling, as in TD$^2$-CFM. (a$'$) The same source truncated to the data box (data range widened by 8\% per side), with the sampler folding the state back into the box after every Euler step, as in our reflected flow. (b)--(e) The anchor source: a component $k\sim\hat\omega$ is drawn and $X_0\sim\Nc(\mu_k,0.55^2I)$. Our coupling pairs a source of component $k$ with data of cell $k$, and pairs the excess mass of over-weighted cells with data of under-weighted cells (cross-cell pairs, red dashed in the figure). The panels differ in $\hat\omega$ and in whether this correction is applied: (b) exact $\hat\omega$, where the correction moves no pair; (c) slightly wrong $\hat\omega=(.325,.485,.19)$ (TV $.025$), where it moves 3\% of the pairs; (d) badly wrong $\hat\omega=(.30,.20,.50)$ (TV $.30$) without the correction, i.e.\ the exact anchor coupling applied as if $\hat\omega$ were exact; (e) the same wrong $\hat\omega$ with our correction, which moves 30\% of the pairs. Panels (b), (c) and (e) use the same 900 data points. The toy is simple enough that the reflected flow is not needed: almost no samples leave the data box with any source, so panels (b)--(e) use no reflection.

\paragraph{Metrics.} \emph{Cell masses}: each sample is assigned to its nearest centre; \emph{TV} is the total variation distance between these masses and the true occupancy. \emph{Ambiguous paths}: the fraction of training paths for which, among the paths passing near it at $t=0.25$ (weighted by a Gaussian kernel of width 0.3), no single target cell accounts for more than 90\% of the total weight; this estimates $\varepsilon_{\mathrm{mix}}$ of Proposition~\ref{prop:interf}. \emph{Samples outside cells}: the fraction of generated samples farther than $3\times0.33$ from every centre.

\paragraph{Results.} The cell masses of the samples match the truth within the seed-to-seed spread of the toy ($\pm0.02$) in panels (a), (a$'$), (b), (c) and (e). In panel (d) they copy the wrong $\hat\omega$ ($.29/.20/.51$) and are far from the truth (TV $.31$): without the correction, the samples inherit the errors of $\hat\omega$. Across panels, the larger the share of ambiguous paths, the more samples fall between cells: with the Gaussian source 80--84\% of the paths are ambiguous and 18--19\% of the samples fall between cells, against 0\% and 7\% with exact anchor weights (b) and 23\% and 12\% with our correction under badly wrong weights (e). Where paths toward different cells overlap, the fitted field averages their directions and sends samples between the cells. In a TD-flow, such samples would also be fed back as bootstrap targets.

\section{Pairing across cells, illustrated}
\label{app:splitfig}
\begin{figure*}[h]
  \centering
  \includegraphics[width=\textwidth]{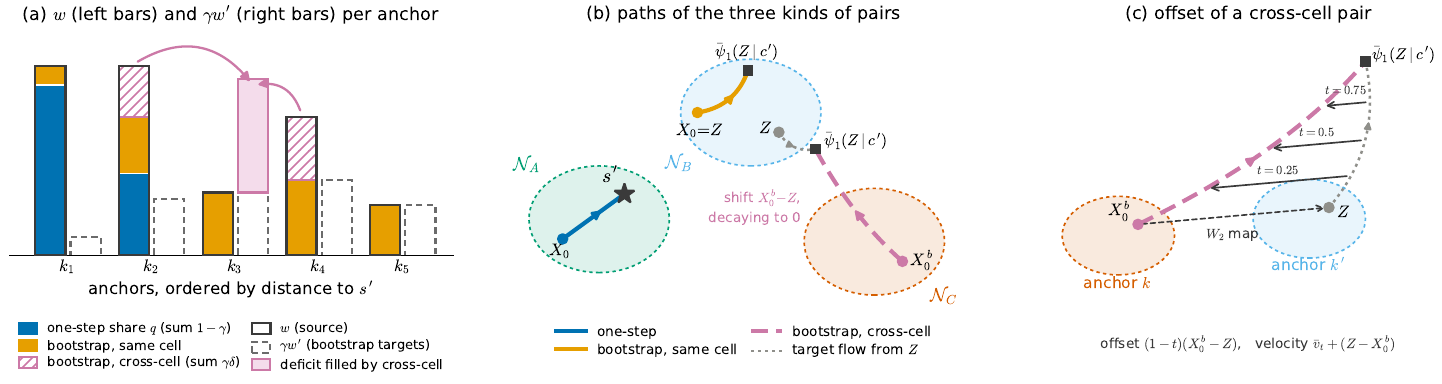}
  \caption{Pairing across cells. (a) Per anchor, source weights $w$ (left) and bootstrap targets $\gamma w'$ (right); one-step share (blue, step 1); bootstrap share kept on its anchor (orange) or sent to anchors in deficit (hatched $\to$ shaded, step 2). (b) The resulting paths (steps 1 and 3); squares are the bootstrap targets $\bar\psi_1(Z\mid c')$. (c) Offset of a cross-cell pair (step 3): $X_0^b$ is mapped to $Z$ at anchor $k'$ by the $W_2$ map; the training path (dashed) is the target flow from $Z$ (dotted) shifted by $(1-t)(X_0^b-Z)$, which vanishes at $t=1$.}
  \label{fig:splitapp}
\end{figure*}

Figure~\ref{fig:splitapp} illustrates the three steps of the pairing across cells (Section~\ref{sec:practical}) for one transition. Panel (a) shows steps (1) and (2) per anchor: the prior mass $w$ is split into a one-step share, paired with $s'$, and a bootstrap share; the bootstrap share stays on its anchor where its targets need it, and the excess is sent to the anchors that are short of source mass. Panel (b) shows the paths of the resulting three kinds of pairs, and panel (c) the offset of a cross-cell pair.

\paragraph{Bootstrap flow paths (step (3)).} A bootstrap pair with source $X_0^b\sim\Nc_k$ and target index $k'$ first maps its source to anchor $k'$. For a same-cell pair ($k'=k$) the source is kept, $Z=X_0^b$; for a cross-cell pair it is moved by the $W_2$-optimal map between the two Gaussians, $Z=\mu_{k'}+(\sigma_{k'}/\sigma_{k})\odot(X_0^b-\mu_{k})$ (Lemma~\ref{lem:w2}). The bootstrap target is $\bar\psi_1(Z\mid c')$, and the training path is the target flow from $Z$, shifted to start at $X_0^b$:
\begin{equation*}
X_t=\bar\psi_t(Z\mid c')+(1-t)(X_0^b-Z),\qquad \dot X_t=\bar v_t\big(\bar\psi_t(Z\mid c')\mid c'\big)+(Z-X_0^b).
\end{equation*}
The offset $(1-t)(X_0^b-Z)$ is zero for a same-cell pair; for a cross-cell pair it shrinks linearly to zero at $t=1$, and it adds the constant velocity $Z-X_0^b$ to the target flow (panel (c)).

\paragraph{Why cross-cell pairs can destabilize training.} Cross-cell pairs are few (0.4--1.8\% of the bootstrap pairs) but carry large velocities, for two reasons. Anchors lie farther apart than the paths of a Gaussian source, so the offset $X_0^b-Z$ is long and its constant velocity is large, and bootstrapping spreads this velocity over the field. In addition, a sample pushed outside the data range by integration error returns as a bootstrap target far from the data, and the field has to grow to pull it back. We do not drop these pairs, because doing so biases the fixed point; instead, the prior shrink and the reflected flow address the two causes (Section~\ref{sec:practical}).

\section{Anchor construction}
\label{app:anchors}
\paragraph{Overview.} We build the cells with a learned temporal distance $\hat d$, so that a cell groups states that are few steps apart, in two stages: a policy-independent fine cover of the dataset, followed by a merge of rarely visited cells guided by $\hat\omega$. Neither the method nor Proposition~\ref{prop:fixed} depends on this choice; it affects only how well the cells are separated and how informative $\hat\omega$ is.

\paragraph{Temporal distance.} We use $\hat d(x,y)=\|\phi(x)-\phi(y)\|$ with a 32-dimensional HILP embedding $\phi$ \citep{park2024hilp} trained on the offline dataset, without rewards or a policy; $\hat d(x,y)$ approximates the number of steps from $x$ to $y$. Each cell $k$ also carries the Gaussian $\Nc_k$ of the anchor prior (Section~\ref{sec:method}): a diagonal Gaussian whose mean and per-dimension standard deviation are those of the cell's states, computed in standardized coordinates with a standard deviation floor of 0.05.

\paragraph{Other distances.} Any distance can replace $\hat d$ in the cover, the cell assignment and the merge. The TD fixed point stays exact (Proposition~\ref{prop:fixed}); only the separation of the cells and the informativeness of $\hat\omega$ change. A Euclidean distance in standardized coordinates needs no pretraining, but it can put states that are close in space and far in time, e.g.\ on the two sides of a maze wall, into the same cell; Table~\ref{tab:abldist} compares the two.

\paragraph{Fine cover.} We select anchors from a pool of dataset states by farthest-point sampling: starting from one anchor, we repeatedly add the state whose distance to its nearest anchor is largest, until every state lies within distance $r$ of some anchor. We bisect $r$ until this gives 128 anchors. Each state is then assigned to its $\hat d$-nearest anchor, so the cells are the $\hat d$-Voronoi cells of the anchors. Farthest-point sampling can also place anchors on isolated outliers, whose cells contain almost no states. We therefore rebalance by swapping anchors: while some cell holds less than 0.2\% of the pool, we remove its anchor, and its states join their next $\hat d$-nearest anchors. We then split the largest cell in two by promoting one of its states to an anchor, chosen so that about half of the cell's states are $\hat d$-closer to it than to the current anchor; these states form the new cell. Each swap thus keeps the number of cells at 128.

\paragraph{Fine cell occupancy.} We train $\hat\omega$ on the 128 fine cells with the TD cross-entropy loss of Section~\ref{sec:method} for 1M steps, with the same discount as the GHM. No rollouts and no flow samples are used.

\paragraph{Cap-merge.} The fine cover has far more cells than the policy needs. We merge them into $K\approx8$ cells, guided by the fine $\hat\omega$, so that the cells stay small where the policy goes often and become large where it rarely goes.

\emph{Quantities.} For $N=1000$ start states $s_i$ from the pool, let $W_{ig}=\hat\omega(g\mid s_i,\pi(s_i))$ be the occupancy of cell $g$ from $s_i$. Two summaries of $W$ drive the merge:
\begin{itemize}
\item $\bar W_g=\frac1N\sum_i W_{ig}$, the occupancy that cell $g$ receives on average over all start states (not only over the states inside $g$). Cells with small $\bar W_g$ are merged first.
\item $T(W)=\frac1N\sum_i\max_g W_{ig}$, the mean mass of the top cell, which measures how concentrated the occupancy is. $T$ close to 1 means that from most start states a single cell receives almost all the occupancy. Then $\hat\omega$ predicts nearly the same cell for every start state and says little about where the policy goes, and the anchor prior reduces to one broad Gaussian.
\end{itemize}

\emph{Cap.} The merge keeps $T\le\max(c,T(W_{\text{fine}}))$. The cap $c\in(0,1)$ is a hyperparameter that controls the final number of cells: a larger $c$ allows more merges and thus gives fewer cells. If the fine cells already exceed the cap, the bound is $T(W_{\text{fine}})$, so that merging must not concentrate the occupancy further.

\emph{Procedure.} The merge works on groups of fine cells; each group has a representative anchor, used to find its nearest group.
\begin{enumerate}
\item Initially each fine cell is its own group, represented by its anchor.
\item Take the group $g$ with the smallest $\bar W_g$ that is not blocked, and the group $h$ whose representative is $\hat d$-nearest to that of $g$.
\item Merging $g$ into $h$ replaces $W_{ih}$ by $W_{ih}+W_{ig}$ for every $s_i$. If the result satisfies the cap, merge them and clear all blocks, since the merge changes $W$ and a blocked group may now be mergeable. Otherwise mark $g$ as blocked, i.e.\ skipped for now.
\item Repeat from step 2 until every group is blocked, i.e.\ no further merge satisfies the cap.
\end{enumerate}
A merged cell is the union of its fine Voronoi cells; its Gaussian $\Nc_k$ is refitted to the states of the union, and the representative of $h$ is kept. Because light groups are merged first, the fine cells in regions that the policy rarely visits are merged together, so that such a region ends up as one or a few cells, each spanning many fine cells. The fine cells in regions that carry much of the policy's occupancy are merged last, so these regions stay divided into more, smaller cells, as long as the cap allows.

\paragraph{Choice of $K$.} We do not set $K$ directly; it follows from the cap $c$. For each $c\in\{0.10,0.15,\dots,0.95\}$ we run the merge and record the resulting number of cells, and we use the cap whose $K$ is closest to 8, taking the smaller $K$ on ties. This gives $K$ between 6 and 9 in our single-policy experiments. We aim at $K\approx8$ because few cells make $\hat\omega$ easy to learn but the prior coarse, while many cells make the prior sharp but $\hat\omega$ harder to learn; Appendix~\ref{app:ablK} varies $K$. For the policy family in GPI, the merge uses $W$ averaged over start states and sampled task vectors $w$, which gives one cell set shared by the whole family, and we take the cap whose $K$ is closest to 12 instead of 8 (11--13 cells), chosen in a sweep over $K\approx8$, 12 and 16 on representative environments.

\paragraph{Retraining $\hat\omega$.} After the merge, $\hat\omega$ is retrained from scratch on the merged cells: the $\hat\omega$ trained on the fine cells only provides $W$ for the merge, and the flow uses an $\hat\omega$ whose outputs and bootstrap targets are defined on the final $K$ cells. Table~\ref{tab:kcap} lists $K$ and the cap per task.

\begin{table}[h]
\caption{Cells per task: number of cells $K$ and cap $c$ (seed 0).}
\label{tab:kcap}
\centering\scriptsize
\setlength{\tabcolsep}{3pt}
\begin{tabular}{lcc@{\hspace{12pt}}lcc}
\toprule
task & $K$ & cap & task & $K$ & cap \\
\midrule
cheetah/run & 8 & .80 & walker/run & 6 & .35 \\
cheetah/run-bwd & 9 & .75 & walker/flip & 8 & .25 \\
cheetah/walk & 8 & .85 & walker/stand & 7 & .30 \\
cheetah/walk-bwd & 7 & .75 & walker/walk & 7 & .30 \\
pm/reach-BL & 7 & .65 & antmaze-large/1 & 8 & .45 \\
pm/reach-BR & 7 & .60 & antmaze-large/2 & 7 & .45 \\
pm/reach-TL & 7 & .60 & antmaze-giant/1 & 7 & .65 \\
pm/reach-TR & 8 & .60 & antmaze-giant/2 & 8 & .65 \\
pm/loop & 8 & .35 & humanoid-large/1 & 8 & .60 \\
quadruped/run & 7 & .30 & humanoid-large/2 & 8 & .60 \\
quadruped/stand & 8 & .30 & humanoid-giant/1 & 8 & .70 \\
quadruped/walk & 8 & .25 & humanoid-giant/2 & 6 & .75 \\
\bottomrule
\end{tabular}
\end{table}

\section{Reflected flow}
\label{app:reflect}
Reflection keeps a generative process inside a bounded domain by mirroring it at the boundary. It was introduced for diffusion models \citep{lou2023reflected,fishman2023constrained} and for flow matching \citep{xie2024reflected}. We use it to keep the samples of the TD-flow, which return as bootstrap targets, inside the data range.

\subsection{Implementation}
\paragraph{Data box and fold.} Per dimension, $B=[\ell,h]$ is the range of the training states, widened on each side by a small margin, and $L=h-\ell$. A point outside $B$ is mapped back by mirror reflection at the faces of $B$:
\begin{equation}
  \label{eq:fold}
  \mathrm{fold}(x)=\ell+L\,\Big|\Big(\tfrac{x-\ell}{L}+1\Big)\bmod 2-1\Big|,\qquad \partial\,\mathrm{fold}/\partial x=\operatorname{diag}(\sigma),\ \sigma\in\{\pm1\}^d .
\end{equation}
The fold is the identity inside $B$; a point that overshoots $h$ by $\delta$ is mapped to $h-\delta$, and likewise at $\ell$; a point that overshoots by more than $L$ is reflected repeatedly. The fold acts on each dimension separately, and $\sigma_j=-1$ if dimension $j$ is reflected an odd number of times and $+1$ otherwise.

\paragraph{Prior.} Each prior component $\Nc_k$ is truncated to $B$ and sampled by its per-dimension inverse CDF. Its density is $\Nc_k(x)/\Nc_k(B)$, so $\log p_{\mathrm{A}}$ gains $-\log\Nc_k(B)$, which is available in closed form for a diagonal Gaussian.

\paragraph{Integration.} Sampling, the likelihood and the bootstrap sample $\bar\psi_t(Z\mid c')$ all use the reflected Euler step $x\leftarrow\mathrm{fold}\big(x+\Delta t\,v_\theta(c,x,t)\big)$, i.e.\ the reflection scheme of \citet{xie2024reflected} for a box, applied after each Euler step.

\paragraph{Regression targets.} The one-step path joins two points of the convex set $B$ and needs no fold, and a same-cell bootstrap pair follows the reflected bootstrap path with target $\bar v$. The offset path of a cross-cell pair (Appendix~\ref{app:splitfig}) can leave $B$, so we fold it and flip the sign of its target accordingly:
\begin{equation}
  \label{eq:reflect-offset}
  X_t=\mathrm{fold}\big(\bar\psi_t(Z)+(1-t)(X_0-Z)\big),\qquad u_t=\sigma\odot\big(\bar v(c',\bar\psi_t(Z),t)+Z-X_0\big),
\end{equation}
where $\sigma$ is the sign of the fold at the unfolded point. Except at the instants where the path crosses a face of $B$, $u_t$ is the exact time derivative of $X_t$. This step has no counterpart in \citet{xie2024reflected}, whose conditional paths are straight lines that stay inside a convex domain.

\paragraph{Fixed point and likelihood.} All endpoints stay in $B$, so the fixed point is the reflected occupancy; since $B$ contains the data range, the reflected occupancy coincides with the true occupancy, and Proposition~\ref{prop:fixed} applies unchanged. The fold is a piecewise isometry ($|\det\partial\,\mathrm{fold}/\partial x|=1$), so it leaves the divergence term along a path unchanged. Because the fold is many-to-one, however, the likelihood computed along one reflected path is a lower bound on the density, i.e.\ the reported NLL is conservative. The gap is confined to points within one integration step of the boundary and vanishes as the step size goes to zero.

\section{Observation normalization}
\label{app:obsnorm}
The GHM (flow and $\hat\omega$) takes standardized observations as input and generates in standardized coordinates: each dimension is shifted and scaled by the mean and standard deviation of the training states, and samples are mapped back before evaluation (anchors, the data box $B$ and all metrics live in the original coordinates). TD-flow~\citep{farebrother2025tdflow} does not describe such a normalization. In our early runs without it, the GHM performed much worse; with it, training worked, and we use it for every GHM (ours, gauss and gauss\_R alike). The FB policies follow the TD-flow settings and do not normalize observations.

\section{Theory: statements and proofs}
\label{app:theoryextra}\label{app:proofs}
This section states the results of Section~\ref{sec:theory} in full, each followed by its proof.

\subsection{Unbiased fixed point (Proposition~\ref{prop:fixed})}
\medskip\noindent\textbf{Proposition~\ref{prop:fixed}} (Unbiased fixed point; restated)\textbf{.} \textit{For any $\hat\omega$, the pairs have source law $p_{\mathrm{A}}(\cdot\mid c)$, which does not depend on $(s',a')$, and target law $(1-\gamma)\delta_{s'}+\gamma\,\bar m(\cdot\mid c')$ with $\bar m(\cdot\mid c')=\bar\psi_1(\cdot\mid c')_\#p_{\mathrm{A}}(\cdot\mid c')$. Hence the regression minimizer transports $p_{\mathrm{A}}(\cdot\mid c)$ to $(\Tc\bar m)(\cdot\mid c)$, and the TD fixed point is $m^\pi$.}
\medskip
\emph{Proof idea.} For any coupling of $X_0$ and $X_1$, the MSE minimizer $v^\star(x,t)=\Ex[\dot X_t\mid X_t=x]$ generates a flow that maps the law of $X_0$ to the law of $X_1$. It therefore suffices to check, at each $c$, that the pairs used for training have (1) source law $p_{\mathrm{A}}(\cdot\mid c)$, the prior sampled at inference, and (2) target law $(\Tc\bar m)(\cdot\mid c)$; and (3) that training the two branches as separate loss terms is still one regression on such pairs.

\smallskip\noindent\textbf{Step 1: source law, per transition.} Fix $(s,a,s',a')$. The one-step branch draws its component from $q$ and the bootstrap branch from $r$, and $q+r=w$ (Section~\ref{sec:method}). Hence
\begin{equation*}
X_0\sim\textstyle\sum_k(q_k+r_k)\Nc_k=\sum_kw_k\Nc_k=p_{\mathrm{A}}(\cdot\mid c).
\end{equation*}
The split $(q,r)$ depends on $s'$, but its sum $w=\hat\omega(\cdot\mid c)$ does not.

\smallskip\noindent\textbf{Step 2: target law, per transition.}
\begin{itemize}[nosep]
  \item \emph{One-step branch} (mass $1-\gamma$): ends at $s'$.
  \item \emph{Bootstrap branch} (mass $\gamma$): the target component is $k'\sim w'$, since the column sums of $\Pi$ are $\eta+b=w'$. The noise transfer keeps the standardized noise $\varepsilon=(X^b_0-\mu_k)/\sigma_k\sim\Nc(0,I)$, independent of $k'$, so $Z=\mu_{k'}+\sigma_{k'}\odot\varepsilon\sim\sum_{k'}w'_{k'}\Nc_{k'}=p_{\mathrm{A}}(\cdot\mid c')$ and $\bar\psi_1(Z\mid c')\sim\bar m(\cdot\mid c')$.
\end{itemize}
So $X_1\sim(1-\gamma)\delta_{s'}+\gamma\,\bar m(\cdot\mid c')$.

\smallskip\noindent\textbf{Step 3: average over transitions.} The source law of Step~1 is the same for every $(s',a')$, so averaging over $s'\sim P(\cdot\mid c)$, $a'\sim\pi(\cdot\mid s')$ keeps it, and the target law becomes
\begin{equation*}
\Ex_{s',a'}\big[(1-\gamma)\delta_{s'}+\gamma\,\bar m(\cdot\mid c')\big]=(\Tc\bar m)(\cdot\mid c).
\end{equation*}

\smallskip\noindent\textbf{Step 4: separate loss terms are one regression.} Let $B\in\{1,2\}$ pick the branch with $\Pr[B=1]=1-\gamma$, and let $(X_t,\dot X_t)$ be the path of that branch. Then
\begin{equation*}
(1-\gamma)\mathcal L_1+\gamma\mathcal L_2=\Ex_B\,\Ex\|v_\theta(c,X_t,t)-\dot X_t\|^2,
\end{equation*}
a single regression on the mixture of the two branch couplings, whose $t=0$ marginal is $(1-\gamma)\sum_k\frac{q_k}{1-\gamma}\Nc_k+\gamma\sum_k\frac{r_k}{\gamma}\Nc_k=p_{\mathrm{A}}(\cdot\mid c)$ (Step~1) and whose $t=1$ marginal is $(\Tc\bar m)(\cdot\mid c)$ (Step~3). Neither branch has to start from $p_{\mathrm{A}}(\cdot\mid c)$ by itself; TD$^2$-CFM, where both start from $\Nc(0,I)$, is the special case $q\propto r$.

\smallskip\noindent By the proof idea, the minimizer maps $p_{\mathrm{A}}(\cdot\mid c)$ to $(\Tc\bar m)(\cdot\mid c)$, i.e.\ one training round performs $m\leftarrow\Tc\bar m$, whose fixed point is $m^\pi$ for any $\hat\omega$. \qed

\subsection{Cross-cell mass and offset cost}
In a transition the sources are drawn with the weights $w$, while the targets fall into the cells with the weights $\nu=(1-\gamma)e_{\kappa(s')}+\gamma w'$. If $\hat\omega$ is Bellman-consistent, $w=\nu$ and every pair stays in its cell; otherwise some mass must be paired across cells, and our pairing moves the least possible:

\begin{proposition}[Minimal cross-cell mass]\label{prop:minmove}
Call the \emph{cross-cell mass} of a split $r$ the bootstrap mass whose source anchor and target index differ. Under the bootstrap plan of step~(2), cell $k$ keeps $\min(r_k,\gamma w'_k)$ of it, so the cross-cell mass is $\gamma\delta=\gamma-\sum_k\min(r_k,\gamma w'_k)$ with $\delta=\TV(p_b,w')$, $p_b=r/\gamma$: only the excess of $p_b$ over $w'$ crosses cells. The split of step~(1) satisfies $\min(r_k,\gamma w'_k)=\min(w_k,\gamma w'_k)$ for all $k$, hence $\gamma\delta=\sum_k(\gamma w'_k-w_k)_+$, the smallest cross-cell mass of any procedure that sends an arbitrary amount $\tilde r_k\in[0,w_k]$ of each anchor to the bootstrap branch, $\sum_k\tilde r_k=\gamma$. If $\hat\omega$ is Bellman-consistent, every bootstrap pair stays in its cell and the offset vanishes.
\end{proposition}

\noindent\textit{Proof.}
We first show that no procedure can do better than $\sum_k(\gamma w'_k-w_k)_+$, and then that ours attains it.

\emph{(i) Lower bound for an arbitrary split.} Any procedure that draws its sources from the anchors with weights $w$ and sends total mass $\gamma$ to the bootstrap targets must decide how much of each anchor goes to the bootstrap branch. Call this amount $\tilde r_k$ (an arbitrary choice, not necessarily the $r_k$ of step~(1)); the only constraints are $0\le\tilde r_k\le w_k$ and $\sum_k\tilde r_k=\gamma$. Whatever plan then pairs these sources with the bootstrap targets, the mass that stays in cell $k$ cannot exceed the source mass $\tilde r_k$ there nor the target mass $\gamma w'_k$ there, and since $\tilde r_k\le w_k$ and $\min(\cdot,\gamma w'_k)$ is nondecreasing,
\[
  \text{mass kept in cell }k\;\le\;\min(\tilde r_k,\gamma w'_k)\;\le\;\min(w_k,\gamma w'_k).
\]
Summing over $k$ and using $\sum_k\gamma w'_k=\gamma$, the cross-cell mass of any procedure is at least
\[
  \gamma-\sum_k\min(w_k,\gamma w'_k)=\sum_k\big(\gamma w'_k-\min(w_k,\gamma w'_k)\big)=\sum_k(\gamma w'_k-w_k)_+ .
\]
In words: cell $k$ must receive $\gamma w'_k$ but its anchor can supply at most $w_k$, so the deficit $(\gamma w'_k-w_k)_+$ has to come from other cells.

\emph{(ii) Our method attains the bound.} Both inequalities above become equalities for the split $r$ of step~(1) and the plan of step~(2).

\emph{Pairing.} The plan $\Pi=\operatorname{diag}(\eta)+ab^\top/\delta$ is a maximal coupling of $p_b=r/\gamma$ and $w'$: it first places $\eta_k=\min(p_{b,k},w'_k)$ on the diagonal. The mass kept in cell $k$ is therefore exactly $\gamma\eta_k=\min(r_k,\gamma w'_k)$; the pairing loses nothing.

\emph{Split.} The one-step share is taken only from the surplus, $0\le q_k\le\mathrm{cap}_k=(w_k-\gamma w'_k)_+$, so $r_k=w_k-q_k$ satisfies $r_k\le w_k$ and $r_k\ge w_k-(w_k-\gamma w'_k)_+$. If $w_k\ge\gamma w'_k$ (cell $k$ has a surplus), the lower bound is $\gamma w'_k$, so $r_k\ge\gamma w'_k$ and $\min(r_k,\gamma w'_k)=\gamma w'_k$. If $w_k<\gamma w'_k$ (cell $k$ is short), then $\mathrm{cap}_k=0$, $q_k=0$, $r_k=w_k$ and $\min(r_k,\gamma w'_k)=w_k$. In both cases $\min(r_k,\gamma w'_k)=\min(w_k,\gamma w'_k)$: the one-step share never removes mass that could have stayed in its cell. The surplus always covers the one-step mass, since $\sum_k\mathrm{cap}_k\ge\sum_k(w_k-\gamma w'_k)=1-\gamma$.

Hence the cross-cell mass of our method is $\gamma\delta=\gamma-\sum_k\min(r_k,\gamma w'_k)=\sum_k(\gamma w'_k-w_k)_+$, the lower bound of (i).

\emph{(iii) Bellman-consistent case.} If $w=(1-\gamma)e_j+\gamma w'$ with $j=\kappa(s')$, then $w_k-\gamma w'_k=(1-\gamma)\mathds{1}[k=j]\ge0$, so no cell is short and the bound is $0$. Indeed $\mathrm{cap}=(1-\gamma)e_j$ has total exactly $1-\gamma$, hence $q=\mathrm{cap}$, $r=\gamma w'$, $p_b=w'$ and $\delta=0$: every bootstrap pair stays in its cell and the offset $Z-X^b_0$ vanishes.

\emph{Example.} With $\gamma=0.9$, $s'$ in cell~2, $w=(0.5,0.5,0)$ and $w'=(0,0.4,0.6)$: $\gamma w'=(0,0.36,0.54)$, so cell~3 is short by $0.54$ and the bound is $0.54$. Our method takes $q=(0,0.1,0)$ from the surplus $\mathrm{cap}=(0.5,0.14,0)$ of the cells nearest to $s'$, leaving $r=(0.5,0.4,0)$; the maximal coupling keeps $0.36$ in cell~2 and sends $0.9-0.36=0.54$ across cells, matching the bound. An independent coupling of the same $p_b$ and $w'$ would keep only $\gamma\sum_kp_{b,k}w'_k\approx0.16$ in place and send about $0.74$ across cells. \qed

\noindent A cross-cell pair must also cover the offset $Z-X^b_0$ between its source in $\Nc_k$ and its target noise in $\Nc_{k'}$; the noise transfer makes it as short as unbiasedness ($Z\sim\Nc_{k'}$) allows:

\begin{lemma}[Offset cost]\label{lem:w2}
The noise transfer of a cross-cell pair (step~(3) in Section~\ref{sec:method}), $X^b_0\mapsto Z=\mu_{k'}+(\sigma_{k'}/\sigma_k)\odot(X^b_0-\mu_k)$, is the $W_2$-optimal map between the two diagonal Gaussians, and $\Ex[\|Z-X_0\|^2\mid k,k']=\|\mu_{k'}-\mu_k\|^2+\|\sigma_{k'}-\sigma_k\|^2=W_2^2(\Nc_k,\Nc_{k'})$.
\end{lemma}

\noindent\textit{Proof.}
$Z-X_0=(\mu_{k'}-\mu_k)+(\sigma_{k'}-\sigma_k)\odot\varepsilon$ with $\Ex\varepsilon=0$, $\Ex\varepsilon_i^2=1$; for commuting (diagonal) covariances the affine map is the $W_2$ optimal map and its cost is $\|\Delta\mu\|^2+\|\Sigma^{1/2}-\Sigma'^{1/2}\|_F^2$. \qed

\noindent The offset grows with the distance between anchors, which the prior shrink of Section~\ref{sec:method} reduces.

\subsection{Interference}
\paragraph{Decomposition of the flow-matching loss.}\label{app:interfdecomp}
The conditional and marginal flow-matching losses differ by a $\theta$-independent constant \citep[Thm.~2]{lipman2023flow}; \citep[Thm.~3.2]{tong2024improving}; with the target $x_1-x_0$ \citep[Eq.~15]{tong2024improving} the decomposition below makes this constant explicit, and it equals the ``objective variance'' of \citet[App.~D.1]{tong2024improving}. For TD-flows, \citet{farebrother2025tdflow} show that a coupled TD-CFM has extra gradient variance unless its interpolants do not cross (Thm.~3), and bound it by $\gamma^2\sup\|\nabla_\theta v_t\|^2$ times exactly this conditional variance of $x_1-x_0$ given $x_t$ (Thm.~8, App.~E.6); $\Icf(\pi)$ measures this crossing directly.

Let $(x_0,x_1)\sim\pi$, $t\sim\mathcal U[0,1]$ independent of $(x_0,x_1)$, $x_t=(1-t)x_0+tx_1$, and write $D=x_1-x_0$ for the regression target and $v=v_\theta(t,x_t)$ for the prediction. Assume $\Ex\|D\|^2<\infty$ and $\Ex\|v\|^2<\infty$. Define $u_t(x)=\Ex[D\mid t,\,x_t=x]$, so $u=u_t(x_t)$ is a function of $(t,x_t)$ only.

\emph{Step 1 (add and subtract $u$).}
\[
\Ex\|v-D\|^2=\Ex\|v-u\|^2+2\,\Ex\langle v-u,\;u-D\rangle+\Ex\|u-D\|^2 .
\]
\emph{Step 2 (the cross term vanishes).} $v-u$ is a function of $(t,x_t)$, so by the tower property
\[
\Ex\langle v-u,\;u-D\rangle=\Ex\big\langle v-u,\;\Ex[u-D\mid t,x_t]\big\rangle=\Ex\langle v-u,\;u-u\rangle=0 .
\]
The expectations are finite by Cauchy--Schwarz, since $\Ex\|u\|^2\le\Ex\|D\|^2$ (Jensen).

\emph{Step 3 (the last term is a conditional variance).} Conditioning on $(t,x_t)$,
\[
\Ex\|u-D\|^2=\Ex_t\,\Ex_{x_t}\,\Ex\big[\|D-\Ex[D\mid t,x_t]\|^2\;\big|\;t,x_t\big]=\Ex_t\,\Ex_{x_t}\operatorname{Var}(D\mid t,x_t)=\Icf(\pi),
\]
where $\operatorname{Var}$ of a vector denotes the trace of its covariance, $\Ex\|D-\Ex[D\mid\cdot]\|^2$. Together,
\[
\Ex\|v_\theta-(x_1-x_0)\|^2=\Ex\|v_\theta-u_t\|^2+\Icf(\pi).
\]
$\Icf(\pi)$ depends on $\pi$ and the interpolation only, not on $\theta$, so both losses have the same gradient and the same minimizer $v_\theta=u_t$, at which the conditional loss equals $\Icf(\pi)$. Equivalently, $\Icf(\pi)=\min_f\Ex\|D-f(t,x_t)\|^2$ over measurable $f$, the form used in Step~4 of Proposition~\ref{prop:fixed}. This is the law of total variance applied to the conditional flow-matching loss with target $u_t(x\mid x_0,x_1)=x_1-x_0$ \citep[Eq.~15]{tong2024improving}; \citet[Thm.~2]{lipman2023flow} and \citet[Thm.~3.2]{tong2024improving} state that the difference is a $\theta$-independent constant, and \citet[App.~D.1, Eq.~36]{tong2024improving} name $\Ex\|u_t(x\mid z)-u_t(x)\|^2$ the objective variance.

\emph{Step 4 (gradient noise).} With $J=\partial_\theta v_\theta(t,x_t)$, the per-sample gradient of the conditional loss is $2J^\top(v-D)=2J^\top(v-u)+2J^\top(u-D)$. The second part has conditional mean zero given $(t,x_t)$ and
\[
\Ex\|2J^\top(u-D)\|^2\le4\,\sup\|J\|_{\mathrm{op}}^2\;\Icf(\pi),
\]
so $\Icf(\pi)$ bounds the gradient noise that remains at the minimizer. For TD-flows the bootstrap target $x_1$ is a sample of the current model; conditional on the target parameters the decomposition holds as stated, and \citet[Thm.~8]{farebrother2025tdflow} give the analogous bound with the factor $\gamma^2$ on the bootstrap branch.

\emph{Step 5 (cell split).} Applying the law of total variance once more, now over the cell $Z$ of the target,
\[
\operatorname{Var}(D\mid t,x_t)=\Ex\big[\operatorname{Var}(D\mid t,x_t,Z)\,\big|\,t,x_t\big]+\operatorname{Var}\big(\Ex[D\mid t,x_t,Z]\,\big|\,t,x_t\big),
\]
whose second term, averaged over $x_t$, is $\Icf_{\mathrm{bc}}(t)$ of Eq.~\eqref{eq:ibc}: the part of the interference due to not knowing the target's cell. \qed

\paragraph{Between-cell interference.} We define the part of $\Icf$ due to not knowing the cell $Z$ of the target as
\begin{equation}
  \Icf_{\mathrm{bc}}(t)=\Ex_{x_t}\,\operatorname{Var}\!\big(\Ex[x_1-x_0\mid x_t,Z]\;\big|\;x_t\big).\label{eq:ibc}
\end{equation}
Write $r^t_k(x)=\Pr(Z=k\mid x_t=x)$ for the weight of cell $k$ given the point $x_t$ of a path; at $t=0$ these are the weights $r_k(x_0)$ of Eq.~\eqref{eq:cellcond}, $r^0_k=r_k$. We also define $\varepsilon_{\mathrm{mix}}(t)=\Ex_{x_t}[1-\max_kr^t_k(x_t)]$, the fraction of points $x_t$ whose cell is ambiguous (the Bayes error).

\begin{proposition}[Interference with Gaussian cells, full statement of Prop.~\ref{prop:interfmain}]\label{prop:interf}
Fix $c$ and let the target, the occupancy of $c$, be $m(\cdot\mid c)=\sum_kw_k\Nc(\mu_k,s^2I)$, with $Z$ its component, $\Delta_{kl}=\|\mu_k-\mu_l\|$, $\Delta_{\max}=\max_{k,l}\Delta_{kl}$, and $V_w=\sum_kw_k\|\mu_k-\bar\mu\|^2$, $\bar\mu=\sum_kw_k\mu_k$, the between-cell variance.
\begin{enumerate}[nosep,label=(\roman*)]
  \item \emph{Independent coupling} $\Nc(0,I)\otimes m(\cdot\mid c)$, the Gaussian source of Eq.~\eqref{eq:cellcond} ($x_0\sim\Nc(0,I)$ independent of $(Z,x_1)$, so $r^0_k=w_k$): $\Icf_{\mathrm{bc}}(t)=a_t^2\,\Ex\operatorname{tr}\operatorname{Cov}(\mu_Z\mid x_t)$ with $a_t=(1-t)/\xi'_t$ and $\xi'_t=(1-t)^2+t^2s^2$. In particular $\Icf_{\mathrm{bc}}(0)=V_w$ and $\varepsilon_{\mathrm{mix}}(0)=1-\max_kw_k$, for every separation of the cells.
  \item \emph{Anchor coupling} $\Gamma_c$ of Eq.~\eqref{eq:cellcoupling} with anchors $\Nc_k=\Nc(\mu_k,\sigma^2I)$ ($x_0\sim\Nc_Z$, independent of $x_1$ given $Z$, so $r^0_k(x_0)=w_k\Nc_k(x_0)/p_{\mathrm{A}}(x_0\mid c)$): with $\xi_t=(1-t)^2\sigma^2+t^2s^2$, $\sigma^2_{\max}=\max(\sigma^2,s^2)$ and $\sigma^2_{\min}=\min(\sigma^2,s^2)$, for all $t\in[0,1]$
  \begin{equation}
    \begin{aligned}
    \varepsilon_{\mathrm{mix}}(t)&\le\sum_{k<l}\sqrt{w_kw_l}\,e^{-\Delta_{kl}^2/(8\xi_t)},\\
    \Icf_{\mathrm{bc}}(t)&\le\Big(\frac{2\sigma^2_{\max}}{\sigma^2_{\min}}\Big)^2\Delta_{\max}^2\sum_{k<l}\sqrt{w_kw_l}\,e^{-\Delta_{kl}^2/(8\sigma^2_{\max})} .\end{aligned}
  \end{equation}
\end{enumerate}
\end{proposition}

\noindent\textit{Proof.}
\emph{Definition.} With $D=x_1-x_0$, recall from Eq.~\eqref{eq:ibc}
\begin{equation*}
\Icf_{\mathrm{bc}}(t)=\Ex_{x_t}\operatorname{Var}\big(\Ex[D\mid x_t,Z]\;\big|\;x_t\big),
\end{equation*}
where, for fixed $x_t$, the only randomness left is the cell $Z$, distributed by its posterior $r^t_k(x_t)=\Pr(Z=k\mid x_t)$, and the variance of a vector is the trace of its covariance.

\emph{Proof idea.} $\Icf_{\mathrm{bc}}(t)$ is thus the variance, over the unknown cell $Z$, of the cell-wise mean velocity $\Ex[D\mid x_t,Z]$. We (1) compute this mean in closed form, (2) observe that it depends on $Z$ only through a multiple of $\mu_Z$, which reduces $\Icf_{\mathrm{bc}}$ to the posterior covariance of the cell means, and (3) evaluate it at $t=0$ for (i) and bound it by the overlap of the cells for (ii). All covariances are multiples of $I$; we write their scalar factors.

\smallskip\noindent\textbf{Step 1: cell-wise mean velocity.} Given $Z=k$, $x_0$ and $x_1$ are independent Gaussians, so $(D,x_t)$ with $x_t=(1-t)x_0+tx_1$, a linear map of $(x_0,x_1)$, is jointly Gaussian. By the conditional-mean formula for jointly Gaussian vectors \citep[\S2.3.1]{bishop2006pattern}, $\Ex[a\mid b]=\mu_a+\Sigma_{ab}\Sigma_{bb}^{-1}(b-\mu_b)$, where all covariances here are multiples of $I$,
\begin{equation*}
\Ex[D\mid x_t,Z]=\Ex[D\mid Z]+\frac{\operatorname{Cov}(D,x_t\mid Z)}{\Var(x_t\mid Z)}\big(x_t-\Ex[x_t\mid Z]\big),
\end{equation*}
with the moments below; $\operatorname{Cov}(D,x_t|Z)=t\Var(x_1|Z)-(1-t)\Var(x_0|Z)$ since $x_0\perp x_1$ given $Z$.
\begin{itemize}[nosep]
  \item (i) $x_0\sim\Nc(0,I)$, independent of $Z$: only $x_1$ carries the cell, so $\Ex[x_t|Z]=(1-t)\cdot0+t\mu_Z=t\mu_Z$, $\Var(x_t|Z)=(1-t)^2+t^2s^2=\xi'_t$, $\Ex[D|Z]=\mu_Z$, $\operatorname{Cov}(D,x_t|Z)=ts^2-(1-t)$;
  \item (ii) $x_0\sim\Nc(\mu_Z,\sigma^2I)$: both endpoints are centred at $\mu_Z$, so $\Ex[x_t|Z]=\mu_Z$, $\Var(x_t|Z)=(1-t)^2\sigma^2+t^2s^2=\xi_t$, $\Ex[D|Z]=0$, $\operatorname{Cov}(D,x_t|Z)=ts^2-(1-t)\sigma^2$.
\end{itemize}

\smallskip\noindent\textbf{Step 2: reduction to the posterior covariance of the cell means.} Substituting the moments of Step~1 into the conditional mean,
\begin{align*}
\text{(i)}\quad \Ex[D\mid x_t,Z]&=\mu_Z+\beta'_t\,(x_t-t\mu_Z)=a_t\,\mu_Z+\beta'_t\,x_t, & \beta'_t&=\tfrac{ts^2-(1-t)}{\xi'_t},\ \ a_t=1-t\beta'_t=\tfrac{1-t}{\xi'_t},\\
\text{(ii)}\quad \Ex[D\mid x_t,Z]&=0+\beta_t\,(x_t-\mu_Z)=-\beta_t\,\mu_Z+\beta_t\,x_t, & \beta_t&=\tfrac{ts^2-(1-t)\sigma^2}{\xi_t}.
\end{align*}
In both cases $\Ex[D\mid x_t,Z]=c\,\mu_Z+b\,x_t$ with constants $c\in\{a_t,-\beta_t\}$ and $b\in\{\beta'_t,\beta_t\}$. Insert this into the definition of $\Icf_{\mathrm{bc}}$. Given $x_t$, the only random quantity is $Z\sim r^t(x_t)$, so $b\,x_t$ is a constant, which does not change a variance, and the factor $c$ comes out squared:
\begin{equation*}
\operatorname{Var}\big(\Ex[D\mid x_t,Z]\;\big|\;x_t\big)=\operatorname{Var}\big(c\,\mu_Z+b\,x_t\;\big|\;x_t\big)=c^2\operatorname{Var}(\mu_Z\mid x_t)=c^2\operatorname{tr}\operatorname{Cov}(\mu_Z\mid x_t).
\end{equation*}
Averaging over $x_t$,
\begin{equation*}
\Icf_{\mathrm{bc}}(t)=c_t^2\;\Ex_{x_t}\operatorname{tr}\operatorname{Cov}(\mu_Z\mid x_t),\qquad c_t=a_t\ \text{(i)},\quad c_t=\beta_t\ \text{(ii)},
\end{equation*}
where $\operatorname{tr}\operatorname{Cov}(\mu_Z\mid x_t)=\sum_kr^t_k(x_t)\|\mu_k-\hat\mu(x_t)\|^2$ with $\hat\mu(x_t)=\sum_kr^t_k(x_t)\mu_k$ is the spread of the cell means under the posterior of the cell; we write $\hat\mu(x_t)$ for this posterior mean to distinguish it from the prior mean $\bar\mu=\sum_kw_k\mu_k$ of Proposition~\ref{prop:interf}.

\smallskip\noindent\textbf{Step 3 (i): Gaussian source at $t=0$.} $x_0$ is independent of $Z$, so $r^0(x_0)=w$ (the Gaussian row of Eq.~\eqref{eq:cellcond}), $\operatorname{tr}\operatorname{Cov}(\mu_Z\mid x_0)=V_w$ and $a_0=1$; hence $\Icf_{\mathrm{bc}}(0)=V_w$ and $\varepsilon_{\mathrm{mix}}(0)=1-\max_kw_k$, whatever the $\Delta_{kl}$. For $t>0$, $x_t\mid Z{=}k\sim\Nc(t\mu_k,\xi'_tI)$ by Step~1, so (b) and (c) of Step~3 (ii) apply with $\mu_k$ replaced by $t\mu_k$ and $\xi_t$ by $\xi'_t$: $\varepsilon_{\mathrm{mix}}(t)\le\sum_{k<l}\sqrt{w_kw_l}\,e^{-t^2\Delta_{kl}^2/(8\xi'_t)}$ and $\Icf_{\mathrm{bc}}(t)\le a_t^2\Delta_{\max}^2\,\varepsilon_{\mathrm{mix}}(t)$. The overlap is close to $1$ until $t\Delta_{kl}$ exceeds $\sqrt{\xi'_t}$, however large $\Delta_{kl}$ is.

\smallskip\noindent\textbf{Step 3 (ii): anchor coupling.} By Step~2, $\Icf_{\mathrm{bc}}(t)=\beta_t^2\,\Ex_{x_t}\operatorname{tr}\operatorname{Cov}(\mu_Z\mid x_t)$. We bound the coefficient $\beta_t^2$ and the posterior covariance separately, then bound the posterior covariance by the Bayes error $\varepsilon_{\mathrm{mix}}(t)$ and the Bayes error by the overlap of the cells. Write $p_k=r^t_k(x_t)=\Pr(Z=k\mid x_t)$ for the cell weights given $x_t$, $k^\star=\arg\max_kp_k$ for its mode and $\hat\mu(x_t)=\sum_kp_k\mu_k=\Ex[\mu_Z\mid x_t]$. The chain is
\begin{align*}
\Icf_{\mathrm{bc}}(t)
&=\beta_t^2\;\Ex_{x_t}\operatorname{tr}\operatorname{Cov}(\mu_Z\mid x_t) && \text{(Step 2)}\\
&\le\Big(\frac{2\sigma^2_{\max}}{\sigma^2_{\min}}\Big)^2\;\Delta_{\max}^2\;\Ex_{x_t}\big[1-p_{k^\star}\big] && \text{(a), (b)}\\
&=\Big(\frac{2\sigma^2_{\max}}{\sigma^2_{\min}}\Big)^2\;\Delta_{\max}^2\;\varepsilon_{\mathrm{mix}}(t) && \text{(definition of $\varepsilon_{\mathrm{mix}}$)}\\
&\le\Big(\frac{2\sigma^2_{\max}}{\sigma^2_{\min}}\Big)^2\;\Delta_{\max}^2\sum_{k<l}\sqrt{w_kw_l}\,e^{-\Delta_{kl}^2/(8\xi_t)} && \text{(c)}\\
&\le\Big(\frac{2\sigma^2_{\max}}{\sigma^2_{\min}}\Big)^2\;\Delta_{\max}^2\sum_{k<l}\sqrt{w_kw_l}\,e^{-\Delta_{kl}^2/(8\sigma^2_{\max})} && \text{(d)}.
\end{align*}
The fourth line alone is the bound on $\varepsilon_{\mathrm{mix}}(t)$ in Proposition~\ref{prop:interf}; the last line is the bound on $\Icf_{\mathrm{bc}}(t)$, uniform in $t$. The four steps:

\smallskip\noindent\emph{(a) Coefficient.} The numerator of $\beta_t$ is a difference of two nonnegative numbers, so it is at most the larger one:
\begin{equation*}
\big|ts^2-(1-t)\sigma^2\big|\le\max\big(ts^2,(1-t)\sigma^2\big)\le\sigma^2_{\max}.
\end{equation*}
For the denominator, each variance is at least $\sigma^2_{\min}$, and $(1-t)^2+t^2=\tfrac12+2\big(t-\tfrac12\big)^2\ge\tfrac12$:
\begin{equation*}
\xi_t=(1-t)^2\sigma^2+t^2s^2\;\ge\;\sigma^2_{\min}\big((1-t)^2+t^2\big)\;\ge\;\tfrac12\sigma^2_{\min}.
\end{equation*}
Hence $|\beta_t|\le\sigma^2_{\max}\big/\big(\tfrac12\sigma^2_{\min}\big)=2\sigma^2_{\max}/\sigma^2_{\min}$ for all $t\in[0,1]$.

\smallskip\noindent\emph{(b) Posterior covariance $\le \Delta_{\max}^2\times$ posterior error.} Fix $x_t$. The posterior covariance is the average squared distance of the cell means from their posterior mean $\hat\mu(x_t)$. Three steps bound it.
(1) Among all points $y$, the mean $\hat\mu(x_t)$ minimizes the average squared distance $\sum_kp_k\|\mu_k-y\|^2$ (its gradient $2\sum_kp_k(y-\mu_k)$ vanishes at $y=\hat\mu(x_t)$). So measuring the distances from another point, the mean $\mu_{k^\star}$ of the most likely cell, can only increase the sum.
(2) Measured from $\mu_{k^\star}$, the term of cell $k^\star$ itself is zero.
(3) Every other term is a squared distance between two cell means, at most $\Delta_{\max}^2$, and the remaining weights add up to $1-p_{k^\star}$:
\begin{equation*}
\operatorname{tr}\operatorname{Cov}(\mu_Z\mid x_t)=\sum_kp_k\|\mu_k-\hat\mu(x_t)\|^2\;\overset{(1)}{\le}\;\sum_kp_k\|\mu_k-\mu_{k^\star}\|^2\;\overset{(2)}{=}\;\sum_{k\neq k^\star}p_k\|\mu_k-\mu_{k^\star}\|^2\;\overset{(3)}{\le}\;\Delta_{\max}^2\big(1-p_{k^\star}\big).
\end{equation*}
So the spread is small whenever the posterior puts almost all its weight on one cell ($p_{k^\star}\approx1$). Taking $\Ex_{x_t}$ gives the second line of the chain; $\Ex_{x_t}[1-p_{k^\star}]=\Ex_{x_t}[1-\max_kp(k\mid x_t)]=\varepsilon_{\mathrm{mix}}(t)$ gives the third.

\smallskip\noindent\emph{(c) Bayes error $\le$ overlap of the cells.} \emph{Idea.} The Bayes error averages $1-p_{k^\star}$ over $x_t$, but the most likely cell $k^\star$ changes with $x_t$, so this average has no closed form. We therefore first bound $1-p_{k^\star}$, at each $x_t$, by a sum over all pairs of cells $k<l$ (each unordered pair counted once) of $\sqrt{p_kp_l}$, which no longer involves $k^\star$; the average of each $\sqrt{p_kp_l}$ is then an explicit Gaussian integral, the Bhattacharyya coefficient, which measures how much the two cells overlap at time $t$. Pointwise in $x_t$: every $p_l$ is at most the mode $p_{k^\star}$, so $p_l\le\sqrt{p_{k^\star}p_l}$; the resulting sum contains only the pairs that include $k^\star$, and adding the remaining pairs, whose terms are nonnegative, can only increase it:
\begin{equation*}
1-p_{k^\star}=\sum_{l\neq k^\star}p_l\;\le\;\sum_{l\neq k^\star}\sqrt{p_{k^\star}p_l}\;\le\;\sum_{k<l}\sqrt{p_kp_l}.
\end{equation*}
To average over $x_t$, use Bayes' rule. Given $Z=k$ both endpoints are centred at $\mu_k$ (Step~1), so $x_t\mid Z=k$ has density $f_k=\Nc(\mu_k,\xi_tI)$, the marginal of $x_t$ is $f=\sum_jw_jf_j$, and $p(k\mid x)=w_kf_k(x)/f(x)$. The factor $f$ cancels:
\begin{equation*}
\Ex_{x_t}\sqrt{p(k\mid x_t)\,p(l\mid x_t)}=\int f(x)\,\frac{\sqrt{w_kf_k(x)\,w_lf_l(x)}}{f(x)}\,dx=\sqrt{w_kw_l}\int\sqrt{f_k(x)f_l(x)}\,dx .
\end{equation*}
The last integral is the Bhattacharyya coefficient of two Gaussians with equal covariance $\xi_tI$. Completing the square, $\tfrac12\big(\|x-\mu_k\|^2+\|x-\mu_l\|^2\big)=\|x-\tfrac{\mu_k+\mu_l}2\|^2+\tfrac14\Delta_{kl}^2$, so $\sqrt{f_kf_l}$ is the density of $\Nc\big(\tfrac{\mu_k+\mu_l}2,\xi_tI\big)$ times $e^{-\Delta_{kl}^2/(8\xi_t)}$, and
\begin{equation*}
\int\sqrt{f_k(x)f_l(x)}\,dx=e^{-\Delta_{kl}^2/(8\xi_t)} .
\end{equation*}
Summing over $k<l$ gives the fourth line of the chain, which is also the bound on $\varepsilon_{\mathrm{mix}}(t)$.

\smallskip\noindent\emph{(d) Uniform in $t$.} Each variance is at most $\sigma^2_{\max}$ and $(1-t)^2+t^2\le1$ on $[0,1]$, so $\xi_t\le\sigma^2_{\max}\big((1-t)^2+t^2\big)\le\sigma^2_{\max}$; since $e^{-\Delta^2/(8\xi)}$ increases with $\xi$, $e^{-\Delta_{kl}^2/(8\xi_t)}\le e^{-\Delta_{kl}^2/(8\sigma^2_{\max})}$. \qed

\paragraph{Inexact $\hat\omega$.} At each context $c$, training uses source--target pairs $(x_0,x_1)$: $x_0$ is sampled from an anchor, and $x_1$ is the TD target, either the next state $s'$ or a bootstrap sample from $c'$ (Section~\ref{sec:method}). If $\hat\omega$ is exact, every pair can start at the anchor of its target's cell. If it is inexact, the source weights $w$ and the target weights $\nu$ differ, and a fraction $\mu_{\mathrm{mis}}(c)$ of the pairs must start in another cell: the cross-cell mass $\TV(w,\nu)$ of Prop.~\ref{prop:minmove}, averaged over $(s',a')$. The other pairs start in their target's cell as in the exact case, so Prop.~\ref{prop:interf}(ii) bounds their ambiguity and interference; we write $\pi_{\mathrm{cell}}$ for these same-cell pairs and $\pi_{\mathrm{cross}}$ for the cross-cell ones, and mark the quantities of $\pi_{\mathrm{cell}}$ with ``cell'' ($\varepsilon^{\mathrm{cell}}_{\mathrm{mix}}$, $\Icf(\pi_{\mathrm{cell}})$).

\begin{corollary}[Inexact $\hat\omega$]\label{cor:inexact}
Let $\mu_{\mathrm{mis}}(c)=\Ex_{s',a'}\TV(w,\nu)$ be the fraction of pairs at $c$ that start outside the cell of their target, with $w=\hat\omega(\cdot\mid c)$ the source weights and $\nu=(1-\gamma)e_{\kappa(s')}+\gamma w'$ the target weights. Then
\begin{enumerate}[nosep,label=(\roman*)]
  \item $\mu_{\mathrm{mis}}(c)\le\TV\big(\hat\omega,\Tc_\kappa\hat\omega\big)(c)+\Ex_{s',a'}\TV\big((\Tc_\kappa\hat\omega)(\cdot\mid c),\nu\big)$, the Bellman residual of $\hat\omega$ plus a term from stochastic transitions that is zero for deterministic dynamics and policy;
  \item $\varepsilon_{\mathrm{mix}}(t)\le\varepsilon^{\mathrm{cell}}_{\mathrm{mix}}(t)+\mu_{\mathrm{mis}}(c)$: the cross-cell pairs raise the ambiguity by at most their own fraction $\mu_{\mathrm{mis}}(c)$;
  \item $\Icf(\pi)\le\Icf(\pi_{\mathrm{cell}})+\mu_{\mathrm{mis}}(c)\,C$, where $C$ is the mean squared gap between the displacement $x_1-x_0$ of the cross-cell pairs and the velocity learned from the same-cell pairs: with $u^{\mathrm{cell}}_t(x)=\Ex_{\pi_{\mathrm{cell}}}[x_1-x_0\mid x_t=x]$ (the target velocity $u_t$ of Section~\ref{sec:theory} computed on $\pi_{\mathrm{cell}}$ alone), $C=\Ex_t\Ex_{\pi_{\mathrm{cross}}}\|x_1-x_0-u^{\mathrm{cell}}_t(x_t)\|^2$.
\end{enumerate}
\end{corollary}

\noindent\emph{Proof idea.} Split the pairs at $c$ into those that start in the cell of their target ($\pi_{\mathrm{cell}}$, mass $1-\mu$) and the cross-cell pairs ($\pi_{\mathrm{cross}}$, mass $\mu=\mu_{\mathrm{mis}}(c)$). For (i), $\mu$ is the total-variation distance between the source weights and the target weights (Step~1), and a triangle inequality through $\Tc_\kappa\hat\omega$ splits it into the Bellman residual and the spread of the target weights over $(s',a')$ (Step~2). For (ii) and (iii), $\varepsilon_{\mathrm{mix}}$ and $\Icf$ are the errors of the best predictor from $x_t$, of the target cell and of $x_1-x_0$ respectively. Applying the best predictor for $\pi_{\mathrm{cell}}$ to all pairs keeps its error on $\pi_{\mathrm{cell}}$ and costs at most $1$ (resp.\ $C$) on $\pi_{\mathrm{cross}}$; the best predictor for the whole mixture can only do better (Steps~3 and~4).

\smallskip\noindent\textbf{Step 1: the mismatched mass is $\TV(w,\nu)$.} Over the cells, the sources of the pairs have the weights $w$, and their targets have the weights $\nu=(1-\gamma)e_{\kappa(s')}+\gamma w'$: the one-step target $s'$ lies in cell $\kappa(s')$, and the bootstrap targets fall into the cells with the weights $w'$. However the sources are paired with the targets, cell $k$ can keep at most $\min(w_k,\nu_k)$ of the mass, so at least $1-\sum_k\min(w_k,\nu_k)=\sum_k(\nu_k-w_k)_+=\TV(w,\nu)$ must be paired across cells. Our construction attains this minimum. Let $j=\kappa(s')$. Recall that the one-step share $q$ of step~(1) (total $1-\gamma$) is collected from the surpluses $\mathrm{cap}_k=(w_k-\gamma w'_k)_+$ of the anchors nearest to $s'$; $a_j$ is the nearest anchor to $s'$, so cell $j$ keeps $q_j=\min(\mathrm{cap}_j,1-\gamma)$ of the one-step mass. The cross-cell bootstrap mass is $\sum_k(\gamma w'_k-w_k)_+$ (Prop.~\ref{prop:minmove}), and the one-step mass outside $j$ is $(1-\gamma)-q_j=\big(1-\gamma-(w_j-\gamma w'_j)_+\big)_+$. We compare the total of these two masses with $\sum_k(\nu_k-w_k)_+$ cell by cell. In a cell $k\neq j$ the one-step target puts no mass, so $\nu_k=\gamma w'_k$ and the bootstrap term $(\gamma w'_k-w_k)_+$ already equals $(\nu_k-w_k)_+$. Cell $j$ receives targets from both branches, $\nu_j=1-\gamma+\gamma w'_j$, so its cross-cell mass has two parts: the bootstrap part $(\gamma w'_j-w_j)_+$ and the one-step part $(1-\gamma)-q_j$, the one-step mass that comes from outside $j$. Their sum equals the deficit $(\nu_j-w_j)_+$ of cell $j$: if $w_j\ge\gamma w'_j$ the bootstrap term is $0$ and the one-step term is $(1-\gamma+\gamma w'_j-w_j)_+$; otherwise they are $\gamma w'_j-w_j$ and $1-\gamma$, which sum to $\nu_j-w_j>0$.

\smallskip\noindent\textbf{Step 2 (i): triangle inequality.} By Step~1, $\mu_{\mathrm{mis}}(c)=\Ex_{s',a'}\TV(w,\nu)$. The weights $w=\hat\omega(\cdot\mid c)$ do not depend on $(s',a')$, while $\nu$ does, and its average is the Bellman target of $\hat\omega$: $\Ex_{s',a'}\nu=(1-\gamma)P_\kappa(\cdot\mid c)+\gamma\Ex_{c'}\hat\omega(\cdot\mid c')=(\Tc_\kappa\hat\omega)(\cdot\mid c)$. The triangle inequality through this average gives, for each $(s',a')$, $\TV(w,\nu)\le\TV\big(w,(\Tc_\kappa\hat\omega)(\cdot\mid c)\big)+\TV\big((\Tc_\kappa\hat\omega)(\cdot\mid c),\nu\big)$. Now average both sides over $(s',a')$. The left side becomes $\mu_{\mathrm{mis}}(c)$ by definition. The first term does not depend on $(s',a')$, and since $w=\hat\omega(\cdot\mid c)$ it is the Bellman residual $\TV(\hat\omega,\Tc_\kappa\hat\omega)(c)$. In the second term $(\Tc_\kappa\hat\omega)(\cdot\mid c)=\Ex_{s',a'}\nu$, so it becomes $\Ex_{s',a'}\TV\big((\Tc_\kappa\hat\omega)(\cdot\mid c),\nu\big)$, the spread of $\nu$ around its mean. This is (i).

\smallskip\noindent\textbf{Step 3 (ii): ambiguity as a classification error.} Recall $\varepsilon_{\mathrm{mix}}(t)=\Ex_{x_t}[1-\max_kr^t_k(x_t)]$ with $r^t_k(x)=\Pr(Z=k\mid x_t=x)$: the fraction of points $x_t$ whose target cell $Z$ is ambiguous. Equivalently, suppose we see $x_t$ and must guess the target cell $Z$. The best guess is the most likely cell, which is wrong with probability $1-\max_kr^t_k(x_t)$. So $\varepsilon_{\mathrm{mix}}(t)$ is the error of the best guessing rule, and any other rule has error at least $\varepsilon_{\mathrm{mix}}(t)$. Now take the best rule for the same-cell pairs $\pi_{\mathrm{cell}}$ and apply it to all pairs. On $\pi_{\mathrm{cell}}$ (mass $1-\mu$) it is wrong with probability $\varepsilon^{\mathrm{cell}}_{\mathrm{mix}}(t)$, and on $\pi_{\mathrm{cross}}$ (mass $\mu$) with probability at most $1$. Hence $\varepsilon_{\mathrm{mix}}(t)\le(1-\mu)\varepsilon^{\mathrm{cell}}_{\mathrm{mix}}(t)+\mu\le\varepsilon^{\mathrm{cell}}_{\mathrm{mix}}(t)+\mu$, which is (ii).

\smallskip\noindent\textbf{Step 4 (iii): interference as a regression error.} Recall $\Icf(\pi)=\Ex_t\Ex_{x_t}\Var(D\mid t,x_t)$ with $D=x_1-x_0$, and that $\Icf(\pi)=\min_f\Ex\|D-f(t,x_t)\|^2$: it is the smallest error of any velocity field that predicts $D$ from $(t,x_t)$, attained by $u_t(x)=\Ex[D\mid t,x_t=x]$ (Appendix~\ref{app:interfdecomp}). Use the best field for the same-cell pairs, $f=u^{\mathrm{cell}}_t$, on all pairs. Since $\pi=(1-\mu)\pi_{\mathrm{cell}}+\mu\pi_{\mathrm{cross}}$, its error splits as $\Ex_\pi\|D-f\|^2=(1-\mu)\Ex_{\pi_{\mathrm{cell}}}\|D-f\|^2+\mu\Ex_{\pi_{\mathrm{cross}}}\|D-f\|^2$; the first expectation is $\Icf(\pi_{\mathrm{cell}})$, since $u^{\mathrm{cell}}_t$ is the best field for $\pi_{\mathrm{cell}}$, and the second is $C$ by the definition of $C$. Hence $\Icf(\pi)\le(1-\mu)\Icf(\pi_{\mathrm{cell}})+\mu C\le\Icf(\pi_{\mathrm{cell}})+\mu C$, which is (iii). \qed

\subsection{Cell masses, TD guarantee and transport cost}
\medskip\noindent\textbf{Proposition~\ref{prop:cellmass}} (Cell masses: error of $\hat\omega$ plus leakage; restated)\textbf{.} \textit{Let the model sample a cell $k_0\sim\hat\omega(\cdot\mid c)$, $X_0\sim\Nc_{k_0}$ and output $X_1=\psi_1(X_0\mid c)$, let $\varepsilon_{\mathrm{leak}}(c)=\Pr[\kappa(X_1)\neq k_0]$ be the mass the flow moves out of the cell it started in, and let $\hat m_\kappa(\cdot\mid c)$ be the law of $\kappa(X_1)$.
Then $\TV\big(\hat m_\kappa(\cdot\mid c),\,\omega^\pi(\cdot\mid c)\big)\le\TV\big(\hat\omega(\cdot\mid c),\,\omega^\pi(\cdot\mid c)\big)+\varepsilon_{\mathrm{leak}}(c)$: every cell, distant or not, receives the mass $\hat\omega(k\mid c)$, with a total error of at most $\varepsilon_{\mathrm{leak}}(c)$.}
\medskip
\noindent\textit{Proof.} The proof has two steps: we first compare the cell masses of the samples with $\hat\omega$, and then compare $\hat\omega$ with the true cell occupancy $\omega^\pi$.

\smallskip\noindent\textbf{Step 1: samples versus $\hat\omega$.} Each sample carries two cell labels: the cell $k_0$ it starts from and the cell $\kappa(X_1)$ it ends in. The start label has law $\hat\omega(\cdot\mid c)$ and the end label has law $\hat m_\kappa(\cdot\mid c)$, so the pair $(k_0,\kappa(X_1))$ is a coupling of these two distributions. For any coupling $(A,B)$ of two distributions $p$ and $q$, $\TV(p,q)\le\Pr[A\neq B]$, since the two laws can differ only on the event where the two labels differ. Hence
\[
\TV\big(\hat m_\kappa(\cdot\mid c),\hat\omega(\cdot\mid c)\big)\le\Pr[\kappa(X_1)\neq k_0]=\varepsilon_{\mathrm{leak}}(c):
\]
if no sample leaves its start cell, the samples reproduce $\hat\omega$ exactly.

\smallskip\noindent\textbf{Step 2: $\hat\omega$ versus $\omega^\pi$.} By the triangle inequality,
\[
\TV(\hat m_\kappa,\omega^\pi)\le\TV(\hat m_\kappa,\hat\omega)+\TV(\hat\omega,\omega^\pi)\le\varepsilon_{\mathrm{leak}}(c)+\TV(\hat\omega,\omega^\pi),
\]
all at the context $c$. \qed

\begin{proposition}[TD guarantee, transport cost and interference; completes Props.~\ref{prop:interfmain} and~\ref{prop:cellmass}]\label{prop:cellmassiii}
\begin{enumerate}[nosep,label=(\roman*)]
  \item \emph{A small Bellman residual gives an accurate $\hat\omega$.} The cell-level Bellman operator $(\Tc_\kappa\omega)(\cdot\mid c)=(1-\gamma)\,P_\kappa(\cdot\mid c)+\gamma\,\Ex_{c'}\,\omega(\cdot\mid c')$ is a $\gamma$-contraction in $\sup_c\TV$. Hence, if $\sup_c\TV(\hat\omega,\Tc_\kappa\hat\omega)\le\epsilon$, then $\sup_c\TV(\hat\omega,\omega^\pi)\le\epsilon/(1-\gamma)$.
  \item \emph{The anchor coupling moves samples only within cells.} Suppose $\hat\omega=\omega^\pi$ and every pair starts in the cell of its target (the pairs follow $\Gamma_c$ of Eq.~\eqref{eq:cellcoupling}). Then
  \[
    \Ex\|X_1-X_0\|^2=\textstyle\sum_k\omega^\pi_k\,\Ex\big[\|X_1-X_0\|^2\mid k_0=k\big],
  \]
  where both endpoints of each term lie in cell $k$, so the cost does not depend on where cell $k$ lies. A Gaussian source with the independent coupling instead pays
  \[
    \Ex\|X_1-X_0\|^2=\Ex\|X_1\|^2+d\;\ge\;\textstyle\sum_k\omega^\pi_k\|\mu_k\|^2+d,
  \]
  which grows with the distance of the cells from the source centre (the data mean after normalization; a Euclidean, not a temporal, distance).
  \item \emph{The interference is at most the transport cost.} For any coupling $\pi$ and every $t$, $\Ex\Var(x_1-x_0\mid x_t)\le\Ex\|x_1-x_0\|^2$, hence $\Icf(\pi)\le\Ex\|x_1-x_0\|^2$, whether or not the cells are separated.
\end{enumerate}
Together, (ii) and (iii) bound the interference of the anchor coupling by the transport within cells, which does not grow with the distance between cells. For the Gaussian source the bound $\Ex\|X_1\|^2+d$ does grow with this distance, and it is attained at $t=0$ (Prop.~\ref{prop:interfmain}(i)).
\end{proposition}

\noindent\textit{Proof of Proposition~\ref{prop:cellmassiii}.}
(i) For any $\omega_1,\omega_2$ and $c$, $\TV\big((\Tc_\kappa\omega_1)(\cdot\mid c),(\Tc_\kappa\omega_2)(\cdot\mid c)\big)=\gamma\,\TV\big(\Ex_{c'}\omega_1(\cdot\mid c'),\Ex_{c'}\omega_2(\cdot\mid c')\big)\le\gamma\sup_{c'}\TV(\omega_1,\omega_2)$ by convexity of $\TV$. With $\omega^\pi=\Tc_\kappa\omega^\pi$, $\TV(\hat\omega,\omega^\pi)\le\TV(\hat\omega,\Tc_\kappa\hat\omega)+\TV(\Tc_\kappa\hat\omega,\Tc_\kappa\omega^\pi)\le\epsilon+\gamma\sup_c\TV(\hat\omega,\omega^\pi)$; take the supremum and rearrange.
(ii) The first identity is the law of total expectation over $Z$. For the independent coupling, $\Ex\|X_1-X_0\|^2=\Ex\|X_1\|^2+\Ex\|X_0\|^2=\Ex\|X_1\|^2+d$, and $\Ex\|X_1\|^2\ge\sum_k\omega^\pi_k\|\mu_k\|^2$ by Jensen's inequality, with $\mu_k$ the mean of cell $k$. (iii) By the law of total variance, $\Var(x_1-x_0)=\Ex\Var(x_1-x_0\mid x_t)+\Var\big(\Ex[x_1-x_0\mid x_t]\big)\ge\Ex\Var(x_1-x_0\mid x_t)$, and $\Var(Y)\le\Ex\|Y\|^2$; average over $t$. \qed

\section{Additional experiments}
\label{app:moreexp}
\paragraph{Purpose of the experiments.} The single-policy experiments (Section~\ref{sec:single}) ask whether the anchor prior makes the GHM a more accurate model of the occupancy of a fixed policy. We assess three aspects: its samples (EMD, cell TV), its density (NormNLL), and the values it implies for a task reward (MSE$(V)$), which is the quantity a downstream user of the model needs. The GPI experiments (Section~\ref{sec:gpi}) ask whether this accuracy carries over when a single GHM is conditioned on a whole policy family and its values are used to compare policies and to act.

\paragraph{Evaluation protocol.} For each task we use $n=64$ start states $s_0^{(i)}$, the initial states of stored rollouts of the expert policy $\pi$. For each start state, $Y_i$ denotes 2048 ground-truth occupancy samples, states visited by $\pi$ at geometrically distributed times along rollouts from $s_0^{(i)}$, and $\hat X_i$ denotes 2048 samples of the model $m_\theta(\cdot\mid c_i)$ with $c_i=(s_0^{(i)},\pi(s_0^{(i)}))$. All metrics are computed at the final checkpoint after a fixed number of flow steps, averaged over the start states as below, and then averaged over seeds. The three model metrics (EMD, NormNLL, MSE$(V)$), the number of start states and the 2048 samples per start state follow the evaluation of TD-flow \citep[App.~C.1]{farebrother2025tdflow}; cell TV is our addition.
\begin{itemize}
\item \emph{EMD} is the earth mover's distance between the model and the ground-truth samples in the original state coordinates, with squared Euclidean cost as in TD-flow, computed with an exact transport plan (Python Optimal Transport):
\[
\mathrm{EMD}=\frac1n\sum_{i=1}^n \min_{P\in\Pi(\hat X_i,Y_i)}\ \sum_{x,y}P_{xy}\,\|x-y\|^2 ,
\]
where $\Pi(\hat X_i,Y_i)$ is the set of couplings of the two empirical distributions.
\item \emph{NormNLL} is the negative log-likelihood of ground-truth samples, divided by the state dimension $d$:
\[
\mathrm{NormNLL}=\frac1n\sum_{i=1}^n\frac{1}{|Y_i'|}\sum_{y\in Y_i'}-\frac1d\log m_\theta(y\mid c_i),\qquad
\log m_\theta(y\mid c)=\log p_0(x_0\mid c)-\int_0^1\nabla_x\!\cdot v_\theta(c,x_t,t)\,dt ,
\]
where $Y_i'$ is a subset of 256 of the samples in $Y_i$, $x_t$ is the flow path that ends at $x_1=y$, solved backward with 20 midpoint steps and the exact divergence, and $p_0$ is the method's own source density (the anchor prior for ours, the truncated Gaussian for gauss\_R, the standard Gaussian for gauss); since the flow runs in standardized coordinates, the log-determinant of the standardization is added so that the NLL refers to the original coordinates.
\item \emph{MSE$(V)$} compares the value implied by the model with a Monte-Carlo value:
\[
\mathrm{MSE}(V)=\frac1n\sum_{i=1}^n\big(\hat V(s_0^{(i)})-V^{\mathrm{MC}}(s_0^{(i)})\big)^2,\qquad
\hat V(s_0^{(i)})=\frac{1}{1-\gamma}\,\frac{1}{|\hat X_i|}\sum_{x\in\hat X_i}r(x),
\]
where $V^{\mathrm{MC}}$ is the discounted return of the expert's rollout from $s_0^{(i)}$. Both use the same state-only reward $r$. The point-mass reach reward is the product of a target term and a control term in $[0.8,1]$ that depends on the action; since GHM samples are states only, we drop the control term (set it to 1) in both $\hat V$ and $V^{\mathrm{MC}}$.
\item \emph{Cell TV} is the total variation between the cell masses of the model samples and of the ground-truth samples. Each sample is assigned to a cell by the cell map $\kappa$ of Section~\ref{sec:method} (nearest representative), using the $K$ cells built for that task, which are the same for all three methods; the cell masses are the fractions of samples assigned to each cell,
\[
\hat m_{ik}=\frac{1}{|\hat X_i|}\sum_{x\in\hat X_i}\mathbf{1}[\kappa(x)=k],\qquad m_{ik}=\frac{1}{|Y_i|}\sum_{y\in Y_i}\mathbf{1}[\kappa(y)=k],
\]
and
\[
\mathrm{TV}_{\text{cell}}=\frac1n\sum_{i=1}^n\frac12\sum_{k=1}^K\big|\hat m_{ik}-m_{ik}\big| .
\]
The $\hat\omega$ column of Table~\ref{tab:pertask} replaces $\hat m_{ik}$ by $\hat\omega(k\mid c_i)$.
\end{itemize}

\paragraph{Shared configuration.} The DMC environments are cheetah, walker, quadruped and point-mass maze. Flow budgets are 3M steps on DMC and 8M/10M on the mazes; ours first trains $\hat\omega$ and then the flow. All methods use batch 1024, learning rate $10^{-4}$, one target sample per transition, standardized observations, MLPs with layer normalization (flow $512\times4$ and $\hat\omega$ $512\times3$ on DMC, width 1024 on mazes) rather than the FiLM U-Net of TD-flow, and 10 Euler steps for sampling. Point-mass reach-BR uses a ReBRAC policy retrained with a smaller critic regularizer (actor 3e-4, critic 0.01), because the default policy reaches the target in only 6\% of rollouts. The point-mass loop task and the OGBench mazes use $\gamma=0.995$, and the maze experts are evaluated at a fixed goal. We do not use $\gamma=0.999$ on the mazes: the occupancy of a goal-reaching expert then puts almost all of its mass at the goal, so a model that fits only the neighbourhood of the goal would already score well. Table~\ref{tab:hparams} lists all settings, including those of the GPI models.

\begin{table*}[!htb]
\centering
\caption{Hyperparameters of the GHMs, read from the training flags of the runs behind Table~\ref{tab:pertask} (single policy) and the GPI results (Section~\ref{sec:gpi}, Appendix~\ref{app:gpisetup}). Rows marked ``ours'' apply to anchor-TDF only; gauss and gauss\_R share all other settings and the flow budget. Flow steps are counted after the $\hat\omega$ phase.}
\label{tab:hparams}
\footnotesize
\setlength{\tabcolsep}{3pt}
\begin{tabular}{lcccc}
\toprule
 & \multicolumn{2}{c}{Single policy (Table~\ref{tab:pertask})} & \multicolumn{2}{c}{GPI (policy-conditioned)} \\
\cmidrule(lr){2-3}\cmidrule(lr){4-5}
 & DMC / point-mass & Mazes & DMC & Mazes \\
\midrule
\multicolumn{5}{l}{\emph{Shared by all methods}} \\
Flow network (MLP, layer norm) & $512\times4$ & $1024\times4$ & $1024\times4$ & $1024\times4$ \\
Optimizer & \multicolumn{4}{c}{AdamW, learning rate $10^{-4}$, $\epsilon=10^{-4}$} \\
Weight decay & $10^{-3}$ & $10^{-3}$ & $10^{-2}$ & $10^{-2}$ \\
Batch size & \multicolumn{4}{c}{1024} \\
Target network EMA $\tau$ & \multicolumn{4}{c}{$10^{-3}$} \\
Target samples per transition & \multicolumn{4}{c}{1} \\
Euler steps & \multicolumn{4}{c}{10} \\
Observations & \multicolumn{4}{c}{standardized (Appendix~\ref{app:obsnorm})} \\
Discount $\gamma$ & 0.99 (pm loop 0.995) & 0.995 & 0.99 & 0.995 \\
Flow steps & 3M & 8M (am-large), 10M & 8M & 10M \\
Reflection margin (ours, Gauss-R) & 0.02 & 0.02 & 0.2 (pm: 0.08) & \makecell{0.08 (-large)\\0.2 (-giant)} \\
Policy index during training & -- & -- & $w\sim$ unif.\ sphere & $g\sim$ dataset states \\
\midrule
\multicolumn{5}{l}{\emph{Ours only}} \\
$\hat\omega$ network (MLP, layer norm) & $512\times3$ & $1024\times3$ & $1024\times3$ & $1024\times3$ \\
$\hat\omega$ optimizer & \multicolumn{4}{c}{AdamW, lr $3\cdot10^{-4}$, no weight decay, target EMA $5\cdot10^{-3}$} \\
$\hat\omega$ batch size & 1024 & 1024 & 4096 & 1024 \\
Number of cells $K$ & 6--9, per task & 6--8, per task & \makecell{12 (quad.), 11 (walker)\\13 (cheetah), 8 (pm)} & \makecell{11 (am-large)\\12 (others)} \\
Prior shrink $\lambda$ & 0.7 & 0.5 & 0.7 (walker, pm: 0.5) & 0.7 \\
\midrule
\multicolumn{5}{l}{\emph{Policies}} \\
Policy family & \multicolumn{2}{c}{ReBRAC / LAVL expert per task} & \makecell{FB, $d_z=100$ (walker)\\50 (quad., cheetah)} & goal-cond.\ LAVL \\
Seeds & 3 & 3 & 3 & 2 (-large), 1 (-giant) \\
\bottomrule
\end{tabular}
\end{table*}

\paragraph{Choice of network.} The MLP follows recent flow occupancy models trained with the TD-flow objective, InFOM \citep{zheng2025infom} and occupancy reward shaping \citep{venugopal2026ors}, which both use a $512\times4$ MLP velocity field with layer normalization. Under the same hardware the TD-flow U-Net took 6--7$\times$ longer per run in our hands (walker, 3M steps: about 60 vs 9 GPU-hours), which would not allow 24 single-policy tasks with three seeds, the GPI models and all ablations. Absolute numbers are therefore not comparable to those reported by \citet{farebrother2025tdflow}. All methods in our comparison share the same architecture and budget.

\section{Target speed with and without the stabilizers}
\label{app:stabfig}
\begin{figure}[h]
  \centering
  \includegraphics[width=\linewidth]{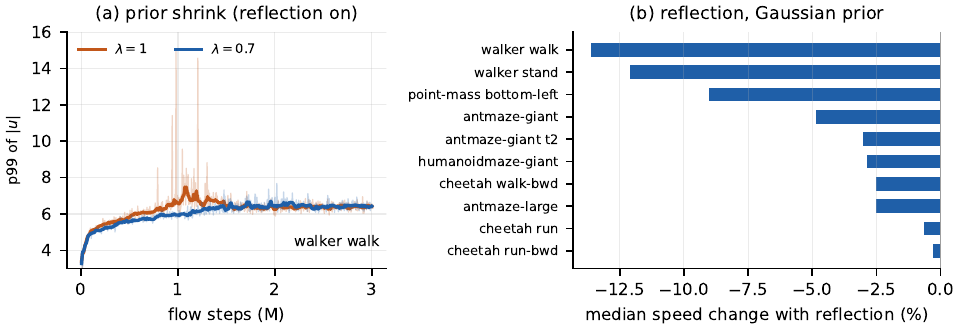}
  \caption{(a) p99 of the flow-target speed $\|u\|$ on walker walk during training (dark: 50k rolling median), with reflection on: without the prior shrink ($\lambda=1$) the speed spikes. (b) Change of the median speed when reflection is added to the Gaussian baseline: largest on walker and point-mass, smallest on cheetah.}
  \label{fig:stab}
\end{figure}

\paragraph{What is measured.} The target speed is the norm $\|u\|$ of the flow-matching regression target $u_t$ of a training pair, i.e.\ how fast the flow must move the sample at that point of its path. Every 5k steps we log its 99th percentile (p99) over the training pairs of the batch, i.e.\ the speed that only 1\% of the pairs exceed. Without the stabilizers this speed blows up and training breaks down: a few bootstrap targets far from the data produce large regression targets, the flow fits them, and the next bootstrap samples drift further. Figure~\ref{fig:stab} shows this.

\paragraph{Prior shrink (Figure~\ref{fig:stab}a).} Both runs have reflection on and differ only in $\lambda$. Without the shrink ($\lambda=1$), the target speed spikes repeatedly on walker walk; with $\lambda=0.7$ it stays flat (about 6.3). The shrink is not always necessary: on quadruped run, $\lambda=1$ trains stably and even has a lower MSE$(V)$ than $\lambda=0.7$ (51.5 against 62.8; Table~\ref{tab:ablvp}), and on antmaze-large and cheetah the speed curves for $\lambda$ between 0.3 and 1 overlap (Appendix~\ref{app:vp}). The shrink acts on the cross-cell pairs: it shortens the offset between anchors that these pairs carry (Appendix~\ref{sec:whyshrink}).

\paragraph{Reflection (Figure~\ref{fig:stab}b).} Here reflection is added to the Gaussian baseline (gauss$\to$gauss\_R), and we report the relative change of the median target speed. Reflection lowers the speed on every task shown, most on walker ($-12$ to $-14\%$), then on point-mass ($-9\%$), whose walls bound the free space, by $2.5$--$5\%$ on the mazes and by at most $2.5\%$ on cheetah. Without reflection, samples generated outside the data range return as bootstrap targets and must be pulled back, which raises the speed of the targets near the boundary.

\section{GPI: setup}
\label{app:gpisetup}
\paragraph{GPI.} Generalized policy improvement \citep{barreto2017successor,borsa2019usfa} combines a family of policies $\{\pi_z\}$ for a given reward $r$. At every state $s$ it evaluates a set of candidate policies and acts with the best one:
\[
a=\pi_{z^\star}(s),\qquad z^\star=\arg\max_{z}\ \hat Q^{\pi_z}(s,\pi_z(s)),\qquad
\hat Q^{\pi_z}(s,a)=\frac{1}{1-\gamma}\,\mathbb{E}_{X\sim m(\cdot\mid s,a,z)}\big[r(X)\big],
\]
where $m(\cdot\mid s,a,z)$ is a GHM conditioned on the policy index $z$, so that one model represents the occupancies of the whole family. We estimate each $\hat Q$ from 128 GHM samples. The GPI protocol follows TD-flow \citep[App.~C.1]{farebrother2025tdflow}: 256 candidate policies per step, 128 GHM samples per value estimate, and on DMC the FB policy family with candidate distributions around the FB training distribution; we average returns over 20 episodes instead of 100. No reward-specific training is needed: the GHM is trained once without rewards, and a new task only changes $r$.

\paragraph{Policy families and candidates.} On DMC and point-mass the family is the FB policy set $\pi_w$ \citep{touati2021learning,touati2023zeroshot}, and at every step GPI compares 256 candidate vectors $w${} drawn from the FB training distribution, together with the task vector $w_r$. On the mazes FB is not a usable family: FB policies trained on the navigate datasets mostly stay near the start state, so few of them travel the route toward the goal $g^\star$, along which the task reward is earned; the zero-shot return of the task's own FB policy (10M steps) is 467 on antmaze-large and 482 on antmaze-giant (tasks 1--2), against 876 and 827 for LAVL. We therefore use the goal-conditioned LAVL policies $\pi_g$ \citep{kang2026lavl}, which reach their goals, with the goal $g$ as the policy index. At every step GPI then compares 256 candidate goals: the task goal $g^\star$ and 255 dataset states, drawn  uniformly from the dataset (the goal distribution the GHMs were trained on).

\paragraph{Models.} The GPI models are policy-conditioned GHMs; all their hyperparameters are listed in Table~\ref{tab:hparams}. For ours, $K$ is chosen by the cap rule with a target of 12 cells (Appendix~\ref{app:anchors}). Point-mass is the exception: its GPI model uses $K=8$ and a reflection margin of 0.08. $\hat\omega$ is trained first (on DMC with batch 4096 for 1.5M steps) and the flow starts from the checkpoint with the lowest validation TD loss; the flow is then trained for 8M steps on DMC and 10M on the mazes. gauss and gauss\_R are the Gaussian-prior TD-flow without and with reflection, with the same networks, margins and number of flow steps.

\paragraph{Why maze GPI saturates.} With exact values, GPI is bounded by the best candidate and by the optimum \citep{barreto2017successor},
\begin{equation*}
\max_{z\in\mathcal Z} Q^{\pi_z}_r(s,a)\;\le\;Q^{\pi^{\rm GPI}}_r(s,a)\;\le\;Q^\star_r(s,a),
\end{equation*}
so the room for improvement is the gap $Q^\star_r-\max_z Q^{\pi_z}_r$. On DMC this gap is large. FB acts with $\pi_{w_r}$, $w_r=\mathbb{E}_{s\sim\rho}[r(s)B(s)]$, which is optimal only for the projection $r_B$ of $r$ onto the span of $B$ (and only up to the errors of $F$ and $B$), so $Q^{\pi_{w_r}}_r<Q^\star_r$; GPI evaluates the true $r$ on GHM samples and can choose, and switch between, better candidates. On the mazes the gap is close to zero. The reward $r_{g^\star}(x)=f(d_{\rm geo}(x,g^\star))$ decreases with the geodesic distance to a single goal, so the optimal policy reaches $g^\star$ along a shortest path, which is what the LAVL policy $\pi_{g^\star}$ is trained to do; since $g^\star$ is among the candidates,
\begin{equation*}
Q^{\pi_{g^\star}}_r\;\le\;Q^{\pi^{\rm GPI}}_r\;\le\;Q^\star_r\;\approx\;Q^{\pi_{g^\star}}_r,
\end{equation*}
and GPI return is capped near the LAVL zero-shot return. Moreover, a goal $g$ near $g^\star$ gives $Q^{\pi_g}_r\approx Q^{\pi_{g^\star}}_r$, so the return barely depends on whether the GHM picks the best candidate. Antmaze episodes almost never fail (returns differ mainly by the travel time from the random start), and on humanoidmaze the remaining failures vary strongly across episodes (standard deviation $\approx250$ over 20 episodes), so return differences between GHMs are within noise.\ Saturation does not make the GHM unnecessary: its values still decide among the candidates, and a stronger flow backbone would give more accurate values and returns; here we keep the backbone fixed to isolate the effect of the anchor prior.

\paragraph{Selection protocol.} We run LAVL toward the task goal $g^\star$ and store the state every 25 steps until 32 evaluation states are collected. At each state $s$ we draw 32 candidate goals: $g^\star$ and 31 dataset states sampled uniformly, the goal distribution the GHMs were trained on. Candidate $i$ is the policy $\pi_{g_i}=\mathrm{LAVL}(\cdot,g_i)$. The GHM value $\hat Q(s,g_i)$ is the task reward averaged over 128 GHM samples, times $(1-\gamma)^{-1}$, as in the GPI rollouts. The reference value $Q_{\mathrm{MC}}(s,g_i)$ is obtained by restoring the stored simulator state and running $\pi_{g_i}$, with $g_i$ fixed, for 1000 steps with discount $\gamma=0.995$. MuJoCo is deterministic and LAVL is run at temperature 0, so one branch gives the exact value; truncation at 1000 steps leaves a weight of $\gamma^{1000}\approx0.7\%$. Per state we compute the Spearman $\rho$ between $\hat Q$ and $Q_{\mathrm{MC}}$ over the candidates, top-1 accuracy ($\arg\max\hat Q=\arg\max Q_{\mathrm{MC}}$), and the normalized regret $\big(\max_i Q_{\mathrm{MC}}-Q_{\mathrm{MC}}(s,g_{\hat\imath})\big)/\big(\max_i Q_{\mathrm{MC}}-\min_i Q_{\mathrm{MC}}\big)$ with $\hat\imath=\arg\max_i\hat Q(s,g_i)$ (0: the best candidate is chosen, 1: the worst), and average over the 32 states. These metrics test the step GPI actually takes, choosing the policy with the largest GHM value, and do not saturate when all candidate policies reach the goal.

\section{Protocols and further results for Section~\ref{sec:analysis}}
\label{app:sec6}
This appendix gives, for each analysis of Section~\ref{sec:analysis} in turn, the measurement protocol, the per-task table and the numbers behind the statements there.

\subsection{Cell masses of the samples (Section~\ref{sec:anchorbias})}
\label{app:celltv}
\paragraph{Protocol.} The cell-TV columns of Table~\ref{tab:pertask} are computed as follows. The cells are those of the anchor-TDF run of the task: every state is assigned to the anchor with the smallest temporal distance $\hat d$, the same assignment as in training, and the TD$^2$-CFM samples are assigned in the same way. For each of the 64 start states $s_0$ of Section~\ref{sec:exp}, the true cell occupancy $\omega^\pi(\cdot\mid s_0,a_0)$, with $a_0=\pi(s_0)$, is the histogram of the 2048 ground-truth occupancy samples over the $K$ cells. We compare it with three distributions $q$ over the cells: $\hat\omega(\cdot\mid s_0,a_0)$ itself, and the histograms of 2048 samples of the trained anchor-TDF and TD$^2$-CFM GHMs from the same $(s_0,a_0)$. The reported number is $\TV(\omega^\pi,q)=\frac12\sum_{c}|\omega^\pi(c\mid s_0,a_0)-q(c)|$ averaged over the 64 start states. Cell TV measures only how the mass is divided among cells, not its shape within a cell, which NormNLL and EMD measure; when one cell holds almost all the occupancy (cheetah, effective $K\approx1$), the TV of $\hat\omega$ is close to zero.

\paragraph{Is the gain only an anchor bias?}\label{app:anchorbias}
A possible concern is that the gains come from an anchor bias rather than from a better occupancy model: if each sample stayed near the anchor of the component it starts from, the cell masses of the samples would simply copy $\hat\omega$, and the scores would improve only because mass is concentrated near the anchors. Part of this is correct, and Proposition~\ref{prop:cellmass} states it: the cell masses of the samples are inherited from $\hat\omega$ up to a TD error. The question is whether the anchors \emph{merely} bias the samples.

\emph{Evidence against}:
\begin{enumerate}[label=(\roman*)]
  \item \emph{The objective does not restrict transport between cells.} For any $\hat\omega$ the fixed point of offset TD$^2$ is $m^\pi$ (Proposition~\ref{prop:fixed}). Mass that $\hat\omega$ puts in the wrong cell is paired with a component of another cell and regressed along a cross-cell path (Section~\ref{sec:method}); moving between cells is part of the target.
  \item \emph{The samples can correct $\hat\omega$.} On point-mass reach-BL, reach-BR, reach-TL and loop and on quadruped walk, the cell masses of the samples are closer to the truth than those of $\hat\omega$ itself, most clearly on reach-TL (cell TV 0.078 against 0.269; Table~\ref{tab:pertask}). Samples that only copied $\hat\omega$ could not do this.
  \item \emph{Mass crosses cells in the toy.} In Figure~\ref{fig:toy}e, $\hat\omega$ gives cell B 0.20 against a true 0.50; 30\% of the pairs start in C and end in B, and the samples put 0.49 on B. With the exact coupling and the same wrong $\hat\omega$ (panel d), B stays at 0.20.
  \item \emph{The metrics penalise concentration.} Samples concentrated near anchors would distort the shape within cells and raise EMD; anchor-TDF instead has a lower EMD than TD$^2$-CFM on 19 of 24 tasks (Table~\ref{tab:pertask}).
\end{enumerate}

\emph{Uniform weights.} As a direct test, we keep the anchors and replace $\hat\omega$ by uniform weights (Appendix~\ref{app:ablsetup}). On point-mass reach-BL, where $\hat\omega$ is much more accurate than a constant, this removes most of the EMD gain at the same NormNLL; on quadruped walk, where it is not, the EMD gain remains but MSE$(V)$ gets worse. The benefit of the learned masses thus tracks the accuracy of $\hat\omega$, which the anchor positions alone would not explain.

\subsection{Mass by temporal distance (Section~\ref{sec:far})}
\label{app:far}
\paragraph{Protocol.} We reuse the evaluation data of Table~\ref{tab:pertask}: for each task, the same 64 start states and, for each of them, the same 2048 ground-truth occupancy samples. The temporal distance $\hat d(s_0,x)$ is the calibrated step count of $\|\phi(s_0)-\phi(x)\|$ under the reach embedding $\phi$ of our seed-0 run of the task, the model that also assigns the cells; it is computed per sample, without cells or anchors, and the same $\phi$ is used for all methods and seeds. The two band thresholds are the $1/3$ and $2/3$ quantiles of $\hat d$ over all ground-truth samples of the task. For each start state we draw 2048 samples from the GHM, compute the share in each band, and take its absolute difference to the share of the ground truth; Table~\ref{tab:far} reports, for the far band and for the sum $\Sigma$ over the three bands, this error averaged over start states and seeds. We use the final checkpoints of Table~\ref{tab:pertask} and up to three seeds per method. Because $\hat d$ comes from our reach model, the bands use the same metric as our cells; the off-support measurement of Appendix~\ref{app:offsupp} uses no part of our model.

\paragraph{Results.} Ours has the smallest summed error $\Sigma$ on 16 of the 24 tasks and is below gauss on 46 of the 67 (task, seed) pairs ($p=0.003$). By band, it improves the near band against both baselines (18 and 20 tasks, $p\le0.023$) and the far band against gauss\_R (19 tasks, $p=0.007$); the far band against gauss (15) and the middle band (14 and 15) are not significant. The largest gains are on point-mass ($\Sigma$ 25--26\% below the better baseline on reach-BL and reach-TR, 11--14\% on reach-TL and loop), walker run (12\%) and the antmazes (5--11\%, on every seed against gauss). Ours is behind on cheetah, where the effective number of cells is at most two (walk and walk-backward against gauss, run against gauss\_R), on quadruped walk (14\%) and humanoidmaze-large task 1 (5\%), and within 3\% of the best on the other tasks it does not win. For comparison, NormNLL is lower for ours on 15 of these 24 tasks against gauss and on 8 against gauss\_R.

\begin{figure}[h]
  \centering
  \includegraphics[width=0.5\linewidth,trim=248 0 0 20,clip]{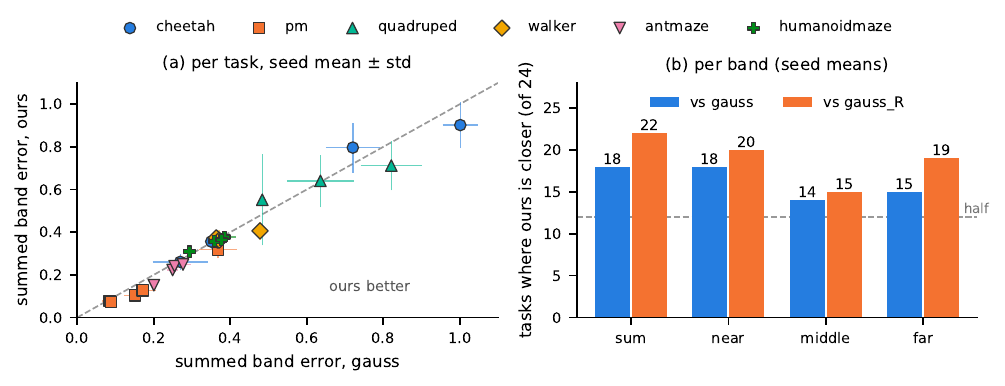}
  \caption{Mass by temporal distance from the start state (Table~\ref{tab:far}): number of the 24 tasks on which ours places its mass over the near, middle and far terciles of the ground truth more accurately than each baseline, for the summed error and per band (seed means); dashed: half of the tasks.}
  \label{fig:far}
\end{figure}

\begin{table}[!htb]
\centering\scriptsize
\caption{Mass error by temporal distance from the start state (seed mean; $\Sigma$ with the standard deviation over seeds). far: $|$model share $-$ true share$|$ in the far tercile; $\Sigma$: sum over the three terciles. Lower is better; bold = best. $^\dagger$Retrained ReBRAC policy.}
\label{tab:far}
\setlength{\tabcolsep}{2.5pt}
\begin{tabular}{lcccccc}
\toprule
 & \multicolumn{2}{c}{ours} & \multicolumn{2}{c}{gauss} & \multicolumn{2}{c}{gauss\_R}\\
\cmidrule(lr){2-3}\cmidrule(lr){4-5}\cmidrule(lr){6-7}
Task & far & $\Sigma$ & far & $\Sigma$ & far & $\Sigma$\\
\midrule
cheetah/run & .059 & .261$\pm$.038 & .089 & .269$\pm$.072 & \textbf{.044} & \textbf{.176$\pm$.020} \\
cheetah/run-bwd & \textbf{.451} & \textbf{.902$\pm$.108} & .501 & 1.002$\pm$.046 & .463 & .927$\pm$.027 \\
cheetah/walk & .153 & .356$\pm$.033 & \textbf{.114} & \textbf{.350$\pm$.003} & .142 & .382$\pm$.024 \\
cheetah/walk-bwd & .398 & .797$\pm$.117 & \textbf{.360} & \textbf{.720$\pm$.070} & .438 & .876$\pm$.076 \\
pm/reach-BL & \textbf{.032} & \textbf{.104$\pm$.009} & .042 & .151$\pm$.029 & .049 & .139$\pm$.045 \\
pm/reach-BR$^\dagger$ & .029 & \textbf{.077$\pm$.007} & \textbf{.028} & .085$\pm$.020 & .029 & .081$\pm$.015 \\
pm/reach-TL & \textbf{.071} & \textbf{.318$\pm$.041} & .092 & .368$\pm$.050 & .083 & .357$\pm$.088 \\
pm/reach-TR & \textbf{.054} & \textbf{.127$\pm$.028} & .074 & .171$\pm$.033 & .074 & .171$\pm$.042 \\
pm/loop ($\gamma{=}0.995$) & .029 & \textbf{.073$\pm$.012} & .027 & .088$\pm$.002 & \textbf{.026} & .085$\pm$.016 \\
quadruped/run & .219 & .641$\pm$.124 & \textbf{.210} & \textbf{.636$\pm$.088} & .256 & .755$\pm$.070 \\
quadruped/stand & \textbf{.243} & \textbf{.712$\pm$.117} & .278 & .821$\pm$.080 & .258 & .759$\pm$.063 \\
quadruped/walk & .161 & .552$\pm$.214 & \textbf{.149} & \textbf{.484$\pm$.010} & .173 & .578$\pm$.092 \\
walker/run & \textbf{.148} & \textbf{.406$\pm$.043} & .163 & .478$\pm$.010 & .162 & .459$\pm$.034 \\
walker/flip & \textbf{.112} & \textbf{.363$\pm$.021} & .115 & .367$\pm$.016 & .117 & .377$\pm$.022 \\
walker/stand & .093 & .374$\pm$.013 & \textbf{.086} & \textbf{.364$\pm$.013} & .092 & .381$\pm$.019 \\
walker/walk & .113 & \textbf{.362$\pm$.048} & \textbf{.113} & .371$\pm$.020 & .118 & .390$\pm$.039 \\
\midrule
antmaze-large / 1 & \textbf{.071} & \textbf{.222$\pm$.001} & .083 & .249$\pm$.014 & .083 & .250$\pm$.007 \\
antmaze-large / 2 & \textbf{.037} & \textbf{.151$\pm$.010} & .056 & .200$\pm$.008 & .049 & .166$\pm$.006 \\
antmaze-giant / 1 & \textbf{.083} & \textbf{.241$\pm$.002} & .092 & .254$\pm$.015 & .089 & .256$\pm$.017 \\
antmaze-giant / 2 & \textbf{.090} & \textbf{.248$\pm$.007} & .104 & .276$\pm$.020 & .110 & .279$\pm$.008 \\
humanoid-large / 1 & .122 & .308$\pm$.013 & \textbf{.115} & \textbf{.294} & .128 & .310$\pm$.004 \\
humanoid-large / 2 & \textbf{.145} & .357$\pm$.017 & .152 & .360$\pm$.006 & .147 & \textbf{.354$\pm$.010} \\
humanoid-giant / 1 & \textbf{.158} & \textbf{.377$\pm$.021} & .161 & .385$\pm$.030 & .160 & .380$\pm$.002 \\
humanoid-giant / 2 & \textbf{.141} & \textbf{.364$\pm$.009} & .157 & .378$\pm$.012 & .153 & .371 \\
\bottomrule
\end{tabular}
\end{table}

\subsection{Regression error and ambiguity (Section~\ref{sec:interf})}
\label{app:fmloss}
\paragraph{Flow-matching error.} For each task we take the seed-0 GHM (seed 1 for humanoidmaze-giant, marked $^\ast$) at its final checkpoint, draw ground-truth occupancy samples $x_1$ from simulator rollouts, pair each with a source point $x_0$ by the method's own coupling (ours: the anchor component of the cell of $x_1$, with the reflected path of Section~\ref{sec:method}; gauss: independent $\mathcal N(0,I)$), and average $\|v_\theta(x_t,t\mid c)-(x_1-x_0)\|^2/d$ over the pairs at $t\in\{0.05,0.15,\dots,0.95\}$. The error includes the irreducible conditional variance of the target, so only differences between methods are meaningful. The coupling of ours also has shorter paths on every task (path-length column), so the same occupancy is learned along easier regression targets.

\paragraph{Between-cell share and ambiguity.} For the same six tasks (12 start states, ground truth of Table~\ref{tab:pertask}) we split the variance of the target $x_1$, in flow coordinates, into a between-cell part $V_b=\sum_kw_k\|m_k-\bar m\|^2/d$ and a within-cell part $V_w$, using the cells and coordinates of the anchor-TDF model. We estimate the ambiguity $\varepsilon_{\mathrm{mix}}(t)=\Ex[1-\max_k\Pr(\kappa(x_1)=k\mid x_t)]$, the probability that the cell of the target cannot be read off $x_t$, by the leave-one-out label share among the 32 nearest neighbours of $x_t$, with two source points per target. Both couplings use the same coordinates and cells, so only the source differs. The anchor coupling lowers $\varepsilon_{\mathrm{mix}}$ on every task except humanoidmaze-giant at $t=0.05$, where the two are tied, and the gap grows with the between-cell share $V_b/(V_b+V_w)$ (right of Table~\ref{tab:fmloss}). Neighbouring anchors overlap ($\Delta/\sigma$ of 0.6--1.7), so $\varepsilon_{\mathrm{mix}}(0)$ is not zero, and on four of the six tasks the target cells are adjacent pieces of one connected occupancy ($\Delta/s$ of 2.1--3.7).

\begin{table*}[!htb]
\centering\scriptsize
\caption{Regression error and ambiguity on six tasks. Pairs of numbers are ours / gauss; for these columns lower is better and bold marks the better method. Left: flow-matching error per dimension at three values of $t$ and averaged over ten, and path length $\mathbb E\|x_1-x_0\|^2/d$ of each method's own coupling, which upper-bounds the interference (Prop.~\ref{prop:cellmassiii}(iii)). Right: properties of the task, not scores. $V_b/(V_b+V_w)$ is the share of the target variance that lies between cells: the larger it is, the more interference a Gaussian source leaves (Prop.~\ref{prop:interfmain}(i)) and the more the anchor coupling can remove. $\Delta/\sigma$ is the median distance between neighbouring anchors in units of their width: the bound of Prop.~\ref{prop:interfmain}(ii) is small only for $\Delta/\sigma\gtrsim4$, so values near 1 mean overlapping anchors and a non-zero ambiguity even for ours. $\Delta/s$ is the same median distance between the means of the target cells, in units of the within-cell standard deviation of the target; touching Voronoi cells of a connected distribution already give about 2--3.5 (two halves of a uniform segment: $\sqrt{12}\approx3.5$). $\varepsilon_{\mathrm{mix}}(t)$ is the probability that the cell of the target cannot be read off $x_t$ (0: always identifiable; $1-\max_kw_k$: no information, the Gaussian source at $t=0$), for ours / a Gaussian source with the same cells and coordinates. $^\ast$Seed 1.}
\label{tab:fmloss}\label{tab:emix}
\setlength{\tabcolsep}{3pt}
\begin{tabular}{lccccc|ccccc}
\toprule
 & \multicolumn{5}{c|}{flow-matching error} & \multicolumn{5}{c}{cell structure and ambiguity} \\
Task & $t=0.05$ & $t=0.45$ & $t=0.95$ & mean & path length & $V_b/(V_b+V_w)$ & $\Delta/\sigma$ & $\Delta/s$ & $\varepsilon_{\mathrm{mix}}(0.05)$ & $\varepsilon_{\mathrm{mix}}(0.55)$ \\
\midrule
point-mass reach-BL & \textbf{0.248} / 0.322 & \textbf{0.372} / 0.671 & \textbf{0.625} / 1.190 & \textbf{0.385} / 0.694 & 1.11 / 1.71 & 0.68 & 1.24 & 5.18 & \textbf{0.38} / 0.52 & \textbf{0.19} / 0.36 \\
quadruped walk & 0.940 / \textbf{0.937} & \textbf{1.101} / 1.159 & \textbf{0.980} / 1.151 & \textbf{1.030} / 1.097 & 1.72 / 1.86 & 0.15 & 1.66 & 5.93 & \textbf{0.55} / 0.59 & \textbf{0.18} / 0.21 \\
walker flip & \textbf{0.725} / 0.755 & \textbf{0.849} / 1.108 & \textbf{0.775} / 0.847 & \textbf{0.776} / 0.949 & 1.41 / 1.82 & 0.20 & 1.39 & 3.61 & \textbf{0.59} / 0.65 & \textbf{0.32} / 0.42 \\
cheetah walk & \textbf{0.672} / 0.704 & \textbf{1.204} / 1.299 & \textbf{1.127} / 1.265 & \textbf{1.072} / 1.168 & 1.51 / 1.71 & 0.06 & 1.14 & 2.05 & \textbf{0.35} / 0.42 & \textbf{0.14} / 0.21 \\
antmaze-large task 2 & \textbf{0.937} / 0.953 & \textbf{0.959} / 1.089 & \textbf{0.904} / 0.997 & \textbf{0.933} / 1.016 & 1.77 / 1.94 & 0.12 & 1.02 & 3.27 & \textbf{0.55} / 0.57 & \textbf{0.30} / 0.35 \\
humanoid-giant task 1$^\ast$ & \textbf{1.054} / 1.059 & \textbf{0.842} / 0.886 & \textbf{0.860} / 0.934 & \textbf{0.895} / 0.940 & 1.90 / 2.00 & 0.04 & 0.62 & 3.65 & 0.28 / 0.28 & 0.09 / 0.10 \\
\bottomrule
\end{tabular}
\end{table*}

\subsection{Samples off the data support (Section~\ref{sec:offsupp})}
\label{app:offsupp}
\paragraph{Protocol.} We redraw the samples of the EMD evaluation (the same 64 start states, 2048 samples each, same random keys) and measure, in the observation space of the EMD, each sample's distance to the nearest of $2\cdot10^5$ dataset states (a fixed random subset shared by all methods). A sample is off-support if this distance exceeds $\tau$, the 99th percentile of the same distance for the ground-truth samples of the task; the off-support share is the fraction of such samples. Point-mass reach-TL is left out of the counts: all three methods exceed 27\% there, so $\tau$ is too tight for this task.

\paragraph{Results.} On DMC and point-mass, ours has the lowest off-support share on 11 of 15 tasks, e.g.\ point-mass reach-BR 2.8\% against 4.7\% (gauss) and 3.9\% (gauss\_R) and loop 3.6\% against 5.1\% and 5.2\%; with the 95th percentile as threshold, ours is below gauss on 20 of 24 tasks. On the mazes, reflection already removes most off-support samples (antmaze-large task 2: 18.3\% for gauss, 2.0\% for gauss\_R), and ours stays at this low level. The toy shows why the two mechanisms complement each other: reflection removes samples outside the data box, the anchor prior those between cells (Figure~\ref{fig:toy}a$'$).

\begin{table}[!htb]
\centering\scriptsize
\caption{Off-support share of GHM samples in \% (seed mean). Lower is better; bold = best. $^\dagger$Retrained ReBRAC policy. $^\ast$Left out of the counts (see text).}
\label{tab:offsupp}
\setlength{\tabcolsep}{3pt}
\begin{tabular}{lccc}
\toprule
Task & ours & gauss & gauss\_R \\
\midrule
cheetah/run & \textbf{0.2} & 0.5 & 0.3 \\
cheetah/run-bwd & \textbf{0.1} & 0.5 & 0.3 \\
cheetah/walk & 0.7 & 0.7 & \textbf{0.6} \\
cheetah/walk-bwd & 0.5 & \textbf{0.4} & 0.5 \\
pm/reach-BL & \textbf{0.7} & 1.0 & 0.9 \\
pm/reach-BR$^\dagger$ & \textbf{2.8} & 4.7 & 3.9 \\
pm/reach-TL$^\ast$ & 35.2 & 30.2 & \textbf{27.5} \\
pm/reach-TR & \textbf{4.9} & 6.3 & 5.3 \\
pm/loop ($\gamma{=}0.995$) & \textbf{3.6} & 5.1 & 5.2 \\
quadruped/run & 0.8 & \textbf{0.8} & 0.8 \\
quadruped/stand & \textbf{0.5} & 0.8 & 0.6 \\
quadruped/walk & 0.8 & 1.0 & \textbf{0.7} \\
walker/run & \textbf{0.3} & 0.6 & 0.5 \\
walker/flip & \textbf{0.4} & 0.6 & 0.4 \\
walker/stand & \textbf{0.3} & 0.4 & 0.4 \\
walker/walk & \textbf{0.7} & 1.0 & 0.8 \\
\midrule
antmaze-large / 1 & 2.4 & 7.3 & \textbf{2.3} \\
antmaze-large / 2 & 2.1 & 18.3 & \textbf{2.0} \\
antmaze-giant / 1 & 1.3 & 4.4 & \textbf{1.2} \\
antmaze-giant / 2 & 1.6 & 3.6 & \textbf{1.3} \\
humanoid-large / 1 & 0.2 & \textbf{0.2} & 0.2 \\
humanoid-large / 2 & 0.2 & 0.2 & \textbf{0.1} \\
humanoid-giant / 1 & 0.1 & 0.3 & \textbf{0.1} \\
humanoid-giant / 2 & 0.2 & 0.1 & \textbf{0.1} \\
\bottomrule
\end{tabular}
\end{table}

\section{Reflection versus anchor prior}
\label{app:decomp}\label{app:moreanalysis}
\paragraph{Decomposition.} gauss and gauss\_R differ only in the reflected flow, and gauss\_R and ours only in the prior, so
\begin{equation}
  \text{ours}-\text{gauss}=\underbrace{(\text{gauss\_R}-\text{gauss})}_{\text{reflection}}+\underbrace{(\text{ours}-\text{gauss\_R})}_{\text{anchor}} .
\end{equation}
The anchor part changes the source and the coupling together: gauss\_R pairs a Gaussian source with targets independently, while ours draws the source from the $\hat\omega$-weighted anchor prior and pairs each anchor with the targets of its cell (Section~\ref{sec:method}). The decomposition does not separate these two.
Table~\ref{tab:decomp} gives both parts per task. In short, the anchor prior improves \emph{where} the mass goes, and the reflection mainly the density.

\begin{figure}[t]
  \centering
  \includegraphics[width=0.75\linewidth]{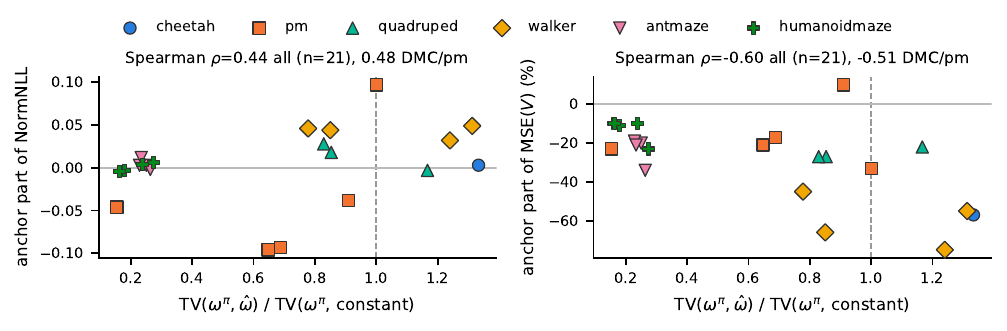}
  \caption{Anchor part of Table~\ref{tab:decomp} (ours$-$gauss\_R: anchor prior and anchor coupling together) against the accuracy of $\hat\omega$ relative to a constant predictor (left of the dashed line: $\hat\omega$ is better). The value gain does not need an accurate $\hat\omega$: the MSE$(V)$ part is negative on almost every task, on both sides of the line. On the mazes, where $\hat\omega$ is most accurate, the MSE$(V)$ part is $-10$ to $-34\%$ and the NLL part is near zero; on the other tasks the NLL part follows the accuracy of $\hat\omega$, which can be checked before the flow is trained. Cheetah tasks with one occupied cell are omitted (ratio undefined).}
  \label{fig:anchoromega}
\end{figure}

\paragraph{Value error.} The MSE$(V)$ gain comes almost entirely from the anchor part: walker $-45$ to $-75\%$, quadruped $-22$ to $-27\%$, cheetah walk $-57\%$, point-mass $-17$ to $-33\%$ on four of five tasks and every maze $-10$ to $-34\%$. The reflection part often makes it worse (walker walk $+36\%$, stand $+34\%$). The anchor part of MSE$(V)$ is a gain even where $\hat\omega$ is no better than a constant predictor (Figure~\ref{fig:anchoromega}): it is negative on seven of the eight point-mass and quadruped tasks, and its size is only weakly related to $\TV(\omega^\star,\hat\omega)/\TV(\omega^\star,\text{constant})$ (Spearman $\rho=-0.18$ over these eight tasks). Walker and cheetah are left out of this correlation: on cheetah most tasks occupy a single cell, so the ratio is undefined, and walker's large anchor part ($-45$ to $-75\%$) would dominate the rank.

\paragraph{Samples.} The anchor prior gains in EMD where the occupancy has several separated modes and costs almost nothing elsewhere. On point-mass, whose goal-reaching policies spread over 2.6--7.2 effective cells, it lowers EMD on all five tasks (reach-BL $-27\%$, loop $-21\%$, reach-TL $-18\%$, reach-BR $-13\%$, reach-TR $-10\%$). On the other 19 tasks the anchor part stays between $-6\%$ and $+2\%$ and is positive on only four of them, so the value gains above are not bought with worse samples.

\paragraph{Likelihood.}\label{sec:narrow} With $z=\psi_1^{-1}(x)$, the NLL splits exactly into
\begin{equation}
  \label{eq:nll}
  \mathrm{NLL}(x)=\underbrace{-\log p_0(z\mid c)}_{\text{prior}}+\underbrace{\int_0^1\nabla\!\cdot v_\theta(c,x_t,t)\,dt}_{\text{volume}} ,
\end{equation}
and a narrow prior component that the flow must spread is paid in the volume term. The anchor part of NLL follows the accuracy of $\hat\omega$ ($\rho=+0.61$), so it is a diagnosable effect rather than a hidden cost: it is smaller where $\hat\omega$ beats a constant predictor (mean $-0.017$ nats, 8 tasks) than where it does not ($+0.044$, 4 tasks). The prior term of Eq.~\eqref{eq:nll} explains why. With $p_{\mathrm{A}}(z\mid c)=\sum_j\hat\omega(j\mid c)\,\Nc(z;\mu_j,\Sigma_j)$, a point $z$ in component $k$ has
\[
  -\log p_{\mathrm{A}}(z\mid c)\le-\log\hat\omega(k\mid c)-\log\Nc(z;\mu_k,\Sigma_k),
\]
nearly tight for separated components. A cell that $\hat\omega$ under-weights therefore costs $-\log\hat\omega(k\mid c)$, unless the flow moves mass into it, which is paid in the volume term; with an accurate $\hat\omega$ both costs are small. Because $\hat\omega$ is trained before the flow, its accuracy can be checked on policy rollouts before any flow training (TV column of Table~\ref{tab:decomp}).

\paragraph{Mazes.} The mazes show the favourable end of this relation. There $\hat\omega$ is accurate: its TV to $\omega^\star$ is 0.18--0.27 of a constant predictor's, i.e.\ 3.7--5.6 times smaller. The NLL part is negligible ($-0.004$ to $+0.012$ nats) and the MSE$(V)$ part is a gain on all eight tasks ($-10$ to $-34\%$). Their points sit together at a small ratio and a near-zero NLL part, exactly what the bound predicts for an accurate $\hat\omega$; this cluster lowers the rank correlation over all tasks to $0.44$.

\begin{table}[t]
  \caption{Reflection vs anchor parts of ours$-$gauss from the seed means of Table~\ref{tab:pertask} (NLL in nats; EMD and MSE$(V)$ in \% of gauss; negative = gain), with the effective number of occupied cells (effK) and $\TV(\omega^\star,\hat\omega)$ / $\TV(\omega^\star,\text{constant})$ of seed 0 (DMC and point-mass).}
  \label{tab:decomp}
  \centering
  \scriptsize
  \setlength{\tabcolsep}{3pt}
  \begin{tabular}{l cc cc cc c c}
    \toprule
    & \multicolumn{2}{c}{NormNLL} & \multicolumn{2}{c}{EMD} & \multicolumn{2}{c}{MSE$(V)$} & & \\
    \cmidrule(lr){2-3}\cmidrule(lr){4-5}\cmidrule(lr){6-7}
    Task & refl. & anchor & refl. & anchor & refl. & anchor & effK & TV $\hat\omega$/const \\
    \midrule
cheetah/run & -0.025 & +0.012 & +3\% & +1\% & +21\% & +5\% & 1.0 & 0.02/0.00 \\
cheetah/run-bwd & -0.071 & +0.080 & -9\% & +1\% & +0\% & +5\% & 1.0 & 0.00/0.00 \\
cheetah/walk & -0.049 & +0.003 & -2\% & +0\% & +4\% & -57\% & 2.0 & 0.04/0.03 \\
cheetah/walk-bwd & +0.005 & -0.027 & +4\% & -3\% & -10\% & +6\% & 1.0 & 0.00/0.00 \\
pm/reach-BL & -0.065 & -0.093 & -4\% & -27\% & -2\% & -17\% & 3.7 & 0.11/0.16 \\
pm/reach-BR$^\dagger$ & -0.071 & -0.046 & +13\% & -13\% & +12\% & -23\% & 5.1 & 0.06/0.39 \\
pm/reach-TL & +0.017 & +0.097 & +9\% & -18\% & -8\% & -33\% & 2.6 & 0.27/0.27 \\
pm/reach-TR & -0.026 & -0.038 & +0\% & -10\% & -4\% & +10\% & 3.8 & 0.10/0.11 \\
pm/loop ($\gamma{=}0.995$) & -0.073 & -0.096 & +2\% & -21\% & +19\% & -21\% & 7.2 & 0.11/0.17 \\
quadruped/run & -0.028 & +0.018 & -1\% & -0\% & +7\% & -27\% & 6.4 & 0.29/0.34 \\
quadruped/stand & -0.028 & +0.028 & -1\% & -3\% & -11\% & -27\% & 6.2 & 0.29/0.35 \\
quadruped/walk & -0.045 & -0.003 & -2\% & -1\% & -25\% & -22\% & 6.1 & 0.28/0.24 \\
walker/run & +0.023 & +0.049 & -1\% & -1\% & +6\% & -55\% & 3.0 & 0.21/0.16 \\
walker/flip & +0.079 & +0.046 & -0\% & -0\% & +13\% & -45\% & 7.2 & 0.21/0.27 \\
walker/stand & +0.085 & +0.032 & +2\% & -1\% & +34\% & -75\% & 5.2 & 0.31/0.25 \\
walker/walk & +0.016 & +0.044 & -4\% & +1\% & +36\% & -66\% & 4.5 & 0.17/0.20 \\
\midrule
\multicolumn{9}{l}{\textit{OGBench mazes}}\\
am-large/1 & +0.004 & +0.003 & -4\% & -4\% & -3\% & -20\% & 7.1 & 0.10/0.40 \\
am-large/2 & -0.003 & -0.002 & -19\% & -6\% & -3\% & -34\% & 6.9 & 0.10/0.38 \\
am-giant/1 & -0.008 & +0.003 & -1\% & -3\% & +7\% & -19\% & 6.2 & 0.13/0.57 \\
am-giant/2 & -0.002 & +0.012 & +0\% & +2\% & +3\% & -21\% & 7.4 & 0.14/0.60 \\
hm-large/1 & -0.015 & +0.006 & -1\% & -1\% & -1\% & -23\% & 7.3 & 0.17/0.62 \\
hm-large/2 & -0.016 & +0.004 & -1\% & -1\% & +6\% & -10\% & 7.6 & 0.15/0.63 \\
hm-giant/1 & -0.003 & -0.003 & -2\% & -1\% & -3\% & -11\% & 6.4 & 0.12/0.67 \\
hm-giant/2 & -0.014 & -0.004 & -1\% & -1\% & -4\% & -10\% & 5.8 & 0.11/0.68 \\
    \bottomrule
  \end{tabular}
  \par\vspace{2pt}{\scriptsize $^\dagger$Retrained ReBRAC policy (Table~\ref{tab:pertask}).}
\end{table}

\section{Ablations}
\label{app:moreablation}\label{app:ablsetup}
Each ablation changes one component of anchor-TDF as used in Table~\ref{tab:pertask} and keeps everything else fixed (cells, flow budget and evaluation). The tasks cover three regimes: $\hat\omega$ clearly better than a constant, $\hat\omega$ no better than a constant, and the mazes, where the occupancy spreads over the most cells. The mixture-weight ablation uses three seeds on DMC and point-mass and one seed on the mazes; the other ablations use seed 0.

\subsection{Mixture weights}
\paragraph{Setup.} We replace the learned weights $\hat\omega(\cdot\mid s,a)$ by a uniform mixture $1/K$ over the same anchors (no $\omega$ phase; same coupling and offset term, so the fixed point is unchanged). If the gain comes from the learned cell masses (Proposition~\ref{prop:cellmass}) and not merely from a multi-modal source, uniform weights should lose most of it where $\hat\omega$ beats a constant (Table~\ref{tab:ablcfull}).

\paragraph{Where $\hat\omega$ beats a constant,} the learned masses carry the sample-level gain. On point-mass reach-BL, uniform weights lose most of the EMD gain ($2.70$ against $1.80\times10^{-3}$; learned weights are better on every seed) at the same NormNLL, and quadruped stand behaves the same way (EMD $933$ against $895$). On the antmazes, learned weights lower EMD by 9--12\% and MSE$(V)$ by 17--51\% (antmaze-large task 2: MSE$(V)$ 67 against 137); with uniform weights, antmaze-large falls behind both Gaussian baselines in MSE$(V)$.

\paragraph{Where it does not.} On quadruped walk, where $\hat\omega$ is no better than a constant, uniform weights keep the EMD gain ($972$ against $969$) but raise MSE$(V)$ on every seed ($184$ against $119$): the mixture source alone carries the sample quality, and the learned masses still improve the value. On quadruped run, where $\hat\omega$ is only slightly better than a constant, the two weightings are within the seed spread on all three metrics.

\begin{table}[h]
  \caption{Mixture weights: uniform vs learned ($\hat\omega$, ours), with the Gaussian baselines. NormNLL / EMD / MSE$(V)$, lower is better; mean $\pm$ std over $n$ seeds for the weight variants; gauss and gauss\_R are the seed means of Table~\ref{tab:pertask}. TV: distance to the true cell occupancy (from simulator rollouts at the evaluation start states) of $\hat\omega$ / of the best constant. EMD of point-mass in units of $10^{-3}$; bold = best per task.}
  \label{tab:ablcfull}
  \centering
  \scriptsize
  \begin{tabular}{llccc}
    \toprule
    & prior & NormNLL & EMD & MSE$(V)$ \\
    \midrule
    \multicolumn{5}{l}{\textit{pm reach-BL} ($n=3$; TV $\hat\omega$ / const.\ 0.11 / 0.16)} \\
       & uniform weights & $-2.758$ & $2.70{\pm}0.53$ & $155{\pm}5$ \\
       & $\hat\omega$ (ours) & $\mathbf{-2.762}$ & $\mathbf{1.80{\pm}0.10}$ & $\mathbf{147{\pm}19}$ \\
       & gauss & $-2.604$ & $2.6$ & $180.4$ \\
       & gauss\_R & $-2.669$ & $2.5$ & $176.8$ \\
    \midrule
    \multicolumn{5}{l}{\textit{quadruped stand} ($n=3$; TV $\hat\omega$ / const.\ 0.285 / 0.351)} \\
       & uniform weights & $0.920{\pm}0.027$ & $933{\pm}21$ & $211{\pm}55$ \\
       & $\hat\omega$ (ours) & $0.934{\pm}0.024$ & $\mathbf{895{\pm}14}$ & $\mathbf{190{\pm}49}$ \\
       & gauss & $0.934$ & $941$ & $307$ \\
       & gauss\_R & $\mathbf{0.906}$ & $928$ & $273$ \\
    \midrule
    \multicolumn{5}{l}{\textit{quadruped walk} ($n=3$; TV $\hat\omega$ / const.\ 0.28 / 0.24)} \\
       & uniform weights & $0.979{\pm}0.035$ & $972{\pm}11$ & $184{\pm}35$ \\
       & $\hat\omega$ (ours) & $\mathbf{0.955}$ & $\mathbf{969{\pm}15}$ & $\mathbf{119{\pm}16}$ \\
       & gauss & $1.003$ & $990$ & $227$ \\
       & gauss\_R & $0.958$ & $975$ & $169$ \\
    \midrule
    \multicolumn{5}{l}{\textit{quadruped run} ($n=3$; TV $\hat\omega$ / const.\ 0.29 / 0.34)} \\
       & uniform weights & $0.962{\pm}0.025$ & $1055{\pm}19$ & $\mathbf{67{\pm}5}$ \\
       & $\hat\omega$ (ours) & $0.962{\pm}0.011$ & $\mathbf{1050{\pm}5}$ & $72{\pm}8$ \\
       & gauss & $0.972$ & $1062$ & $90$ \\
       & gauss\_R & $\mathbf{0.944}$ & $1055$ & $96$ \\
    \midrule
    \multicolumn{5}{l}{\textit{antmaze-large task 1} ($n=1$, flow 8M; TV $\hat\omega$ / const.\ 0.10 / 0.40)} \\
       & uniform weights & $-0.137$ & $49.7$ & $141.5$ \\
       & $\hat\omega$ (ours) & $-0.144$ & $\mathbf{43.6}$ & $\mathbf{89.2}$ \\
       & gauss & $\mathbf{-0.147}$ & $48$ & $123$ \\
       & gauss\_R & $-0.143$ & $46$ & $119$ \\
    \midrule
    \multicolumn{5}{l}{\textit{antmaze-large task 2} ($n=1$, flow 8M; TV $\hat\omega$ / const.\ 0.10 / 0.38)} \\
       & uniform weights & $-0.089$ & $38.3$ & $136.6$ \\
       & $\hat\omega$ (ours) & $\mathbf{-0.105}$ & $\mathbf{35}$ & $\mathbf{67}$ \\
       & gauss & $-0.093$ & $48$ & $116$ \\
       & gauss\_R & $-0.096$ & $39$ & $113$ \\
    \midrule
    \multicolumn{5}{l}{\textit{antmaze-giant task 1} ($n=1$, flow 10M; TV $\hat\omega$ / const.\ 0.13 / 0.57)} \\
       & uniform weights & $\mathbf{-0.148}$ & $75.6$ & $99.2$ \\
       & $\hat\omega$ (ours) & $-0.135$ & $\mathbf{68.0}$ & $\mathbf{82.2}$ \\
       & gauss & $-0.133$ & $71$ & $90$ \\
       & gauss\_R & $-0.141$ & $70$ & $96$ \\
    \bottomrule
  \end{tabular}
\end{table}

\subsection{Prior shrink}
\label{app:vp}
\paragraph{What the shrink does.} The shrink applies to the training noise, the bootstrap noise, inference and the likelihood alike; the cells and the $\omega$ labels use the original anchors. Unshrunk, narrow components make the posterior over components switch abruptly at cell boundaries. The bootstrap pairs that switch component then carry longer offsets, and through the bootstrap targets they inflate the field everywhere. The shrink reduces both terms of the offset cost in Lemma~\ref{lem:w2}: $\|\mu_{k'}-\mu_k\|^2$ by $\lambda^2$, and the width mismatch by pulling all widths towards 1. Too strong a shrink makes components overlap and brings back the interference of Proposition~\ref{prop:interf}.

\paragraph{Choice.} We use $\lambda=0.7$ on DMC and point-mass and $\lambda=0.5$ on the mazes.

\begin{table}[h]
  \caption{Prior shrink and reflection (seed 0, flow budget of Table~\ref{tab:pertask}). NormNLL / EMD / MSE$(V)$; the main setting of each task is underlined (quadruped run $\lambda=0.7$: values of Table~\ref{tab:pertask}); ``no refl.'' keeps the main $\lambda$ and turns reflection off. Flow steps: 3M.}
  \label{tab:ablvp}
  \centering
  \scriptsize
  \setlength{\tabcolsep}{3pt}
  \begin{tabular}{lcccc}
    \toprule
    Task & $\lambda=0.5$ & $\lambda=0.7$ & $\lambda=1.0$ & no refl. \\
    \midrule
    quadruped run & \textbf{0.937} / 1043 / 59.9 & \underline{0.962 / 1050 / 71.5} & 0.956 / 1056 / \textbf{51.5} & 0.968 / \textbf{1040} / 64.3 \\
    \bottomrule
  \end{tabular}
\end{table}

\paragraph{Results.} The flow-target speed without the shrink spikes repeatedly on walker (Figure~\ref{fig:stab}a), and NormNLL is worse with $\lambda=1$ on every task in Tables~\ref{tab:ablvp} and~\ref{tab:whyshrink}.

\begin{figure}[h]
  \centering
  \includegraphics[width=\linewidth]{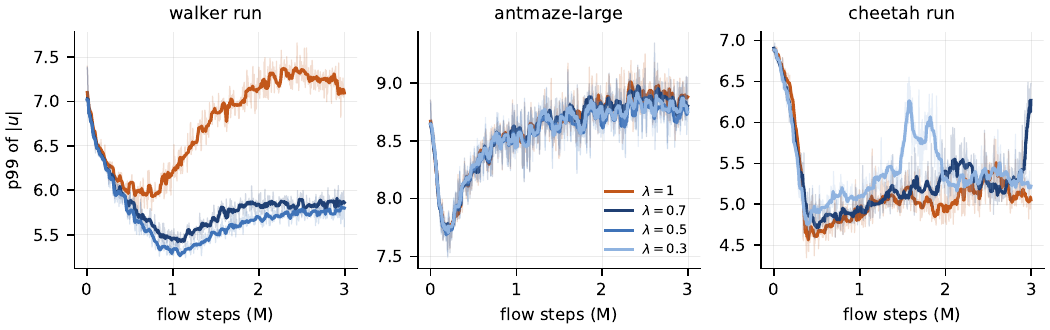}
  \caption{p99 of the flow-target speed for a sweep over the prior shrink $\lambda$ (reflection; light: every 5k steps, dark: 50k rolling median).}
  \label{fig:shrinkold}
\end{figure}

\paragraph{Target speed across $\lambda$.} All $\lambda=1$ runs use reflection, so they are the ``reflection only'' variant. In a sweep over $\lambda$ (Figure~\ref{fig:shrinkold}), the unshrunk prior drives the speed up from 1M flow steps on walker (7.2 against 5.8 at the end). On antmaze-large and cheetah the curves for $\lambda\in\{0.3,\dots,1\}$ overlap, but NormNLL is still worse with $\lambda=1$ (antmaze $-0.059$ against $-0.083$, cheetah 1.666 against 1.615 for $\lambda=0.7$).

\paragraph{Why reflection is not enough.}\label{sec:whyshrink} Reflection and the shrink act at different places: reflection at the boundary of the data box, the shrink at the cell boundaries inside it. Every $\lambda=1$ run below has reflection on, so it isolates the shrink (Table~\ref{tab:whyshrink}).
\begin{enumerate}[label=(\roman*)]
  \item Without the shrink, the offset of the bootstrap pairs that switch component is 1.5--1.7$\times$ longer (Table~\ref{tab:whyshrink}), as Lemma~\ref{lem:w2} predicts.
  \item These pairs are few (0.4--1.8\%) but set the field everywhere through the bootstrap targets. On walker this shows up, even with reflection, as spikes or a steady rise of the target speed and a 3--7$\times$ larger MSE$(V)$.
  \item Where the speed does not react (antmaze, cheetah), NormNLL is still worse with $\lambda=1$; our hypothesis is the volume cost of narrower components (Appendix~\ref{sec:narrow}).
\end{enumerate}
None of these effects involves the boundary of the data, so reflection cannot provide them.

\begin{table}[h]
  \caption{Prior shrink with reflection on: $\lambda=1$ vs $0.7$ (seed 0). Offset = p99 offset of component-switching bootstrap pairs (standardized units); speed = p99 of the flow-target speed.}
  \label{tab:whyshrink}
  \centering
  \scriptsize
  \begin{tabular}{lccc}
    \toprule
    Task & offset ($\lambda{=}1$ / $0.7$) & speed with $\lambda=1$ & NormNLL / MSE$(V)$ ($\lambda{=}1$ vs $0.7$) \\
    \midrule
    antmaze-large & 2.39 / 1.43 & unchanged & $-0.059$ / 44 vs $-0.083$ / 47 \\
    cheetah run & 2.23 / 1.53 & unchanged & 1.666 / 86 vs 1.615 / 82 \\
    \bottomrule
  \end{tabular}
\end{table}

\subsection{Distance used to build the cells}
We replace the temporal distance $\hat d$ by a Euclidean distance in standardized coordinates in the cover, the Voronoi assignment and the merge, with the same cap rule for $K$, and retrain $\hat\omega$ and the flow (Table~\ref{tab:abldist}). We expect the two to be close on locomotion, where spatial and temporal proximity mostly agree, and the temporal distance to matter in mazes, where walls separate nearby states.

\paragraph{Results.} The temporal distance is better on all four tasks in NormNLL and MSE$(V)$ and equal or better in EMD (Table~\ref{tab:abldist}). The EMD gap is largest on the two maze-like tasks: on antmaze-large task 1 the Euclidean cells raise EMD by 15\% and MSE$(V)$ by 37\%, since a Euclidean cell joins states on both sides of a wall; on point-mass reach-BL EMD rises from $1.71$ to $3.23\times10^{-3}$ and MSE$(V)$ from 132 to 179. On walker walk EMD is equal and NormNLL / MSE$(V)$ are worse by $0.12$ / 8\%. On quadruped walk the Euclidean cells cost 4\% in EMD and 42\% in MSE$(V)$.

\begin{table}[h]
  \caption{Distance used to build the cells: temporal ($\hat d$, ours) vs Euclidean (seed 0, flow budget of Table~\ref{tab:pertask}). $K$ and NormNLL / EMD / MSE$(V)$. EMD of point-mass in units of $10^{-3}$.}
  \label{tab:abldist}
  \centering
  \scriptsize
  \begin{tabular}{lccc}
    \toprule
    Task & $K$ ($\hat d$ / Eucl.) & $\hat d$ (ours) & Euclidean \\
    \midrule
    walker walk & 7 / 7 & \textbf{0.661} / \textbf{294.7} / \textbf{506} & 0.778 / 296.3 / 545 \\
    quadruped walk & 8 / 8 & \textbf{0.948} / \textbf{961} / \textbf{113} & 0.959 / 1001 / 160 \\
    point-mass reach-BL & 7 / 7 & $\mathbf{-2.813}$ / \textbf{1.71} / \textbf{132} & $-2.677$ / 3.23 / 179 \\
    antmaze-large task 1 & 8 / 8 & $\mathbf{-0.144}$ / \textbf{43.6} / \textbf{89.2} & $-0.079$ / 50.3 / 122.2 \\
    \bottomrule
  \end{tabular}
\end{table}

\subsection{Number of cells $K$}
\label{app:ablK}
$K$ is set by the cap rule (closest to 8, Appendix~\ref{app:anchors}). We force other values on the same fine cover and merge ($K\in\{4,16,32,64\}$ against the cap-rule $K=7$), retrain $\hat\omega$ and the flow with the same budget, and report NormNLL / EMD / MSE$(V)$ (Table~\ref{tab:ablK}). Few cells make $\hat\omega$ easy to learn but the prior coarse; many cells make the prior sharp but $\hat\omega$ harder to learn, so we expect a broad optimum.

\paragraph{Results.} The cap rule gives a reasonable default rather than the optimum. $K=4$ is worse than the cap-rule $K$ in MSE$(V)$ on all three tasks (point-mass 166 against 132, antmaze-large 81 against 67, quadruped 106 against 63): the coarse prior leaves most of the value structure to the flow. On point-mass reach-BL the cap-rule $K=7$ is best on all three metrics, and $K=32$ is clearly worse (EMD $3.75$ against $1.71\times10^{-3}$). On quadruped run and antmaze-large task 2, more cells lower MSE$(V)$ ($K=16$: 39 against 63 and 63 against 67), but NormNLL gets worse on antmaze-large ($-0.074$ against $-0.105$ at $K=16$, $-0.055$ at $K=64$) and EMD changes little.

\begin{table}[h]
  \caption{Number of cells $K$ (seed 0; cap-rule $K=7$ underlined). NormNLL / EMD / MSE$(V)$. Flow steps: 3M on point-mass reach-BL and quadruped run, 8M on antmaze-large task 2. EMD of point-mass in units of $10^{-3}$; bold = best per task and metric.}
  \label{tab:ablK}
  \centering
  \scriptsize
  \setlength{\tabcolsep}{3pt}
  \begin{tabular}{lccccc}
    \toprule
    Task & $K=4$ & $K=7$ (cap rule) & $K=16$ & $K=32$ & $K=64$ \\
    \midrule
    pm reach-BL & $-2.757$ / 1.98 / 166 & \underline{$\mathbf{-2.813}$ / \textbf{1.71} / \textbf{132}} & $-2.778$ / 2.55 / 172 & $-2.636$ / 3.75 / 183 & $-2.803$ / 2.38 / 192 \\
    quadruped run & 0.955 / \textbf{1028} / 106 & \underline{0.951 / 1048 / 62.8} & 0.931 / 1045 / \textbf{39.3} & \textbf{0.926} / 1050 / 52.0 & 0.951 / 1063 / 48.1 \\
    antmaze-large t2 & $-0.097$ / 35.5 / 81.0 & \underline{$\mathbf{-0.105}$ / 34.5 / 67.3} & $-0.074$ / \textbf{33.8} / 63.4 & $-0.064$ / 38.8 / \textbf{50.2} & $-0.055$ / 35.4 / 51.4 \\
    \bottomrule
  \end{tabular}
\end{table}